\RequirePackage{fix-cm}
\documentclass{article}
\usepackage[T1]{fontenc}
\usepackage{arxiv}
\usepackage{authblk}
\usepackage{amsfonts,amssymb,amsthm,bm,mathtools}
\usepackage{thmtools,thm-restate}
\usepackage{microtype}
\usepackage{enumitem,placeins,needspace}
\usepackage{booktabs,multirow,array}
\usepackage{graphicx}
\usepackage[dvipsnames]{xcolor}
\usepackage{caption}
\usepackage[normalem]{ulem}
\usepackage[tikz]{bclogo}
\usepackage{pgfplots,pgfplotstable}
\usepackage[numbers]{natbib}
\usepackage{xurl}
\usepackage{hyperref}
\usepackage{bookmark}
\usepackage{zref-clever}

\usetikzlibrary{calc,matrix,arrows.meta,positioning,backgrounds,fit,hobby,intersections,shapes.misc}
\usepgfplotslibrary{groupplots,colorbrewer,fillbetween}
\pgfplotsset{compat=1.18}
\definecolor{tolHCBlue}{HTML}{004488}
\definecolor{tolHCGold}{HTML}{DDAA33}
\definecolor{tolHCRed}{HTML}{BB5566}

\hypersetup{
  colorlinks=true, linkcolor=BrickRed, citecolor=OliveGreen, urlcolor=MidnightBlue,
  pdfdisplaydoctitle=true,
  pdftitle={Multimodal Fusion on the Boolean Lattice: From Local Context Dependence to Global Higher-Order Interactions},
  pdfauthor={Yiwei Qu, Lingqi Zhang, Xiaorou Zheng, Shoubin Dong}
}
\zcsetup{nameinlink,cap}
\zcRefTypeSetup{section}{name-sg=\S,name-pl=\S\S,Name-sg=\S,Name-pl=\S\S,namesep={}}
\zcLanguageSetup{english}{type=figure,name-sg=fig.,Name-sg=Figure,name-pl=figs.,Name-pl=Figures}

\newtheorem{lemma}{Lemma}
\newtheorem*{corollary*}{Corollary}

\newcommand{\model}{\mbox{\textsc{LatFuse}}}
\newcommand{\tableSymbol}[1]{\raisebox{0.75pt}[\height][\depth]{#1}}
\newcommand{\uu}{\tableSymbol{$\uparrow$}}
\newcommand{\dd}{\tableSymbol{$\downarrow$}}
\newcommand{\pc}{\%}


\newlength{\tablepitch}
\newlength{\estimatepitch}
\newcommand{\tablerows}{%
  \normalsize
  \setlength{\tablepitch}{\baselineskip}%
  \renewcommand{\arraystretch}{1}%
  \setlength{\tabcolsep}{1pt}%
  \setlength{\cmidrulewidth}{\lightrulewidth}%
  \setlength{\aboverulesep}{0.45pt}%
  \setlength{\belowrulesep}{2.55pt}%
}

\newcommand{\stackedEstimate}[2]{%
  \raisebox{.5\estimatepitch}{%
    \begin{tabular}[t]{@{}c@{}}
      #1\\[\dimexpr\estimatepitch-\tablepitch\relax]\textpm#2
    \end{tabular}%
  }%
}
\newcommand{\spanningHead}[2]{%
  \multirow{#1}{*}[-.5\dimexpr\aboverulesep+\cmidrulewidth+\belowrulesep\relax]{\textbf{#2}}%
}

\title{\textnormal{\textbf{Multimodal Fusion on the Boolean Lattice: From Local\\Context Dependence to Global Higher-Order Interactions}}}
\renewcommand{\shorttitle}{Multimodal Fusion on the Boolean Lattice}

\date{}

\author[1]{Yiwei Qu}
\author[2]{Lingqi Zhang}
\author[1]{Xiaorou Zheng}
\author[1]{Shoubin Dong}
\affil[1]{\,School of Computer Science and Engineering, South China University of Technology, Guangzhou, 510006, China}
\affil[2]{\,RIKEN Center for Computational Science (R-CCS), Tokyo, 103{-}0027, Japan}

\begin{document}
\maketitle

\begin{abstract}
  \renewcommand{\thefootnote}{\fnsymbol{footnote}}
  In multimodal fusion, a modality's marginal contribution can depend on the combination of modalities already present, which defines its context.
  Viewing fusion as a vector-valued set function over modality subsets shows that this context dependence is equivalent to interactions of order two or higher.
  We therefore develop a formulation of multimodal fusion on the Boolean lattice of modality subsets, capturing global higher-order interactions by structuring local context dependence.
  Building on this formulation, we introduce \model{}, which constructs fused representations for each subset of modalities in a bottom-up manner on the Boolean lattice, using single-modality extensions as reusable units for fusion.\footnote{\,The source code is available at \url{https://github.com/seleneko/LatFuse/}.}
  Across four benchmarks comprising three or four modalities and spanning multiomics classification, sentiment analysis, and semantic segmentation, \model{} outperforms the strongest baselines on all task metrics.
  By constructing every subset state, \model{} can infer directly on sublattices and is more robust than the baselines under most missing-modality conditions.
  On synthetic tasks, \model{} largely recovers the known interaction orders, supporting analysis of higher-order interactions.
\end{abstract}

\section{Introduction}
\label{sec:introduction}

Multimodal fusion often requires accounting for non-additive higher-order interactions, which arise only from two or more modalities together and cannot be explained by each modality's independent effect~\citep{wenderoth2025measuringcrossmodal}.
A modality's marginal contribution to fusion depends on the other modalities present, which form its context~\citep{sundararajan2020theshapleytaylor,amit2025quantifying}.
For example, with modalities $\{A, B, C\}$, adding $C$ to $\{A\}$ and to $\{A, B\}$ may change the fused representation differently.
{Such context-dependent interaction} patterns typically vary across tasks and data distributions~\citep{madaan2025multimodaldataspectrum,yang2025efficientquantification}, so they should be represented and learned by the fusion models themselves.
{This suggests that} modelling higher-order interactions {requires} examining how a modality's marginal contribution varies with its context.

Many models can implicitly express higher-order interactions, but these abilities do not always manifest as the interactions required by the tasks~\citep{hessel2020doesmymultimodal,yang2026informationtheoretic}.
Previous research has explicitly modelled joint representations of multiple modalities, for example, using tensor product expansion~\citep{zadeh2017tensorfusion,liu2018efficientlowrank} or residual prediction over modality subsets~\citep{wortwein2022beyondadditive}.
Even with explicit modelling, the interaction types captured by a fusion architecture need not match those required by a given task~\citep{liang2023quantifying}.
Adaptive fusion adjusts each modality's influence with sample-dependent weights or gates~\citep{zhang2023provabledynamicfusion}, but rarely addresses interactions among combinations of modalities.
{These existing approaches tend to treat higher-order interactions and context dependence separately: the former are characterised at the level of the global fused representation, whereas the latter concerns how an individual modality behaves under different modality combinations.}
{Bridging these two perspectives requires a common object that characterises how a modality's contribution varies with context and how such variation gives rise to higher-order interactions.}

We establish this connection by viewing multimodal fusion as a vector-valued set function that maps each subset of modalities to a fused representation in a common vector space.
Combined with discrete-difference characterisations of interactions~\citep{grabisch2007derivative}, this formulation yields an equivalence that existing research on multimodal fusion has not fully exploited:
\emph{the fusion function exhibits higher-order interactions if and only if the marginal contribution of some modality to the fused representation varies with the modalities already present}.
This equivalence motivates a principle: we can directly parameterise context-conditioned single-modality extensions with explicit semantics and compose global higher-order interactions from these local extensions.

{This principle admits a natural realisation on the Boolean lattice of modality subsets. Ordered by inclusion, these subsets form a lattice in which each covering edge $\mathcal{V}\xrightarrow{+m}\mathcal{V}\cup\{m\}$ represents the addition of modality $m$ to context $\mathcal{V}$. The difference between the representations at the two endpoints corresponds to the marginal contribution of $m$ in that context.}
{We instantiate this structure in \model{},}
which constructs fused representations for every non-empty subset in a bottom-up manner along the covering edges of the Boolean lattice (\zcref{fig:overview}b).
A shared single-modality extension serves as the basic unit of fusion.
{This construction also handles missing modalities, since each subset representation depends only on the modalities it contains; when some modalities are absent, \model{} operates on the Boolean sublattice induced by the observed modalities.}

Our evaluation covers four benchmarks with three or four modalities.
(\emph{a}) When all modalities are available, \model{} outperforms the compared baselines on all task metrics~(\zcref{sec:main_results}).
Compared to the strongest baseline on each metric, \model{} achieves gains of 1.69 macro $F_1$ points on TCGA-BRCA and 2.88 ACC$_7$ points on CMU-MOSI.
(\emph{b}) Under most conditions with a missing modality, \model{} degrades less than the baselines, showing greater robustness at inference~(\zcref{sec:missing}).
(\emph{c}) On synthetic datasets with known interaction structures, fANOVA~\citep{sobol2001global} shows that \model{} largely recovers the true interaction orders~(\zcref{sec:interpretability}).

{This paper makes the following contributions:}
\begin{itemize}[leftmargin=1.4em,topsep=1pt,itemsep=2.5pt,parsep=0pt]
    \item We formalise multimodal fusion as a vector-valued set function and, through the equivalence between higher-order interactions and context-dependent marginal contributions, provide explicit local semantics for modelling and composing higher-order multimodal interactions~(\zcref{sec:setup}).
    \item \looseness=-1 We introduce \model{}, a fusion framework on the Boolean lattice that realises this formulation by modelling context-conditioned single-modality extensions and composing them into representations of arbitrary modality subsets. \model{} supports different observed modality combinations, including inference with missing modalities~(\zcref{sec:method}).
    \item \looseness=-1 We evaluate \model{} across multiple tasks and from three complementary perspectives: predictive performance, robustness to missing modalities, and recovery of known interaction structures. Across these settings, \model{} improves predictive performance and subset inference while largely recovering the underlying interaction \mbox{structures}~(\zcref{sec:experiments}).
\end{itemize}

\section{Multimodal Fusion as a Set Function}
\label{sec:setup}

In our formulation, multimodal fusion is a vector-valued set function over modality subsets.
Locally, covering-edge differences represent context-specific marginal contributions; globally, M\"obius inversion yields interaction components.
These two views are equivalent as characterisations of the same set function and therefore provide a unified description of multimodal interaction structure.

\paragraph{Subset states and the Boolean lattice.}
For a fixed sample, let $[M]\coloneqq\{1,\dots,M\}$ index the modalities and $\bm{x}=(\bm{x}_m)_{m\in[M]}$ collect their representations.
The set function $H_{\bm{x}}:2^{[M]}\to\mathbb{R}^{d_h\times N}$ maps each modality subset $\mathcal{U}$ to a fused representation $H_{\bm{x}}(\mathcal{U})\coloneqq\bm{h}_{\mathcal{U}}$ with $N$ tokens of width $d_h$.
We call $\bm{h}_{\mathcal{U}}$ the \emph{subset state} of $\mathcal{U}$ and fix the boundary state $\bm{h}_{\varnothing}\coloneqq\bm{0}$.
Ordered by inclusion, the subsets form a Boolean lattice.
A subset $\mathcal{U}$ has order $|\mathcal{U}|$, and $\mathcal{G}_r\coloneqq\{\mathcal{U}\subseteq[M]:|\mathcal{U}|=r\}$ collects the subsets of order $r$ for $r=1,\dots,M$.

\paragraph{Covering edges and marginal contributions.}
A \emph{covering edge} $e:\mathcal{V}\xrightarrow{+m}\mathcal{U}$ adds modality $m\notin\mathcal{V}$ to context $\mathcal{V}$, giving $\mathcal{U}=\mathcal{V}\cup\{m\}$.
Let $\mathcal{E}$ denote the set of covering edges.
For any set function $F$ with values in a real vector space, define the \emph{forward difference} along $e$ as
\begin{equation}
    \Delta_e F\coloneqq(\Delta_m F)(\mathcal{V})\coloneqq F(\mathcal{U})-F(\mathcal{V}).
\end{equation}
The difference $\Delta_e H_{\bm{x}}=\bm{h}_{\mathcal{U}}-\bm{h}_{\mathcal{V}}$ is the \emph{marginal contribution} of modality $m$ in context $\mathcal{V}$.

\paragraph{Interaction components.}
{While covering-edge differences describe interactions locally, M\"obius inversion provides a complementary global decomposition of the set function.}
For each non-empty $\mathcal{S}\subseteq[M]$, M\"obius inversion defines a \emph{signed interaction component} of order $|\mathcal{S}|$~\citep{rota1964foundations}:
\begin{equation}
    \bm{p}_{\mathcal{S}}\coloneqq\sum_{\mathcal{T}\subseteq\mathcal{S}}(-1)^{|\mathcal{S}\setminus\mathcal{T}|}\bm{h}_{\mathcal{T}}\in\mathbb{R}^{d_h\times N}.
    \label{eq:mobius}
\end{equation}
We call non-zero components with $|\mathcal{S}|\geqslant2$ \emph{higher-order interactions} of $H_{\bm{x}}$.

\paragraph{Equivalence to context dependence.}
Along $e:\mathcal{V}\xrightarrow{+m}\mathcal{U}$, reconstruction gives $\Delta_e H_{\bm{x}}=\sum_{\mathcal{T}\subseteq\mathcal{V}}\bm{p}_{\mathcal{T}\cup\{m\}}$~\citep{grabisch2007derivative}, so the marginal contribution of $m$ varies with $\mathcal{V}$ only through components of order at least two.
We call the marginal contribution of $m$ \emph{context-dependent} if $(\Delta_m H_{\bm{x}})(\mathcal{V})\neq(\Delta_m H_{\bm{x}})(\mathcal{W})$ for some $\mathcal{V},\mathcal{W}\subseteq[M]\setminus\{m\}$.
\begin{restatable}[Context dependence and higher-order interactions]{proposition}{propeq}\label{prop:context_equivalence}
    For a fixed $H_{\bm{x}}$, some modality $m\in[M]$ has a context-dependent marginal contribution if and only if $H_{\bm{x}}$ has a higher-order interaction, that is, $\bm{p}_{\mathcal{S}}\neq\bm{0}$ for some $\mathcal{S}\subseteq[M]$ with $|\mathcal{S}|\geqslant2$.
\end{restatable}
A formal proof is given in \zcref{app:context_equivalence}.
This equivalence suggests that modelling how each modality's marginal contribution changes with its context can induce higher-order interactions without direct parameterisation, motivating the construction introduced in the next section.

\section{Method}
\label{sec:method}

\begin{figure}[t]
    \centering
    \input{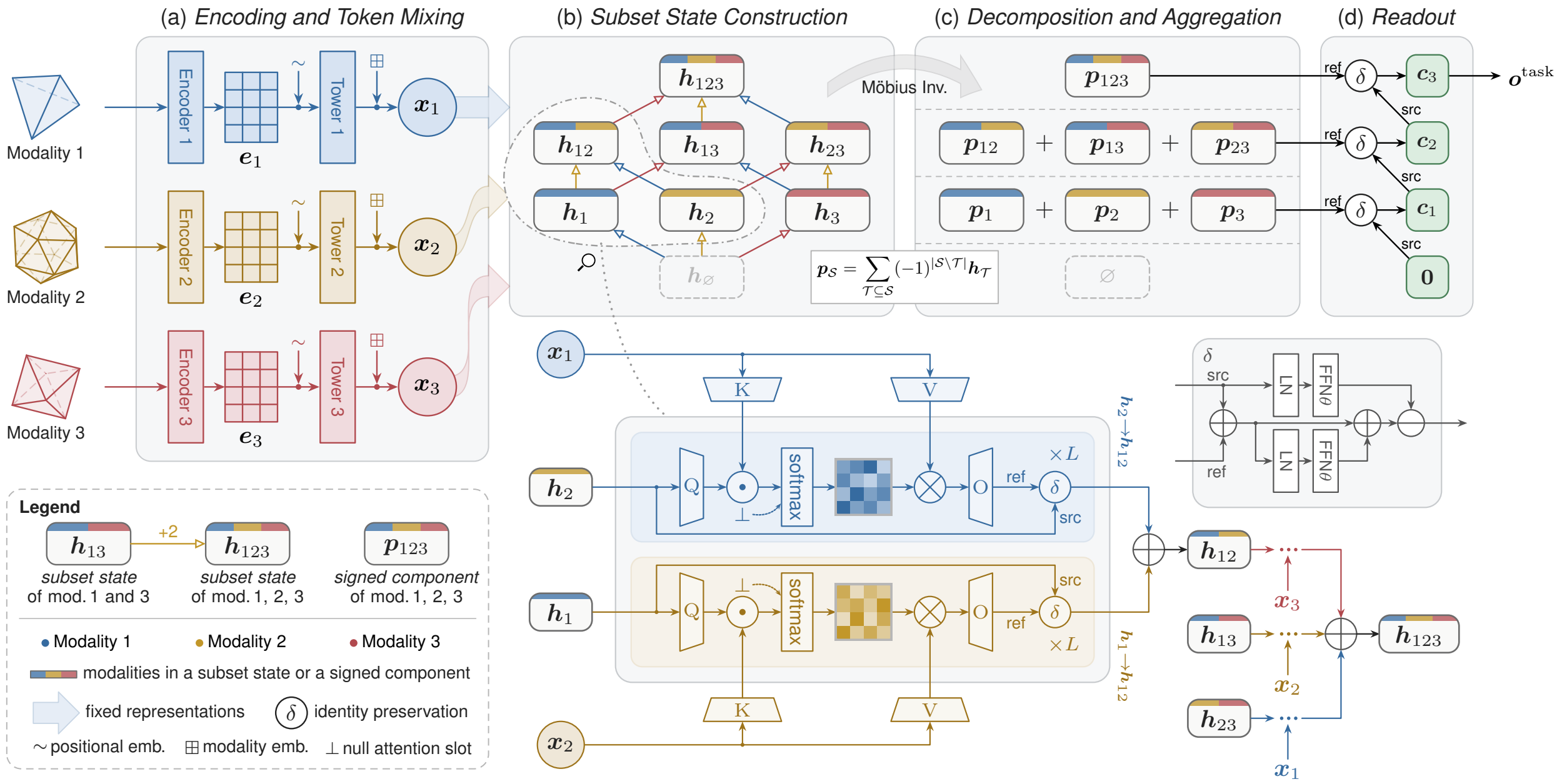}\par
    \captionsetup{font=normalsize,skip=8pt}
    \caption{Overview of \model{} for three modalities.
    (a) Encoders and token-mixing towers produce modality representations $\bm{x}$ (\zcref{sec:tower}).
    (b) Context-conditioned single-modality extensions construct subset states $\bm{h}_{(\cdot)}$ on the Boolean lattice (\zcref{sec:construct}), where the \scalebox{0.4}{\bcloupe} expands the edge refinement operators~(\zcref{sec:refine}).
    (c) M\"obius inversion yields signed interaction components $\bm{p}_{(\cdot)}$, aggregated by order~(\zcref{sec:readout}).
    (d) Cross-order residual fusion combines the order representations for task prediction~(\zcref{sec:readout,sec:train}).}
    \label{fig:overview}
\end{figure}

\model{} instantiates the set function in \zcref{sec:setup} through context-conditioned single-modality extensions (\zcref{fig:overview}). Modality-specific towers supply reusable representations (\zcref{sec:tower}), and a shared refinement operator produces edge messages~(\zcref{sec:refine}). We average these messages to construct subset states (\zcref{sec:construct}) and apply M\"obius inversion before the learned readout~(\zcref{sec:readout}). The training objective supervises task and subset predictions, calibrates edge gates, and penalises component similarity~(\zcref{sec:train}).

\subsection{Intra-Modality Token Mixing}
\label{sec:tower}

\model{} receives modality-specific encoder outputs $\bm{e}_m\in\mathbb{R}^{d^{\mathrm{enc}}_m\times N}$ with $N$ position-aligned tokens; task-specific resampling precedes fusion.
For $\bm{S}\in\mathbb{R}^{d\times N}$, we write $\bm{S}[n]\in\mathbb{R}^{d}$ for its $n$-th column.
A modality-specific token-mixing tower produces $\bm{x}_m\in\mathbb{R}^{d_x\times N}$:
\begin{equation}
    \bm{x}_m \coloneqq \operatorname{Tower}_m\bigl(\bm{W}^{\mathrm{enc}}_m\bm{e}_m+\bm{\pi}_x\bigr)+\bm{\mu}_m.
\end{equation}
Here, $\bm{W}^{\mathrm{enc}}_m$ projects to width $d_x$, and $\bm{\pi}_x$ encodes token positions.
We add the learned modality embedding $\bm{\mu}_m$ to each output token to identify its source to the shared refinement operator.
All covering edges that add $m$ reuse $\bm{x}_m$.
\zcref{app:implementation_details} specifies the tower architectures and configurations.

% Give the multi-line attention expressions room above and below.
\setlength{\abovedisplayskip}{10pt plus 2pt minus 2pt}
\setlength{\belowdisplayskip}{9pt plus 2pt minus 2pt}
\setlength{\abovedisplayshortskip}{6pt plus 1pt minus 1pt}
\setlength{\belowdisplayshortskip}{8pt plus 1pt minus 2pt}
\subsection{Edge Refinement Operator}
\label{sec:refine}
{Motivated by \zcref{prop:context_equivalence}, we parameterise each single-modality extension as a context-conditioned refinement along a covering edge.}
For an edge $\mathcal{V}\xrightarrow{+m}\mathcal{U}$, the refinement operator $f$ uses $\bm{h}_{\mathcal{V}}$ as context to incorporate $\bm{x}_m$.
We initialise $\bm{z}^{(0)} \coloneqq \bm{h}_{\mathcal{V}}$ and apply $f$ for $T$ steps with $\bm{x}_m$ fixed, sharing parameters across edges and steps.

\paragraph{Context-conditioned cross-attention.}
At step $t=0,\dots,T-1$, the edge state supplies queries and the added modality supplies keys and values:
\begin{equation}
    \bm{q}^{(t)} \coloneqq \bm{W}^{\mathrm{Q}}\operatorname{LN}\!\left(\bm{z}^{(t)}+\bm{\pi}_z\right), \qquad \bm{k}_m \coloneqq \bm{W}^{\mathrm{K}}\bm{x}_m, \qquad \bm{v}_m \coloneqq \bm{W}^{\mathrm{V}}\bm{x}_m.
\end{equation}
Here, $\bm{\pi}_z$ is a positional embedding, $\operatorname{LN}$ denotes layer normalisation, and all three projections output width $d_k$.
The source neighbourhood $\mathcal{N}(n)$ is $\{n\}$ for pointwise attention, $\{j\in[N]:|j-n|\leqslant w\}$ for local attention with radius $w$, or $[N]$ for global attention.

We add a fixed null slot $\bot$ with $\bm{k}_m[\bot]\coloneqq\bm{0},\bm{v}_m[\bot]\coloneqq\bm{0}$ and normalise attention over $\mathcal{N}^{+}(n) \coloneqq \mathcal{N}(n)\cup\{\bot\}$:
\begin{equation}
    \bm{\alpha}^{(t)}[n,\cdot] \coloneqq \operatorname{softmax}\!\left(\frac{\bm{q}^{(t)}[n]^\top\bm{k}_m[\mathcal{N}^{+}(n)]}{\sqrt{d_k}}\right), \quad \bm{a}^{(t)}[n] \coloneqq \bm{W}^{\mathrm{O}}\!\!\!\sum_{j\in\mathcal{N}^{+}(n)}\!\!\!\alpha^{(t)}[n,j]\bm{v}_m[j].
\end{equation}
Here, $\bm{W}^{\mathrm{O}}$ projects to width $d_h$.
The null slot allows the total content attention mass $1-\alpha^{(t)}[n,\bot]$ to be smaller than one.
Averaging this mass over positions and steps gives the edge gate in \zcref{sec:train}.

\paragraph{Identity-preserving refinement.}
We combine the attention output with a feedforward update:
\begin{equation}
    \bm{z}^{(t+1)} \coloneqq f\!\left(\bm{z}^{(t)};\bm{x}_m\right) = \bm{z}^{(t)}+\bm{a}^{(t)}+\phi\!\left(\operatorname{LN}\!\left(\bm{z}^{(t)}+\bm{a}^{(t)}\right)\right)-\phi\!\left(\operatorname{LN}\!\left(\bm{z}^{(t)}\right)\right).
\end{equation}
Here, $\phi:\mathbb{R}^{d_h}\to\mathbb{R}^{d_h}$ is a shared two-layer positionwise feedforward network.
When $\bm{a}^{(t)}=\bm{0}$, the feedforward terms cancel and $\bm{z}^{(t+1)}$ equals $\bm{z}^{(t)}$.
After $T$ steps, the edge message $\bm{z}_{\mathcal{V}\to\mathcal{U}}\coloneqq\bm{z}^{(T)}$ provides a candidate state for $\mathcal{U}$.

\subsection{Subset State Construction over Covering Edges}
\label{sec:construct}
{Each incoming covering edge provides a context-specific candidate representation for its destination subset. We combine these candidates to define a unique subset state and thereby instantiate the set function $H_{\bm{x}}$.}
\model{} constructs subset states in increasing order $r=1,\dots,M$ by averaging edge messages from all direct predecessors:
\begin{equation}
    \bm{h}_{\mathcal{U}}\coloneqq\frac{1}{|\mathcal{U}|}\sum_{m\in\mathcal{U}}\bm{z}_{\mathcal{U}\setminus\{m\}\to\mathcal{U}},\qquad \mathcal{U}\in\mathcal{G}_r.
\end{equation}
This average combines extensions for every choice of the last added modality.
For a singleton $\mathcal{U}=\{m\}$, refinement starts from $\bm{h}_{\varnothing}=\bm{0}$.
States of the same order can be computed in parallel, giving $M$ sequential orders with $T$ refinement steps per order.
The aggregated states determine each marginal contribution $\Delta_e H_{\bm{x}}=\bm{h}_{\mathcal{U}}-\bm{h}_{\mathcal{V}}$.

\begin{restatable}[Subset-restricted dependence]{proposition}{propdep}\label{prop:dependence}
    For fixed model parameters and any non-empty $\mathcal{U}\subseteq[M]$, $H_{\bm{x}}(\mathcal{U})$ depends only on $(\bm{x}_m)_{m\in\mathcal{U}}$.
\end{restatable}
Induction over $|\mathcal{U}|$ gives the result (\zcref{app:proof}).
For observed modalities $\mathcal{O}\subseteq[M]$, this recurrence constructs every state on $2^{\mathcal{O}}$ using only observed inputs.

\subsection{M\"obius Decomposition and Readout}
\label{sec:readout}
{Having constructed the set function $H_{\bm{x}}$, we return to the global interaction view of \zcref{sec:setup}.}
We apply M\"obius inversion to the constructed states to obtain interaction components $\bm{p}_{\mathcal{S}}$.
By \zcref{prop:dependence}, each component depends only on $(\bm{x}_m)_{m\in\mathcal{S}}$.

\normalsize
\Needspace{9\baselineskip}
\paragraph{Order aggregation.}
For $\mathcal{S}\in\mathcal{G}_r$, let $\bm{u}_{\mathcal{S}}\coloneqq \bm{W}^{\mathrm{mob}}_r\bm{p}_{\mathcal{S}}$, where $\bm{W}^{\mathrm{mob}}_r\in\mathbb{R}^{d_u\times d_h}$ is a bias-free projection shared across $\mathcal{G}_r$.
Using a bias-free two-layer positionwise network $\chi:\mathbb{R}^{d_u}\to\mathbb{R}^{d_u}$ shared across subsets and orders, we aggregate
\begin{equation}
    \bm{g}_r \coloneqq \frac{1}{\sqrt{|\mathcal{G}_r|}}\sum_{\mathcal{S}\in\mathcal{G}_r}\left(\bm{u}_{\mathcal{S}}+\chi\!\left(\bm{u}_{\mathcal{S}}\right)\right)\in\mathbb{R}^{d_u\times N}.
\end{equation}
We choose $\chi$ with $\chi(\bm{0})=\bm{0}$, so zero components contribute zero to $\bm{g}_r$.

\paragraph{Cross-order residual fusion.}
Let $\psi:\mathbb{R}^{2d_u}\to\mathbb{R}^{d_u}$ be a two-layer positionwise network shared across orders, and let $[\cdot;\cdot]$ denote feature concatenation.
Starting from $\bm{c}_0\coloneqq\bm{0}$, we combine orders sequentially for $r=1,\dots,M$:
\begin{equation}
    \bm{c}_r \coloneqq \bm{c}_{r-1}+\bm{g}_r+\psi\!\left(\operatorname{LN}\!\left([\bm{c}_{r-1};\bm{g}_r]\right)\right)-\psi\!\left(\operatorname{LN}\!\left([\bm{c}_{r-1};\bm{0}]\right)\right).
\end{equation}
When $\bm{g}_r=\bm{0}$, the two $\psi$ terms cancel.
An affine predictor $\bm{W}^{\mathrm{out}}(\cdot) + \bm{b}^{\mathrm{out}}$ maps the mean of $\bm{c}_M$ over positions to $\bm{o}^{\mathrm{task}}$ for global tasks, or each $\bm{c}_M[n]$ to $\bm{o}^{\mathrm{task}}[n]$ for positionwise tasks.

\subsection{Training Objective}
\label{sec:train}

Let $Y$ denote the target, $\ell_{\mathrm{task}}(\cdot,Y)$ the task loss, and $\mathbb{E}$ the expectation over training examples.
We use cross-entropy for classification and task-specific regression losses, with details in \zcref{app:implementation_details}.
{We also encourage the edge gates and interaction components to retain their intended roles.}

\paragraph{Task and subset supervision.}
A predictor $\operatorname{Pred}_{\mathrm{subset}}$ shared across subsets and orders assigns each non-empty $\mathcal{U}\subseteq[M]$ the loss $\ell_{\mathcal{U}}\coloneqq\ell_{\mathrm{task}}\!\left(\operatorname{Pred}_{\mathrm{subset}}(\bm{h}_{\mathcal{U}}),Y\right)$.
We supervise the task output and subset states, giving each order equal weight:
\begin{equation}
    \mathcal{L}_{\mathrm{main}} \coloneqq \mathbb{E}\!\left[\ell_{\mathrm{task}}\!\left(\bm{o}^{\mathrm{task}},Y\right)\right], \qquad \mathcal{L}_{\mathrm{subset}} \coloneqq \frac{1}{M}\sum_{r=1}^{M}\frac{1}{|\mathcal{G}_r|}\sum_{\mathcal{U}\in\mathcal{G}_r}\mathbb{E}[\ell_{\mathcal{U}}].
\end{equation}

\paragraph{Gate calibration.}
We use subset prediction losses to calibrate the attention assigned to the added modality in each context.
Let $\ell_{\mathrm{prior}}(Y)$ denote the loss of a fixed, input-independent target prior predictor and $\varepsilon>0$ a numerical stabiliser.
With $a_{\varnothing}\coloneqq0,A_{\varnothing}\coloneqq0$, we define a clipped predictability proxy for each non-empty subset and its monotone envelope:
\begin{equation}
    A_{\mathcal{U}} \coloneqq \max_{\mathcal{T}\subseteq\mathcal{U}}\operatorname{stopgrad}(a_{\mathcal{T}}), \quad \text{where} \quad a_{\mathcal{U}} \coloneqq \operatorname{clip}_{[0,1]}\!\left(1-\frac{\ell_{\mathcal{U}}}{\ell_{\mathrm{prior}}(Y)+\varepsilon}\right).
\end{equation}
The proxy estimates normalised improvement over the prior, while $\operatorname{stopgrad}$ blocks gradients through these estimates.
For $e=(\mathcal{V},\mathcal{U})\in\mathcal{E}$, the envelope ensures $0\leqslant\Delta_e A=A_{\mathcal{U}}-A_{\mathcal{V}}\leqslant A_{\mathcal{U}}$.
We calibrate the mean content attention mass $\gamma_e$ against this gain:
\begin{equation}
    \mathcal{L}_{\mathrm{gate}}\coloneqq\mathbb{E}\!\left[\frac{\sum_{e\in\mathcal{E}}\left(A_{\mathcal{U}}\gamma_e-\Delta_e A\right)^2}{\sum_{e\in\mathcal{E}}A_{\mathcal{U}}^2+\varepsilon}\right], \quad \text{where} \quad \gamma_e\coloneqq1-\frac{1}{TN}\sum_{t=0}^{T-1}\sum_{n=1}^{N}\alpha_e^{(t)}[n,\bot].
\end{equation}
Here, $\alpha_e^{(t)}$ denotes the attention weights on edge $e$.
For $A_{\mathcal{U}}>0$, the loss encourages $\gamma_e$ to match the relative predictability gain $\Delta_e A/A_{\mathcal{U}}$.
These predictability estimates are used only during training.

\paragraph{Component decorrelation.}
Let $K\coloneqq2^M-1$ be the number of components.
We penalise the squared stabilised cosine similarity over all ordered pairs of distinct components:
\begin{equation}
    \mathcal{L}_{\mathrm{decorr}}\coloneqq\mathbb{E}\!\left[\frac{1}{K(K-1)}\sum_{{\mathcal{S},\mathcal{S}'\in 2^{[M]}\setminus \{\varnothing\}, \mathcal{S}\neq\mathcal{S}'}}\left\langle\widehat{\bm{p}}_{\mathcal{S}},\widehat{\bm{p}}_{\mathcal{S}'}\right\rangle_{\mathrm{F}}^2\right], \quad \text{where} \quad \widehat{\bm{p}}_{\mathcal{S}}\coloneqq\frac{\bm{p}_{\mathcal{S}}}{\sqrt{\|\bm{p}_{\mathcal{S}}\|_{\mathrm{F}}^2+\varepsilon}}.
\end{equation}
Here, $\|\cdot\|_{\mathrm{F}}$ and $\langle\cdot,\cdot\rangle_{\mathrm{F}}$ denote the Frobenius norm and inner product, respectively.

\paragraph{Total objective.}
We minimise
\begin{equation}
    \mathcal{L} \coloneqq \mathcal{L}_{\mathrm{main}}+\lambda_{\mathrm{subset}}\mathcal{L}_{\mathrm{subset}}+\lambda_{\mathrm{gate}}\mathcal{L}_{\mathrm{gate}}+\lambda_{\mathrm{decorr}}\mathcal{L}_{\mathrm{decorr}}.
\end{equation}
The coefficients $\lambda_{\mathrm{subset}}$, $\lambda_{\mathrm{gate}}$, and $\lambda_{\mathrm{decorr}}$ are fixed non-negative hyperparameters.

\Needspace{8\baselineskip}
\section{Related Work}
\label{sec:related_work}

We focus on prior work most directly related to our formulation.
We further discuss broader connections to general fusion architectures, alternative interaction decompositions, missing-modality learning, and optimisation in \zcref{app:related_work}.

{
\paragraph{Explicit multimodal interactions.}
Tensor Fusion Network and Low-Rank Multimodal Fusion represent cross-modal interactions through tensor products or their factorised approximations~\citep{zadeh2017tensorfusion,liu2018efficientlowrank}.
Dynamic Fusion Graph and Factorized Multimodal Transformer explicitly model connections or attention factors associated with modality combinations~\citep{zadeh2018multimodallanguage,zadeh2019factorized}, and Multimodal Residual Optimization organises subset predictors by interaction order~\citep{wortwein2022beyondadditive}.
These approaches parameterise modality products, modality combinations, or order-specific predictors directly.
\model{} instead parameterises shared context-conditioned single-modality extensions on the Boolean lattice, from which subset representations and their higher-order interaction components follow through composition and M\"obius inversion.
Reusing subset states as contexts for subsequent extensions lets the shared operator adapt the same modality representation to different combinations of modalities already present.
}

{
\paragraph{Context-conditioned fusion.}
Gated Multimodal Units and Quality-aware Multimodal Fusion adapt modality contributions through input-dependent gates or uncertainty-aware weights~\citep{arevalo2017gated,zhang2023provabledynamicfusion}, and MulT models directional cross-modal dependencies through attention~\citep{tsai2019multimodaltransformer}.
Interaction-aware mixture-of-experts methods further combine specialised experts with sample-dependent routing~\citep{yu2024mmoe,xin2025i2moe}.
In \model{}, the conditioning context has an explicit combinatorial meaning: each refinement edge adds one modality to the complete subset of modalities already present.
This subset-level conditioning links local adaptation directly to the marginal contributions whose context dependence determines higher-order interactions, while the null attention slot and gate calibration control how much content each edge admits.
}

{
\paragraph{Interaction analysis and set functions.}
Empirical Multimodally-Additive Projection measures non-additive predictive interactions, while InterSHAP quantifies cross-modal interactions using Shapley interaction values~\citep{hessel2020doesmymultimodal,wenderoth2025measuringcrossmodal}.
Partial Information Decomposition characterises redundancy, uniqueness, and synergy and has also motivated multimodal representation-learning objectives~\citep{williams2010pid,liang2023quantifying,yang2026informationtheoretic}.
\model{} defines a representation-valued set function over modality subsets and relates its higher-order interaction components to context-dependent marginal contributions.
This representation-level decomposition characterises deviations from additivity in learned subset states, whereas information-theoretic decompositions quantify how modalities share task-relevant information.
}

\section{Experiments}
\label{sec:experiments}

We evaluate \model{} on four representative multimodal benchmarks with three or four modalities, specifically TCGA-BRCA~\citep{tcga2013}, MLOmics-Pan-cancer~\citep{yang2025mlomics}, CMU-MOSI~\citep{zadeh2016mosi}, and DeLiVER~\citep{zhang2023delivering}, spanning multiomics classification, sentiment analysis, and semantic segmentation (\zcref{tab:dataset_overview}).
Together, these benchmarks cover different configurations and prediction tasks, allowing us to assess how well the proposed fusion framework generalises across multimodal settings.
Our experiments examine predictive performance, robustness to missing modalities, and recovery of known interaction structure.

\begin{table}[htbp]
    \centering
    \caption{Benchmarks, prediction tasks, modalities, and evaluation metrics.}
    \label{tab:dataset_overview}
    \tablerows
    \begin{tabular*}{\linewidth}{@{\extracolsep{\fill}\hspace{2pt}}lll>{\raggedright\arraybackslash}m{121pt}@{\hspace{2pt}}}
        \toprule
        \textbf{Dataset}   & \textbf{Task}                  & \textbf{Modalities}            & \textbf{Metrics}                      \\
        \midrule
        TCGA-BRCA          & 5-class classification         & \{mRNA, miRNA, DNA\}           & ACC, weighted $F_1$, macro $F_1$      \\
        MLOmics-Pan-cancer & 32-class classification        & \{mRNA, miRNA, DNA, CNV\}      & ACC, w.$F_1$, m.$F_1$,\newline PREC, NMI, ARI \\
        CMU-MOSI           & $[-3,3]$ reg. and 7-class cls. & \{Language, Acoustic, Visual\} & MAE, Corr, ACC$_7$, ACC$_2$, $F_1$    \\
        DeLiVER            & 25-class segmentation          & \{RGB, Depth, Event, LiDAR\}   & mIoU                                  \\
        \bottomrule
    \end{tabular*}
\end{table}

\subsection{Datasets and Experimental Setup}
\label{sec:experiments_setup}

\paragraph{TCGA-BRCA \& MLOmics-Pan-cancer.}
For 5-class PAM50 subtype classification, we use the preprocessed features distributed with MOGONET~\citep{wang2021mogonet} and repeat 5-fold cross-validation with 20 random seeds.
For 32-class cancer type classification, we use the features from the MLOmics toolkit~\citep{yang2025mlomics} and repeat 5-fold cross-validation with 5~random~seeds.

\Needspace{6\baselineskip}
\paragraph{CMU-MOSI.}
Language features come from a fine-tuned BERT-base model~\citep{devlin2019bert}, and we use the precomputed acoustic and visual features from the CMU Multimodal SDK~\citep{zadeh2018multiattention}, aligned at the word level.
The model predicts continuous sentiment scores in $[-3,3]$, which we evaluate with regression and classification metrics over 5~random~seeds.
For binary evaluation, \textit{has0} retains zero-score samples whereas \textit{non0} excludes them.

\paragraph{DeLiVER.}
Following StitchFusion's data processing, feature extraction, and evaluation protocol~\citep{li2025stitchfusion}, we replace its attention-side modules in MultiAdapter with \model{}.
We retain the remaining architecture and training protocol and evaluate over 3 random seeds.
For each DeLiVER baseline, we run inference using the single checkpoint released~by~its~authors.

Tables report the mean $\pm$ standard deviation over the runs specified above.
In each column, the best result is in \textbf{bold} and the second best is \uline{underlined} for the baseline comparisons.
Complete dataset processing, training, and architecture details are provided in \zcref{app:experimental_details}.

\subsection{Main Results}
\label{sec:main_results}

We evaluate \model{} under the full-modality setting following the protocols in \zcref{sec:experiments_setup}.

\paragraph{Multiomics classification.}
On TCGA-BRCA, \zcref{tab:tcga_main_results} shows that \model{} outperforms all baselines with 89.39\pc{} accuracy, 89.75\pc{} weighted $F_1$, and 87.08\pc{} macro $F_1$ and the fewest parameters at a mid-range compute cost.
On MLOmics-Pan-cancer, \model{} exceeds the best baseline on each of the six metrics by 0.68 to 1.25 points in the four-modality setting, as shown in \zcref{tab:mlomics_main_results}.

\begin{table}[htbp]
    \centering
    \caption{Main results on TCGA-BRCA under the full-modality setting.}
    \label{tab:tcga_main_results}
    \tablerows
    \begin{tabular*}{\linewidth}{@{\extracolsep{\fill}\hspace{2pt}}lccccc@{\hspace{2pt}}}
        \toprule
        \textbf{Method}                                           & ACC (\pc) \uu                   & weighted $F_1$ (\pc) \uu       & macro $F_1$ (\pc) \uu          & $\#$Params (M) \dd & $\#$FLOPs (G) \dd \\
        \midrule
        MM-Dynamics~\citep{han2022multimodaldynamics}             & 86.94$\pm$0.78                  & 87.33$\pm$0.83                 & 83.98$\pm$1.16                 & 4.794              & 2.520             \\
        MOGLAM~\citep{ouyang2023integration}                      & 85.69$\pm$0.42                  & 86.25$\pm$0.58                 & 82.10$\pm$0.41                 & 5.372              & 4.579             \\
        DPNET~\citep{zou2023dpnet}                                & 87.81$\pm$1.01                  & \uline{88.41$\pm$1.20}         & 85.21$\pm$1.24                 & 3.620              & 6.871             \\
        DeepMKL~\citep{briscik2024supervised}                     & 85.63$\pm$1.83                  & 85.69$\pm$2.17                 & 82.04$\pm$2.32                 & \uline{1.646}      & \textbf{0.864}    \\
        DMIB~\citep{fang2024dynamic}                              & 86.22$\pm$0.49                  & 86.44$\pm$0.51                 & 82.30$\pm$0.98                 & 6.535              & 2.248             \\
        MOSGAT~\citep{wu2024mosgat}                               & 87.17$\pm$0.41                  & 87.11$\pm$0.54                 & 84.08$\pm$0.63                 & 2.522              & 7.822             \\
        CLCLSA~\citep{zhao2024clclsa}                             & 86.09$\pm$1.45                  & 86.03$\pm$1.62                 & 80.42$\pm$2.71                 & 2.945              & \uline{1.453}     \\
        MOHGCN~\citep{wu2025mohgcn}                               & \uline{87.91$\pm$0.38}          & 88.25$\pm$0.39                 & \uline{85.39$\pm$0.84}         & 8.037              & 18.510            \\
        \midrule
        \model{}                                                  & \textbf{89.39$\pm$0.33}          & \textbf{89.75$\pm$0.42}        & \textbf{87.08$\pm$0.51}        & \textbf{1.252}     & 4.039             \\
        \bottomrule
    \end{tabular*}
\end{table}

\begin{table}[htbp]
    \centering
    \caption{Main results on MLOmics-Pan-cancer under the full-modality setting.}
    \label{tab:mlomics_main_results}
    \tablerows
    \begin{tabular*}{\linewidth}{@{\extracolsep{\fill}\hspace{2pt}}lcccccc@{\hspace{2pt}}}
        \toprule
        \textbf{Method}                               & ACC (\pc) \uu           & weighted $F_1$ (\pc) \uu & macro $F_1$ (\pc) \uu           & PREC (\pc) \uu          & NMI (\pc) \uu           & ARI (\pc) \uu           \\
        \midrule
        MOGONET~\citep{wang2021mogonet}               & 94.96$\pm$0.02          & 94.91$\pm$0.02           & 93.43$\pm$0.57                  & 94.97$\pm$0.19          & 94.13$\pm$0.27          & 93.26$\pm$0.40          \\
        MM-Dynamics~\citep{han2022multimodaldynamics} & 95.64$\pm$0.07          & 95.58$\pm$0.08           & 92.40$\pm$0.21                  & 95.66$\pm$0.08          & 95.05$\pm$0.04          & 94.12$\pm$0.09          \\
        CustOmics~\citep{benkirane2023customics}      & \uline{96.92$\pm$0.06}  & 96.28$\pm$0.09           & 92.89$\pm$0.36                  & 96.55$\pm$0.06          & 95.43$\pm$0.08          & \uline{95.70$\pm$0.16}  \\
        DMIB~\citep{fang2024dynamic}                  & 96.89$\pm$0.19          & \uline{96.80$\pm$0.19}   & \uline{94.57$\pm$0.67}          & \uline{96.92$\pm$0.19}  & 96.09$\pm$0.23          & 95.20$\pm$0.29          \\
        MOSGAT~\citep{wu2024mosgat}                   & 96.67$\pm$0.31          & 96.53$\pm$0.37           & 92.00$\pm$1.11                  & 96.75$\pm$0.34          & \uline{96.12$\pm$0.28}  & 95.48$\pm$0.35          \\
        \midrule
        \model{}                                      & \textbf{97.71$\pm$0.08} & \textbf{97.56$\pm$0.09}  & \textbf{95.26$\pm$0.17}         & \textbf{97.60$\pm$0.09} & \textbf{97.37$\pm$0.08} & \textbf{96.83$\pm$0.13} \\
        \bottomrule
    \end{tabular*}
\end{table}

\paragraph{Multimodal sentiment analysis.}
\zcref{tab:mosi_main_results} reports the results on CMU-MOSI.
For continuous sentiment prediction, \model{} achieves the lowest MAE of 0.662 and the highest Corr of 0.823 among the compared methods.
\model{} gains a 2.88-point improvement on ACC$_7$, and under binary evaluations, it also outperforms the best baseline by 0.78~to~1.33~points.

\begin{table}[htbp]
    \centering
    \caption{Main results on CMU-MOSI under the full-modality setting.}
    \label{tab:mosi_main_results}
    \tablerows
    \begin{tabular*}{\linewidth}{@{\extracolsep{\fill}\hspace{2pt}}lccccc@{\hspace{2pt}}}
        \toprule
        \textbf{Method}                                      & MAE \dd                  & Corr \uu                 & ACC$_7$ (\pc) \uu       & ACC$_2$ (\textit{has0} / \textit{non0}) (\pc) \uu & $F_1$ (\textit{has0} / \textit{non0}) (\pc) \uu \\
        \midrule
        TFN~\citep{zadeh2017tensorfusion} & 1.007\textpm{}0.015 & 0.629\textpm{}0.002 & 32.07\textpm{}1.62 & 73.71\textpm{}1.76 / 74.95\textpm{}1.68 & 73.76\textpm{}1.73 / 75.07\textpm{}1.64        \\
        LMF~\citep{liu2018efficientlowrank} & 1.011\textpm{}0.016 & 0.640\textpm{}0.003 & 30.66\textpm{}1.24 & 74.29\textpm{}0.51 / 75.56\textpm{}0.32 & 74.35\textpm{}0.52 / 75.69\textpm{}0.32        \\
        MRO~\citep{wortwein2022beyondadditive} & 0.964\textpm{}0.014 & 0.660\textpm{}0.018 & 33.53\textpm{}0.89 & 76.38\textpm{}1.03 / 77.13\textpm{}1.25 & 76.43\textpm{}1.00 / 77.25\textpm{}1.22        \\
        SUGRM~\citep{hwang2023selfsupervisedunimodal} & 0.714\textpm{}0.020 & 0.794\textpm{}0.004 & 47.37\textpm{}0.84 & 84.02\textpm{}0.61 / 85.87\textpm{}1.17 & 83.85\textpm{}0.59 / 85.79\textpm{}1.06                 \\
        ALMT~\citep{zhang2023learninglanguageguided} & \uline{0.684\textpm{}0.005} & 0.806\textpm{}0.002 & \uline{48.07\textpm{}0.85} & 84.07\textpm{}0.70 / 85.66\textpm{}0.68 & 84.03\textpm{}0.69 / 85.67\textpm{}0.67                 \\
        HSCL~\citep{chen2024hierarchical} & 0.701\textpm{}0.020 & 0.799\textpm{}0.013 & 45.66\textpm{}1.25 & 84.51\textpm{}0.41 / 86.21\textpm{}0.62 & 84.45\textpm{}0.36 / 86.21\textpm{}0.55                 \\
        MSA-TeCaFN~\citep{huang2024textcentered} & 0.714\textpm{}0.024 & 0.792\textpm{}0.016 & 45.27\textpm{}0.97 & 83.84\textpm{}1.25 / 86.75\textpm{}1.47 & 84.74\textpm{}1.22 / 86.73\textpm{}1.41                 \\
        CLGSI~\citep{yang2024clgsi} & 0.714\textpm{}0.039 & 0.797\textpm{}0.014 & 45.99\textpm{}2.11 & 83.43\textpm{}0.83 / 85.90\textpm{}1.15 & 84.40\textpm{}0.80 / 85.93\textpm{}1.08                 \\
        AGS-SMoE~\citep{chen2025actualcauseguided} & 0.694\textpm{}0.028 & 0.798\textpm{}0.013 & 45.85\textpm{}0.96 & \uline{85.39\textpm{}1.23 / 87.33\textpm{}1.09} & \uline{85.28\textpm{}1.21 / 87.29\textpm{}1.05}         \\
        MMA~\citep{chen2025mixture} & 0.692\textpm{}0.009 & \uline{0.811\textpm{}0.004} & 47.31\textpm{}1.17 & 84.81\textpm{}0.93 / 86.72\textpm{}0.86 & 84.77\textpm{}0.92 / 86.75\textpm{}0.85                 \\
        MFMB-Net~\citep{tao2025amultifocusdriven} & 0.733\textpm{}0.025 & 0.780\textpm{}0.004 & 44.10\textpm{}1.30 & 83.08\textpm{}1.15 / 84.59\textpm{}1.18 & 83.05\textpm{}1.10 / 84.62\textpm{}1.13                 \\
        DLF~\citep{wang2025dlf} & 0.747\textpm{}0.016 & 0.774\textpm{}0.013 & 44.22\textpm{}1.22 & 83.02\textpm{}0.48 / 84.68\textpm{}0.40 & 83.01\textpm{}0.51 / 84.73\textpm{}0.42                 \\
        FeaDA~\citep{yin2025featuredecomposition} & 0.724\textpm{}0.020 & 0.792\textpm{}0.016 & 44.31\textpm{}1.35 & 84.19\textpm{}0.94 / 86.09\textpm{}1.11 & 84.13\textpm{}0.91 / 86.09\textpm{}1.09                 \\
        MFON~\citep{zhang2025modalfeatureoptimization} & 0.748\textpm{}0.020 & 0.771\textpm{}0.005 & 43.12\textpm{}1.15 & 83.46\textpm{}0.95 / 84.90\textpm{}1.03 & 83.43\textpm{}0.97 / 84.93\textpm{}1.00                 \\
        DPDF-LQ~\citep{zhou2025dualpathdynamicfusion} & \uline{0.684\textpm{}0.009} & 0.807\textpm{}0.002 & 46.69\textpm{}1.05 & 84.12\textpm{}0.25 / 86.49\textpm{}0.18 & 83.90\textpm{}0.21 / 86.35\textpm{}0.13                 \\
        \midrule
        \model{} & \textbf{0.662\textpm{}0.007} & \textbf{0.823\textpm{}0.005} & \textbf{50.95\textpm{}1.30} & \textbf{86.17\textpm{}0.70 / 88.66\textpm{}0.58} & \textbf{86.15\textpm{}0.65 / 88.61\textpm{}0.57}        \\
        \bottomrule
    \end{tabular*}
\end{table}

\paragraph{Multimodal semantic segmentation.}
\zcref{tab:deliver_main_results} reports full-modality performance on DeLiVER.
The integration of \model{} into StitchFusion raises its mIoU on DeLiVER from 68.21 to 69.72, the best result overall, extending the gains to positionwise~prediction.

\FloatBarrier
\noindent
\begin{minipage}[c]{0.45\linewidth}
\hyphenpenalty=1500
Across the four benchmarks, \model{} achieves the strongest mean performance on all reported task metrics under full-modality evaluation, spanning three- and four-modality settings as well as global and positionwise~prediction.
The consistency of these gains across task types and evaluation measures supports the predictive utility of the proposed fusion construction beyond a single application setting.
\end{minipage}%
\hfill
\begin{minipage}[c]{0.52\linewidth}
    \captionsetup{type=table}
    \caption{Main results on DeLiVER.}
    \label{tab:deliver_main_results}
    \tablerows
    \begin{tabular*}{\linewidth}{@{\extracolsep{\fill}\hspace{2pt}}lcc@{\hspace{2pt}}}
        \toprule
        \textbf{Method}                         & {Modalities} & mIoU (\pc) \uu                \\
        \midrule
        CMNeXt~\citep{zhang2023delivering}      & RGB, D, E, L      & 66.33                   \\
        StitchFusion~\citep{li2025stitchfusion} & RGB, D, E, L      & 68.21                   \\
        Mul-VMamba~\citep{ni2026mulvmamba}      & RGB, D, E, L      & \uline{68.99}           \\
        \midrule
        StitchFusion + \model{}                 & RGB, D, E, L      & \textbf{69.72$\pm$0.30} \\
        \bottomrule
    \end{tabular*}
\end{minipage}\par

\subsection{Ablation Studies}
\label{sec:ablations}

{To identify which components drive the empirical gains of \model{}, we ablate the model along three aspects of its design: subset construction, interaction readout, and training regularisation.
\textbf{A1} removes context conditioning, while \textbf{A4} removes intermediate subset states, directly testing the two components that define how representations are constructed over the Boolean lattice.
\textbf{A2} removes M\"obius inversion from the task readout, and \textbf{A3} removes the identity-preserving corrections, isolating the choices that transform the learned subset structure into predictions.
Finally, \textbf{L1}, \textbf{L2}, and \textbf{L3} remove gate calibration, component decorrelation, and subset supervision, respectively, to assess the additional contribution of the training objectives beyond the architectural construction.
\textbf{Full}, \textbf{A1}, \textbf{L3}, and \textbf{A1} + \textbf{L3} form a 2$\times$2~comparison of context conditioning and subset supervision.
We evaluate all variants on TCGA-BRCA, MLOmics-Pan-cancer, and CMU-MOSI using the same data splits and training protocol as the full model, with implementation details provided in \zcref{app:experimental_details}.}

\begin{table}[!htbp]
    \centering
    \caption{Ablation results under the full-modality setting.}
    \label{tab:component_ablations}
    \tablerows
    \begin{tabular*}{\linewidth}{@{\extracolsep{\fill}\hspace{2pt}}lccc@{\hspace{2pt}}}
        \toprule
        \multirow{2}{*}{\textbf{Variant}}                                  & \textbf{TCGA-BRCA}       & \textbf{MLOmics-Pan-cancer}  & \textbf{CMU-MOSI}        \\
                                                          & m.$F_1$ (\pc) \uu        & m.$F_1$ (\pc) \uu        & ACC$_7$ (\pc) \uu        \\
        \midrule
        Full                                              & \textbf{87.08}           & \textbf{95.26}           & \textbf{50.95}           \\
        \midrule
        (A1) w/o context conditioning                     & 83.60 ($-$3.48)          & 92.59 ($-$2.67)          & 45.42 ($-$5.53)          \\
        (A2) w/o M\"obius inversion                       & 85.65 ($-$1.43)          & 93.37 ($-$1.89)          & 48.61 ($-$2.34)          \\
        (A3) w/o identity preservation                    & 84.64 ($-$2.44)          & 93.14 ($-$2.12)          & 47.03 ($-$3.92)          \\
        (A4) w/o intermediate subsets                     & 81.75 ($-$5.33)          & 91.18 ($-$4.08)          & 44.30 ($-$6.65)          \\
        \midrule
        (L1) w/o $\mathcal{L}_{\mathrm{gate}}$            & 84.17 ($-$2.91)          & 92.79 ($-$2.47)          & 47.93 ($-$3.02)          \\
        (L2) w/o $\mathcal{L}_{\mathrm{decorr}}$          & 85.83 ($-$1.25)          & 93.23 ($-$2.03)          & 49.11 ($-$1.84)          \\
        (L3) w/o $\mathcal{L}_{\mathrm{subset}}$ & 85.14 ($-$1.94) & 92.45 ($-$2.81) & 44.61 ($-$6.34) \\
        \midrule
        (A1 + L3) w/o context conditioning and $\mathcal{L}_{\mathrm{subset}}$
                                                          & 82.33 ($-$4.75) & 91.83 ($-$3.43) & 42.68 ($-$8.27) \\
        \bottomrule
    \end{tabular*}
\end{table}

\paragraph{Task-level results.}
Among the tested changes, removing intermediate subset states and context conditioning causes substantial performance degradation, supporting their role as the central components of the fusion (\zcref{tab:component_ablations}).
With subset supervision removed, context conditioning improves macro $F_1$ by 2.81 points on TCGA-BRCA and 0.62 points on MLOmics-Pan-cancer, and ACC$_7$ by 1.93 points on CMU-MOSI (\textbf{A1} + \textbf{L3} $\to$ \textbf{L3}).
The gain from subset supervision is larger with context conditioning: on MLOmics-Pan-cancer, it rises from 0.76 points (\textbf{A1} + \textbf{L3} $\to$ \textbf{A1}) to 2.81 points (\textbf{L3}~$\to$~\textbf{Full}).
Because predecessor states initialise edge refinement, this larger gain supports the role of subset supervision in learning task-relevant contexts for adding modalities.
\zcref{app:ablation_diagnostics} reports the remaining task metrics and structural~diagnostics.

\FloatBarrier
\subsection{Robust Inference under Missing Modalities}
\label{sec:missing}

{Subset-restricted dependence (\zcref{prop:dependence}) allows \model{} to perform inference on the sublattice induced by the modalities available at test time.
We therefore examine whether a model trained only on complete observations can retain predictive performance when one modality is missing at inference, without retraining or parameter updates.}
Dataset-level missingness removes the same modality from every sample and evaluates a fixed observed subset.
Heterogeneous missingness varies the unavailable modality across samples and evaluates multiple observed subsets with the same model; we assign missing modalities with approximately equal frequencies and independently of target labels.
\zcref{app:experimental_details} specifies the missingness protocol and fusion-level inference procedures.
At test time, we vary single-modality missing rates on TCGA-BRCA and independently apply random token or frame masks within each modality on CMU-MOSI.
All methods retain their trained parameters during evaluation.

\zcref{tab:missing_main} compares \model{} and its StitchFusion integration against representative baselines, with changes in points from each method's full-modality score in parentheses.
Across the 14 missing-modality conditions, our models achieve the highest score in 13 and the smallest drop from their respective full-modality scores in 10.
The results show that the subset representations learned from complete training samples remain useful across different observed modality combinations.
We extend the evaluation to different degrees and forms of missingness.
On TCGA-BRCA, we vary the test-time missing rate of each modality from 0.1 to 1.0.
\model{} maintains the highest mean ACC across all three modality-specific evaluations.
We also train five baselines with modality dropout to assess the effect of missing-modality supervision.
Although dropout improves several baselines under missing inputs, \model{} retains higher heterogeneous ACC without dropout training.
Complete results are provided in \zcref{tab:brca_missing_rates_full_metrics,tab:missing_dropout_tcga_brca} of \zcref{app:missing}.

\begin{table}[!htbp]
    \centering
    \caption{Inference under dataset-level and heterogeneous missingness.}
    \label{tab:missing_main}
    \tablerows
    \begin{tabular*}{\linewidth}{@{\extracolsep{\fill}\hspace{2pt}}lrrrrr@{\hspace{2pt}}}
        \toprule
        \textbf{TCGA-BRCA} (m.$F_1$, \pc \uu)              & Full           & $-$mRNA                            & $-$miRNA                           & $-$DNA                            & Heterogeneous                      \\
        \midrule
        MM-Dynamics~\citep{han2022multimodaldynamics} & 83.98          & 51.32 ($-$32.66)                   & 76.84 ($-$7.14)                    & 79.20 ($-$4.78)                   & 71.05 ($-$12.93)                   \\
        MOHGCN~\citep{wu2025mohgcn}                   & 85.39          & 73.07 ($-$12.32)                   & 82.57 ($-$2.82)                    & 81.74 ($-$3.65)                   & 79.20 ($-$6.19)                    \\
        DMIB~\citep{fang2024dynamic}         & 82.30 & 68.16 ($-$14.14)          & 79.45 ($-$2.85)           & 81.02 ($-$1.28)          & 76.93 ($-$5.37)           \\
        CLCLSA~\citep{zhao2024clclsa}        & 80.42 & 59.69 ($-$20.73)          & 80.14 ($-$\textbf{0.28})  & 81.38 ($+$\textbf{0.96}) & 75.92 ($-$4.50)           \\
        MOSGAT~\citep{wu2024mosgat}          & 84.08 & 72.07 ($-$12.01)          & 82.58 ($-$1.50)           & 81.07 ($-$3.01)          & 79.04 ($-$5.04)           \\

        \midrule
        \model{}                                      & \textbf{87.08} & \textbf{76.38} ($-$\textbf{10.70}) & \textbf{85.42} ($-${1.66})         & \textbf{83.92} ($-${3.16})        & \textbf{82.77} ($-$\textbf{4.31})  \\
        \bottomrule
    \end{tabular*}\par
    \medskip
    \begin{tabular*}{\linewidth}{@{\extracolsep{\fill}\hspace{2pt}}lrrrrrr@{\hspace{2pt}}}
        \toprule
        \textbf{Pan-cancer} (m.$F_1$, \pc \uu)     & Full           & $-$mRNA                            & $-$miRNA                           & $-$DNA                            & $-$CNV                   & Heterogeneous                      \\
        \midrule
        DMIB~\citep{fang2024dynamic}                  & 94.57          & 91.70 ($-$2.87)                    & 93.58 ($-$\textbf{0.99})           & 91.84 ($-$2.73)                   & 93.30 ($-$1.27)          & 92.85 ($-$1.72)                    \\
        MOSGAT~\citep{wu2024mosgat}                   & 92.00          & 87.54 ($-$4.46)                    & 87.86 ($-$4.14)                    & 89.28 ($-$2.72)                   & 91.05 ($-$\textbf{0.95}) & 88.83 ($-$3.17)                    \\
        \midrule
        \model{}                                      & \textbf{95.26} & \textbf{92.49} ($-$\textbf{2.77})  & \textbf{93.74} ($-$1.52)           & \textbf{92.59} ($-$\textbf{2.67}) & \textbf{93.79} ($-$1.47) & \textbf{93.58} ($-$\textbf{1.68})  \\
        \bottomrule
    \end{tabular*}\par
    \medskip
    \begin{tabular*}{\linewidth}{@{\extracolsep{\fill}\hspace{2pt}}lrrrrrr@{\hspace{2pt}}}
        \toprule
        \textbf{DeLiVER} (mIoU, \pc \uu)                   & Full           & $-$RGB                             & $-$Depth                           & $-$Event                          & $-$LiDAR                 & Heterogeneous                      \\
        \midrule
        StitchFusion~\citep{li2025stitchfusion}       & 68.21          & 52.52 ($-$15.69)                   & 37.08 ($-$31.13)                   & 66.89 ($-$1.32)                   & 66.80 ($-$1.41)          & 55.11 ($-$13.10)                   \\
        Mul-VMamba~\citep{ni2026mulvmamba}            & 68.99          & 57.68 ($-$11.31)                   & 33.96 ($-$35.03)                   & \textbf{68.98} ($-$\textbf{0.01}) & 68.62 ($-$\textbf{0.37}) & 55.71 ($-$13.28)                   \\
        \midrule
        StitchFusion + \model{}                       & \textbf{69.72} & \textbf{60.18} ($-$\textbf{9.54})  & \textbf{41.88} ($-$\textbf{27.84}) & 68.64 ($-$1.08)                   & \textbf{68.82} ($-$0.90) & \textbf{59.63} ($-$\textbf{10.09}) \\
        \bottomrule
    \end{tabular*}
\end{table}

On CMU-MOSI, we examine incomplete content within observed modalities by independently masking tokens or frames at random during testing, with missing rates from 0.0 to 0.9. All methods retain standard full-modality training. \zcref{tab:missing_mosi_summary} reports the averages, with full metrics in \zcref{app:missing}.

\begin{table}[!htbp]
    \centering
    \caption{Average CMU-MOSI performance under random masking at missing rates from 0.0 to 0.9.}
    \label{tab:missing_mosi_summary}
    \tablerows
    \begin{tabular*}{0.94\linewidth}{@{\extracolsep{\fill}\hspace{2pt}}lccccc@{\hspace{2pt}}}
        \toprule
        \textbf{Method} & MAE \dd                  & Corr \uu                 & ACC$_7$ (\pc) \uu       & ACC$_2$ (\textit{has0} / \textit{non0}) (\pc) \uu & $F_1$ (\textit{has0} / \textit{non0}) (\pc) \uu \\
        \midrule
        TFN      & 1.237 & 0.340 & 25.37 & 63.36 / 65.47 & 56.47 / 58.90 \\
        LMF      & 1.238 & 0.333 & 23.74 & 62.92 / 65.00 & 56.92 / 59.28 \\
        MRO      & 1.234 & 0.364 & 24.75 & 63.82 / 65.25 & 59.88 / 61.52 \\
        LNLN     & 1.052 & 0.534 & 30.09 & 69.86 / 71.40 & 66.92 / 68.27 \\
        ALMT     & \textbf{1.051} & 0.527 & \textbf{30.61} & 69.09 / 70.66 & 64.84 / 65.99 \\
        DLF      & 1.060 & 0.523 & 30.36 & 70.09 / 71.09 & 67.95 / 66.93 \\
        \midrule
        \model{} & 1.053 & \textbf{0.537} & 30.55 & \textbf{71.23 / 72.30} & \textbf{70.51 / 71.66} \\
        \bottomrule
    \end{tabular*}
\end{table}

\FloatBarrier
\subsection{Analysis on Synthetic Tasks}
\label{sec:interpretability}

{We next examine whether the readout captures the interaction structure required by the target function. Because this ground truth is unavailable in real-world benchmarks, we construct synthetic tasks with known functional decompositions.}
For independent scalar inputs $s_m\sim\operatorname{Uniform}[-\sqrt{3},\sqrt{3}]$, we compare a non-linear additive target with a mixed-order target containing first-order effects, the pairwise interaction $s_1s_2$, and the three-way interaction $s_1s_2s_3$.
We extract each readout-stage increment as $d_r(\bm{s})\coloneqq\bm{W}^{\mathrm{out}}\!\left(\bm{c}_r(\bm{s})-\bm{c}_{r-1}(\bm{s})\right)$, which gives $\widehat{f}(\bm{s})=\bm{b}^{\mathrm{out}}+\sum_{r=1}^{3}d_r(\bm{s})$.
We then apply fANOVA~\citep{sobol2001global} to each $d_r$ under the prescribed input distribution and use Sobol indices to measure the share of within-stage variance associated with each modality subset.

\smallskip\noindent
\begin{minipage}[c]{0.51\linewidth}
In the additive setting, singleton effects dominate all readout stages, while the absolute variance decreases sharply after $d_1$, from 0.716 at $d_1$ to 0.018 at $d_2$, indicating only small later-stage corrections.
For the mixed target, the dominant functional order progresses from first order in $d_1$ to second order in $d_2$ and third order in $d_3$ (\zcref{fig:synthetic_structure}).
The prescribed pair $\{1,2\}$ accounts for 62.59\pc{} of the variance in $d_2$, whereas the other pairs each remain below 1\pc{}.
The three-way term explains 88.22\pc{} of the variance in $d_3$, alongside smaller lower-order residuals.
\end{minipage}%
\hfill
\begin{minipage}[c]{0.455\linewidth}
\centering
\captionsetup{type=figure,skip=3pt}
\resizebox{\linewidth}{!}{%
    \begin{tikzpicture}
        \begin{axis}[
            scale only axis,
            width=3.5cm,
            height=3cm,
            xmin=0.5,
            xmax=7.5,
            ymin=0.5,
            ymax=6.5,
            xtick={1,2,3,4,5,6,7},
            xticklabels={{$\{1\}$},{$\{2\}$},{$\{3\}$},{$\{1,\!2\}$},{$\{1,\!3\}$},{$\{2,\!3\}$},{$\{1,\!2,\!3\}$}},
            ytick={6,5,4,3,2,1},
            yticklabels={Additive $d_1$,Additive $d_2$,Additive $d_3$,Mixed $d_1$,Mixed $d_2$,Mixed $d_3$},
            x tick label style={rotate=-90, anchor=west, font=\scriptsize},
            y tick label style={font=\scriptsize},
            tick style={draw=none},
            axis on top,
            enlargelimits=false,
            colormap/Blues-9,
            point meta min=0,
            point meta max=100,
            colorbar,
            colorbar style={
                height=3cm,
                ylabel={Sobol mass (\pc)},
                ytick={0,20,40,60,80,100},
                yticklabel style={font=\scriptsize},
                ylabel style={font=\scriptsize, rotate=180},
            },
        ]
            \addplot[
                matrix plot*,
                mesh/cols=7,
                point meta=explicit,
            ] coordinates {
                (1,6) [33.3886] (2,6) [33.5032] (3,6) [33.1082] (4,6) [0]       (5,6) [0]       (6,6) [0]       (7,6) [0]
                (1,5) [32.0961] (2,5) [33.5560] (3,5) [34.1817] (4,5) [0.0528]  (5,5) [0.0562]  (6,5) [0.0573]  (7,5) [0]
                (1,4) [34.8475] (2,4) [25.4773] (3,4) [31.5574] (4,4) [2.6438]  (5,4) [2.5704]  (6,4) [2.7733]  (7,4) [0.1304]
                (1,3) [27.1973] (2,3) [26.3564] (3,3) [46.4463] (4,3) [0]       (5,3) [0]       (6,3) [0]       (7,3) [0]
                (1,2) [13.8900] (2,2) [15.4828] (3,2) [6.5976]  (4,2) [62.5949] (5,2) [0.6985]  (6,2) [0.7362]  (7,2) [0]
                (1,1) [1.7280]  (2,1) [1.2214]  (3,1) [2.2870]  (4,1) [5.7607]  (5,1) [0.3554]  (6,1) [0.4232]  (7,1) [88.2243]
            };
            \addplot[black, line width=0.8pt] coordinates {(0.5,3.5) (7.5,3.5)};
            \draw[black!30, line width=0.6pt] (axis cs:3.5,0.5) -- (axis cs:3.5,6.5);
            \draw[black!30, line width=0.6pt] (axis cs:6.5,0.5) -- (axis cs:6.5,6.5);
        \end{axis}
    \end{tikzpicture}%
}
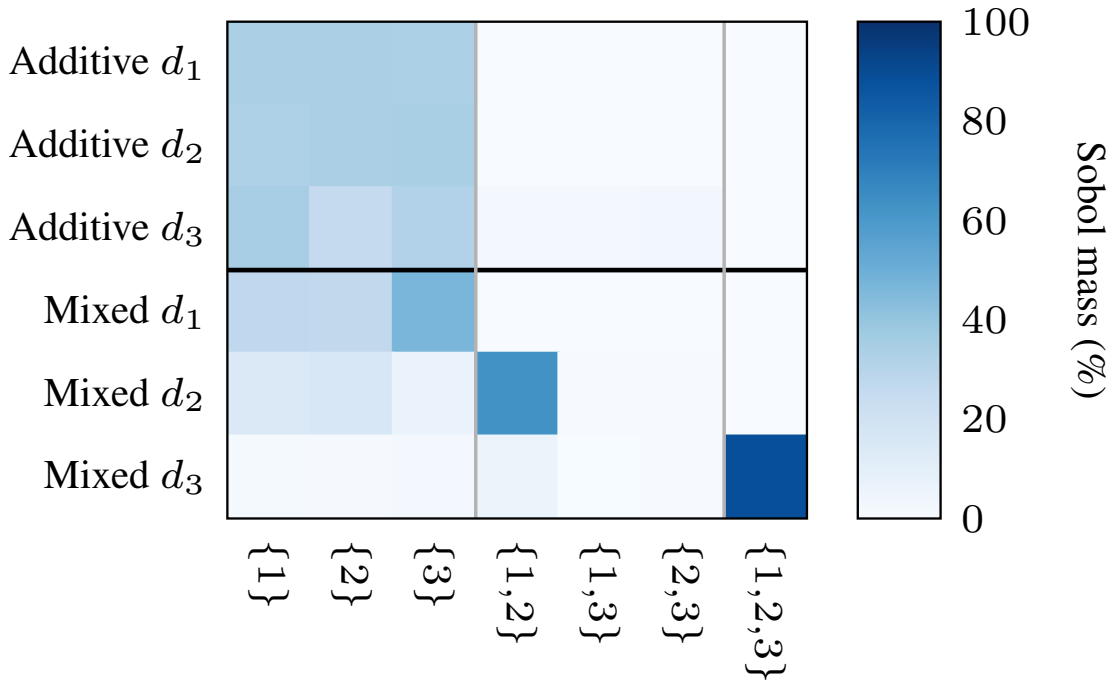
\caption{Subset-level Sobol mass.}
\label{fig:synthetic_structure}
\end{minipage}\par\smallskip
These results show that the readout organises predictive effects according to the interaction structure of the target at both the order and subset levels.
The remaining lower-order mass in later stages indicates that the stages are not a strict functional decomposition by order, but the dominant effects align with the prescribed interactions.
Complete task and stagewise errors, numerical decomposition details, and conditional-response diagnostics~\citep{goldstein2015peeking} are provided in~\zcref{app:synthetic_diagnostics}.

\FloatBarrier{}
\section{Conclusion and Limitations}
\label{sec:conclusion}

\paragraph{Conclusion.}
We introduced \model{}, a multimodal fusion module that constructs subset states on the Boolean lattice through shared edge refinement along single-modality extensions.
Experiments on all four benchmarks show consistent improvements over the compared baselines.
Together, these results support subset states as a basis for effective multimodal fusion, enabling both inference on observed subsets and analysis across interaction orders.

\paragraph{Limitations and future work.}
Our evaluation is limited to tasks with at most four modalities, and the complete Boolean lattice contains $2^M-1$ non-empty subset states and therefore becomes increasingly expensive as $M$ grows.
Scaling to settings with many modalities may require sparse or low-order constructions that evaluate only a structured subset of interactions while retaining the benefits of subset-local computation.
Our formulation also uses a Boolean lattice in which each modality has a binary inclusion state.
Extending the framework to finite distributive lattices could support more structured notions of modality availability, but would require corresponding definitions of covering-edge refinement and interaction order.

% Bibliography
\clearpage
\pdfbookmark[1]{References}{references}
\bibliography{refs}
\bibliographystyle{plainnat}

% Supplementary material
\clearpage
\appendix
\section{Propositions and Proofs}

\subsection{Context Dependence and Higher-Order Interactions}
\label{app:context_equivalence}

\paragraph{Preliminaries.}
Throughout this section, let $\mathcal{R}$ be a finite set, let $\mathcal{Y}$ be a real vector space, and let $\bm{0}$ denote the additive identity of $\mathcal{Y}$.
For a set function $F:2^{\mathcal{R}}\to\mathcal{Y}$, define its M\"obius transform $\mu_F:2^{\mathcal{R}}\to\mathcal{Y}$ by
\begin{equation}
    \mu_F(\mathcal{S})\coloneqq\sum_{\mathcal{T}\subseteq\mathcal{S}}(-1)^{|\mathcal{S}\setminus\mathcal{T}|}F(\mathcal{T}),\qquad \mathcal{S}\subseteq\mathcal{R}.
\end{equation}
For the set function $H_{\bm{x}}$ in \zcref{sec:setup}, the components defined in \zcref{eq:mobius} satisfy $\bm{p}_{\mathcal{S}}=\mu_{H_{\bm{x}}}(\mathcal{S})$ for every non-empty $\mathcal{S}\subseteq[M]$.

\begin{lemma}[M\"obius inversion]\label{lem:mobius_inversion}
    For any set function $F:2^{\mathcal{R}}\to\mathcal{Y}$ and any $\mathcal{U}\subseteq\mathcal{R}$,
    \begin{equation}
        F(\mathcal{U})=\sum_{\mathcal{S}\subseteq\mathcal{U}}\mu_F(\mathcal{S}).
    \end{equation}
\end{lemma}

\begin{proof}
By the definition of $\mu_F$ and a change in the order of summation,
\begin{equation}
    \sum_{\mathcal{S}\subseteq\mathcal{U}}\mu_F(\mathcal{S})
    =\sum_{\mathcal{S}\subseteq\mathcal{U}}\sum_{\mathcal{T}\subseteq\mathcal{S}}(-1)^{|\mathcal{S}\setminus\mathcal{T}|}F(\mathcal{T})
    =\sum_{\mathcal{T}\subseteq\mathcal{U}}F(\mathcal{T})\sum_{\mathcal{T}\subseteq\mathcal{S}\subseteq\mathcal{U}}(-1)^{|\mathcal{S}\setminus\mathcal{T}|}.
\end{equation}
For fixed $\mathcal{T}\subseteq\mathcal{U}$, every $\mathcal{S}$ with $\mathcal{T}\subseteq\mathcal{S}\subseteq\mathcal{U}$ has the unique form $\mathcal{S}=\mathcal{T}\cup\mathcal{Q}$ for some $\mathcal{Q}\subseteq\mathcal{U}\setminus\mathcal{T}$.
Hence,
\begin{equation}
    \sum_{\mathcal{T}\subseteq\mathcal{S}\subseteq\mathcal{U}}(-1)^{|\mathcal{S}\setminus\mathcal{T}|}
    =\sum_{\mathcal{Q}\subseteq\mathcal{U}\setminus\mathcal{T}}(-1)^{|\mathcal{Q}|}.
\end{equation}
The binomial theorem gives a value of $1$ when $\mathcal{T}=\mathcal{U}$ and $0$ otherwise.
Therefore, only the term $\mathcal{T}=\mathcal{U}$ remains, which gives $\sum_{\mathcal{S}\subseteq\mathcal{U}}\mu_F(\mathcal{S})=F(\mathcal{U})$.
\end{proof}

\begin{lemma}[Characterisation of constant set functions]\label{lem:constant_mobius}
    A set function $F:2^{\mathcal{R}}\to\mathcal{Y}$ is constant if and only if $\mu_F(\mathcal{S})=\bm{0}$ for every non-empty $\mathcal{S}\subseteq\mathcal{R}$.
\end{lemma}

\begin{proof}
Suppose first that $F(\mathcal{T})=\bm{c}$ for every $\mathcal{T}\subseteq\mathcal{R}$ and some $\bm{c}\in\mathcal{Y}$.
For every non-empty $\mathcal{S}\subseteq\mathcal{R}$,
\begin{equation}
    \mu_F(\mathcal{S})
    =\bm{c}\sum_{\mathcal{T}\subseteq\mathcal{S}}(-1)^{|\mathcal{S}\setminus\mathcal{T}|}
    =\bm{0},
\end{equation}
where the last equality follows from the binomial theorem.
Conversely, suppose that $\mu_F(\mathcal{S})=\bm{0}$ for every non-empty $\mathcal{S}\subseteq\mathcal{R}$.
By \zcref{lem:mobius_inversion}, every $\mathcal{U}\subseteq\mathcal{R}$ satisfies
\begin{equation}
    F(\mathcal{U})=\sum_{\mathcal{S}\subseteq\mathcal{U}}\mu_F(\mathcal{S})=\mu_F(\varnothing)=F(\varnothing).
\end{equation}
Thus, $F$ is constant.
\end{proof}

\begin{lemma}[M\"obius transform of a marginal contribution]\label{lem:marginal_mobius}
    Let $F:2^{\mathcal{R}}\to\mathcal{Y}$ and fix $m\in\mathcal{R}$.
    Define the marginal set function $\Delta_mF:2^{\mathcal{R}\setminus\{m\}}\to\mathcal{Y}$ by $(\Delta_mF)(\mathcal{V})\coloneqq F(\mathcal{V}\cup\{m\})-F(\mathcal{V})$.
    Then, for every $\mathcal{V}\subseteq\mathcal{R}\setminus\{m\}$,
    \begin{equation}
        \mu_{\Delta_mF}(\mathcal{V})=\mu_F(\mathcal{V}\cup\{m\}).
    \end{equation}
\end{lemma}

\begin{proof}
Fix $\mathcal{V}\subseteq\mathcal{R}\setminus\{m\}$.
Every subset of $\mathcal{V}\cup\{m\}$ either excludes $m$ and has the form $\mathcal{T}$, or includes $m$ and has the form $\mathcal{T}\cup\{m\}$, for a unique $\mathcal{T}\subseteq\mathcal{V}$.
The two corresponding terms in $\mu_F(\mathcal{V}\cup\{m\})$ have opposite signs because
\begin{equation}
    |(\mathcal{V}\cup\{m\})\setminus\mathcal{T}|=|\mathcal{V}\setminus\mathcal{T}|+1
    \quad \text{and} \quad
    |(\mathcal{V}\cup\{m\})\setminus(\mathcal{T}\cup\{m\})|=|\mathcal{V}\setminus\mathcal{T}|.
\end{equation}
Grouping these terms therefore gives
\begin{equation}
    \begin{aligned}
        \mu_F(\mathcal{V}\cup\{m\})
        &=\sum_{\mathcal{T}\subseteq\mathcal{V}}(-1)^{|\mathcal{V}\setminus\mathcal{T}|}\left(F(\mathcal{T}\cup\{m\})-F(\mathcal{T})\right) \\
        &=\sum_{\mathcal{T}\subseteq\mathcal{V}}(-1)^{|\mathcal{V}\setminus\mathcal{T}|}(\Delta_mF)(\mathcal{T}) =\mu_{\Delta_mF}(\mathcal{V}).
    \end{aligned}
\end{equation}
\end{proof}

\propeq*

\begin{proof}
Fix $m\in[M]$ and define $G_m\coloneqq\Delta_mH_{\bm{x}}$ as a set function on $2^{[M]\setminus\{m\}}$.
By \zcref{lem:constant_mobius}, $G_m$ is constant if and only if $\mu_{G_m}(\mathcal{V})=\bm{0}$ for every non-empty $\mathcal{V}\subseteq[M]\setminus\{m\}$.
By \zcref{lem:marginal_mobius},
\begin{equation}
    \mu_{G_m}(\mathcal{V})=\mu_{H_{\bm{x}}}(\mathcal{V}\cup\{m\})=\bm{p}_{\mathcal{V}\cup\{m\}},
\end{equation}
where the last equality holds because $\mathcal{V}\cup\{m\}$ is non-empty.
Consequently, the marginal contribution of modality $m$ is context-independent if and only if
\begin{equation}
    \bm{p}_{\mathcal{V}\cup\{m\}}=\bm{0},\qquad \forall\,\varnothing\neq\mathcal{V}\subseteq[M]\setminus\{m\}.
\end{equation}
The set function $H_{\bm{x}}$ has no context-dependent marginal contribution if and only if this condition holds for every $m\in[M]$.
Every subset $\mathcal{S}\subseteq[M]$ with $|\mathcal{S}|\geqslant2$ can be written as $\mathcal{S}=\mathcal{V}\cup\{m\}$ by choosing any $m\in\mathcal{S}$ and setting $\mathcal{V}=\mathcal{S}\setminus\{m\}$, which is non-empty.
Conversely, every set $\mathcal{V}\cup\{m\}$ with $\varnothing\neq\mathcal{V}\subseteq[M]\setminus\{m\}$ has cardinality at least two.
Hence, $H_{\bm{x}}$ has no context-dependent marginal contribution if and only if $\bm{p}_{\mathcal{S}}=\bm{0}$ for every $\mathcal{S}\subseteq[M]$ with $|\mathcal{S}|\geqslant2$.
Negating both equivalent statements proves the claim.
\end{proof}

\begin{corollary*}[Reconstruction and marginal decomposition]
    For every $\mathcal{U}\subseteq[M]$, the subset state satisfies $\bm{h}_{\mathcal{U}}=\sum_{\varnothing\neq\mathcal{S}\subseteq\mathcal{U}}\bm{p}_{\mathcal{S}}$.
    For every covering edge $e:\mathcal{V}\xrightarrow{+m}\mathcal{V}\cup\{m\}$, its marginal contribution satisfies $\Delta_eH_{\bm{x}}=\sum_{\mathcal{T}\subseteq\mathcal{V}}\bm{p}_{\mathcal{T}\cup\{m\}}$.
\end{corollary*}

\begin{proof}
Applying \zcref{lem:mobius_inversion} to $H_{\bm{x}}$ gives $\bm{h}_{\mathcal{U}}=\sum_{\mathcal{S}\subseteq\mathcal{U}}\mu_{H_{\bm{x}}}(\mathcal{S})$.
The boundary condition $\bm{h}_{\varnothing}=\bm{0}$ gives $\mu_{H_{\bm{x}}}(\varnothing)=\bm{0}$, while $\mu_{H_{\bm{x}}}(\mathcal{S})=\bm{p}_{\mathcal{S}}$ for every non-empty $\mathcal{S}$, which proves the reconstruction identity.
For a covering edge $e:\mathcal{V}\xrightarrow{+m}\mathcal{V}\cup\{m\}$, M\"obius inversion gives
\begin{equation}
    \begin{aligned}
        \Delta_eH_{\bm{x}} = H_{\bm{x}}(\mathcal{V}\cup\{m\})-H_{\bm{x}}(\mathcal{V}) &= \sum_{\mathcal{S}\subseteq\mathcal{V}\cup\{m\}}\mu_{H_{\bm{x}}}(\mathcal{S})-\sum_{\mathcal{S}\subseteq\mathcal{V}}\mu_{H_{\bm{x}}}(\mathcal{S}) \\
        &=\sum_{\mathcal{T}\subseteq\mathcal{V}}\mu_{H_{\bm{x}}}(\mathcal{T}\cup\{m\}) =\sum_{\mathcal{T}\subseteq\mathcal{V}}\bm{p}_{\mathcal{T}\cup\{m\}}.
    \end{aligned}
\end{equation}
This proves the marginal decomposition.
\end{proof}

\begingroup
\setlength{\parskip}{3pt}
\setlength{\abovedisplayskip}{5pt plus 1pt minus 2pt}
\setlength{\belowdisplayskip}{5pt plus 1pt minus 2pt}
\setlength{\abovedisplayshortskip}{1pt}
\setlength{\belowdisplayshortskip}{3pt}
\subsection{Proof of \texorpdfstring{\zcref{prop:dependence}}{Proposition \ref*{prop:dependence}}}
\label{app:proof}

\propdep*

\begin{proof}
For fixed model parameters, write $\bm{h}_{\mathcal{U}}(\bm{x})$ for the state constructed from modality representations $\bm{x}=(\bm{x}_m)_{m\in[M]}$.
We prove by induction on $|\mathcal{U}|$ that, for any non-empty $\mathcal{U}\subseteq[M]$ and any $\bm{x},\bm{x}'$, if $\bm{x}_m=\bm{x}'_m$ for every $m\in\mathcal{U}$, then $\bm{h}_{\mathcal{U}}(\bm{x})=\bm{h}_{\mathcal{U}}(\bm{x}')$.

For the base case, let $\mathcal{U}=\{m\}$.
The refinement on the edge $\varnothing\xrightarrow{+m}\{m\}$ starts from the fixed boundary state $\bm{h}_{\varnothing}=\bm{0}$ and uses only $\bm{x}_m$ as the added-modality representation.
If $\bm{x}_m=\bm{x}'_m$, the two refinements therefore have the same initial state and the same added-modality representation.
An induction over the refinement steps $t=0,\dots,T$ gives $\bm{z}^{(t)}(\bm{x})=\bm{z}^{(t)}(\bm{x}')$ for every $t$, and hence
\begin{equation}
    \bm{h}_{\{m\}}(\bm{x})=\bm{z}_{\varnothing\to\{m\}}(\bm{x})=\bm{z}_{\varnothing\to\{m\}}(\bm{x}')=\bm{h}_{\{m\}}(\bm{x}').
\end{equation}

Now let $r\geqslant2$ and assume the claim holds for every non-empty subset of cardinality smaller than $r$.
Fix $\mathcal{U}\subseteq[M]$ with $|\mathcal{U}|=r$, and suppose that $\bm{x}_m=\bm{x}'_m$ for every $m\in\mathcal{U}$.
For each $m\in\mathcal{U}$, define $\mathcal{V}_m\coloneqq\mathcal{U}\setminus\{m\}$.
Since $|\mathcal{V}_m|=r-1$ and $\bm{x}_j=\bm{x}'_j$ for every $j\in\mathcal{V}_m$, the induction hypothesis gives
\begin{equation}
    \bm{h}_{\mathcal{V}_m}(\bm{x})=\bm{h}_{\mathcal{V}_m}(\bm{x}').
\end{equation}
% Keep the edge update with the conclusion of the induction.
\Needspace{9\baselineskip}
The edge $\mathcal{V}_m\xrightarrow{+m}\mathcal{U}$ starts from this predecessor state and uses $\bm{x}_m$ as its added-modality representation.
Because the predecessor states agree and $\bm{x}_m=\bm{x}'_m$, induction over the refinement steps gives
\begin{equation}
    \bm{z}_{\mathcal{V}_m\to\mathcal{U}}(\bm{x})=\bm{z}_{\mathcal{V}_m\to\mathcal{U}}(\bm{x}')
\end{equation}
for every $m\in\mathcal{U}$.
Applying the subset-state recurrence then yields
\begin{equation}
    \bm{h}_{\mathcal{U}}(\bm{x}) = \frac{1}{|\mathcal{U}|}\sum_{m\in\mathcal{U}}\bm{z}_{\mathcal{U}\setminus\{m\}\to\mathcal{U}}(\bm{x})
    = \frac{1}{|\mathcal{U}|}\sum_{m\in\mathcal{U}}\bm{z}_{\mathcal{U}\setminus\{m\}\to\mathcal{U}}(\bm{x}')
    = \bm{h}_{\mathcal{U}}(\bm{x}').
\end{equation}
Thus $\bm{h}_{\mathcal{U}}$ is unchanged by any change to $(\bm{x}_m)_{m\notin\mathcal{U}}$, so $H_{\bm{x}}(\mathcal{U})=\bm{h}_{\mathcal{U}}$ depends only on $(\bm{x}_m)_{m\in\mathcal{U}}$.
\end{proof}
\endgroup

\begingroup
\linespread{0.98}\selectfont
\setlength{\parskip}{2.8pt plus 0.5pt minus 0.5pt}
\setlength{\abovedisplayskip}{5pt plus 1pt minus 2pt}
\setlength{\belowdisplayskip}{5pt plus 1pt minus 2pt}
\section{Implementation Details}
\label{app:implementation_details}

\paragraph{Configuration of the intra-modality tower.}
For all experiments, we instantiate each $\operatorname{Tower}_m$ as a stack of $L_m$ Pre-LN Transformer encoder blocks~\citep{vaswani2017attention,xiong2020onlayernormalization}.
Each block applies multi-head self-attention followed by a positionwise two-layer feedforward network, with layer normalisation before each sublayer and a residual connection around each sublayer.
The tower preserves the token dimension and feature width, so $\operatorname{Tower}_m:\mathbb{R}^{d_x\times N}\to\mathbb{R}^{d_x\times N}$.
When $L_m=0$, we define $\operatorname{Tower}_m$ as the identity map.

\paragraph{Subset predictor.}
The subset predictor mirrors the global or positionwise output structure of the task predictor in \zcref{sec:readout}, with layer normalisation applied to each subset state before prediction.
Its parameters are shared across all non-empty modality subsets and are separate from the parameters of the final task predictor.
For global tasks, we average the normalised subset state over positions and map the resulting vector to the task output space:
\begin{equation}
    \bm{o}_{\mathcal{U}}^{\mathrm{subset}}
    =
    \bm{W}^{\mathrm{subset}}
    \left(
    \frac{1}{N}\sum_{n=1}^{N}\operatorname{LN}\!\left(\bm{h}_{\mathcal{U}}[n]\right)
    \right)
    +
    \bm{b}^{\mathrm{subset}}.
\end{equation}
For positionwise tasks, this affine map is applied independently at each position:
\begin{equation}
    \bm{o}_{\mathcal{U}}^{\mathrm{subset}}[n]
    =
    \bm{W}^{\mathrm{subset}}
    \operatorname{LN}\!\left(\bm{h}_{\mathcal{U}}[n]\right)
    +
    \bm{b}^{\mathrm{subset}}.
\end{equation}
The same $\bm{W}^{\mathrm{subset}}$ and $\bm{b}^{\mathrm{subset}}$ therefore define $\operatorname{Pred}_{\mathrm{subset}}$ for every non-empty $\mathcal{U}\subseteq[M]$.

\paragraph{Task loss and fixed target prior.}
We choose $\ell_{\mathrm{task}}$ according to the prediction type and apply it to the final task output, every subset output, and the fixed target prior in \zcref{sec:train}.
For global multiclass classification, $\ell_{\mathrm{task}}$ is the cross-entropy loss computed from the predicted logits.
For scalar regression, we use the $L_1$ loss.
For positionwise semantic segmentation, we average the cross-entropy loss over the valid positions of each example:
\begin{equation}
    \ell_{\mathrm{task}}(\bm{o},Y)
    \coloneqq
    \frac{1}{|\mathcal{I}|}
    \sum_{n\in\mathcal{I}}
    \operatorname{CE}\!\left(\bm{o}[n],Y[n]\right),
\end{equation}
where $\mathcal{I}\subseteq[N]$ denotes the set of valid positions.
Each loss is defined per training example before taking the expectations in $\mathcal{L}_{\mathrm{main}}$ and $\mathcal{L}_{\mathrm{subset}}$.

We estimate the fixed input-independent target prior once from the training targets and keep it unchanged during optimisation.
For global multiclass classification, the prior predicts the empirical class distribution of the training set.
Writing $q_c$ for the empirical frequency of class $c$, its loss for target $Y$ is $\ell_{\mathrm{prior}}(Y) = -\log q_Y$.
For scalar regression with $L_1$ loss, $\ell_{\mathrm{prior}}(Y) = |\widetilde{Y}_{\mathrm{train}}-Y|$, where $\widetilde{Y}_{\mathrm{train}}$ is the median training target.
For positionwise semantic segmentation, the prior predicts at every valid position the empirical class distribution computed over all valid training positions.
If $q_c^{\mathrm{seg}}$ denotes this distribution, the corresponding prior loss is
\begin{equation}
    \ell_{\mathrm{prior}}(Y)
    =
    \frac{1}{|\mathcal{I}|}
    \sum_{n\in\mathcal{I}}
    \left(
    -\log q_{Y[n]}^{\mathrm{seg}}
    \right).
\end{equation}
These prior losses provide the input-independent reference used to construct the predictability proxy in \zcref{sec:train}.
\par\endgroup

\begingroup
\linespread{0.98}\selectfont
\setlength{\parskip}{2.8pt plus 0.3pt minus 0.3pt}
\section{Extended Related Work}
\label{app:related_work}

This appendix extends the discussion in \zcref{sec:related_work}.

\nopagebreak[4]
\paragraph{Structured fusion and information flow.}
Tensor Fusion Network takes outer products of constant-augmented modality embeddings to expose unimodal, bimodal, and trimodal terms, while Low-Rank Multimodal Fusion computes tensor fusion using modality-specific factors~\citep{zadeh2017tensorfusion,liu2018efficientlowrank}.
Dynamic Fusion Graph combines subset representations through node-specific networks and sample-dependent edge efficacies computed jointly from unimodal inputs~\citep{zadeh2018multimodallanguage}.
Factorized Multimodal Transformer assigns attention factors to modality combinations and merges their outputs with learned summarisation networks~\citep{zadeh2019factorized}.
Multimodal Residual Optimization sums subset-specific predictions and blocks gradients through lower-order terms, with simultaneous optimisation or sequential freezing of previously trained orders~\citep{wortwein2022beyondadditive}.
Deep Sets pools element embeddings, while Set Transformer uses attention to model dependencies, both targeting permutation-invariant set representations~\citep{zaheer2017deepsets,lee2019settransformer}.
Non-linear transformations after pooling can introduce interactions, so permutation invariance alone leaves interaction order unspecified.
Zorro masks attention to preserve unimodal representations alongside fused representations~\citep{recasens2023zorro}.
\model{} organises fusion into subset-restricted states of identified modalities and constructs them through a shared operator on Boolean-lattice covering edges~(\zcref{sec:construct}).

\paragraph{Context-conditioned attention and gating.}
MulT uses directional cross-modal attention to model dependencies between unaligned sequences, and Perceiver repeatedly aggregates inputs into a latent bottleneck through asymmetric attention~\citep{tsai2019multimodaltransformer,jaegle2021perceiver}.
In Gated Multimodal Units, multiplicative gates regulate modality contributions to hidden activations~\citep{arevalo2017gated}.
Quality-aware Multimodal Fusion uses uncertainty estimates to guide dynamic fusion under varying input quality~\citep{zhang2023provabledynamicfusion}.
\model{} conditions each single-modality extension on a predecessor subset and uses a null attention slot to regulate incoming content~(\zcref{sec:refine}).

\paragraph{Interaction measurement and learning.}
Empirical Multimodally-Additive Projection assesses interactions through an additive approximation of predictions; its image-text experiments show that task accuracy can conceal limited reliance on non-additive interactions~\citep{hessel2020doesmymultimodal}.
MM-SHAP measures modality contributions via Shapley attribution, and InterSHAP quantifies cross-modal interactions through Shapley interaction values~\citep{parcalabescu2023mmshap,wenderoth2025measuringcrossmodal}.
Partial Information Decomposition (PID)~\citep{williams2010pid} distinguishes target-relevant information shared across sources, specific to one source, or available only jointly, termed redundancy, uniqueness, and synergy, respectively~\citep{liang2023quantifying}.
\citet{yang2025efficientquantification} estimate these interaction types at the sample level, while \citet{amit2025quantifying} analyse predictive information in internal multimodal embeddings.
MMoE learns experts for different interaction types and gates their outputs~\citep{yu2024mmoe}.
I$^2$MoE introduces weakly supervised interaction losses and reweights expert contributions for sample-level and dataset-level interpretation~\citep{xin2025i2moe}.
Decomposition-based Multimodal Interaction Learning uses variational modules to separate redundant, unique, and synergistic representation components~\citep{yang2026informationtheoretic}.
The representation-valued components of \model{} organise interactions by subset cardinality; interpreting their higher-order deviations from additivity as PID information types requires additional distributional analysis~(\zcref{sec:readout}).

\paragraph{Set functions and interaction decompositions.}
M\"obius inversion decomposes set functions into subset-indexed components, and discrete lattice derivatives characterise interactions through changes in marginal contributions~\citep{rota1964foundations,grabisch2007derivative}.
For a fixed zero-boundary function, these components reconstruct every subset value exactly, and the absence of components above first order is equivalent to additivity and context-independent marginal contributions~\citep{rota1964foundations,grabisch2007derivative}.
The Shapley--Taylor interaction index extends axiomatic Shapley attribution to feature subsets up to a selected order~\citep{sundararajan2020theshapleytaylor}.
Under a product measure, functional analysis of variance (fANOVA) centres each component with respect to every participating variable, yielding orthogonal functions and additive variance contributions~\citep{sobol2001global}.
In \model{}, exact reconstruction concerns subset states before non-linear readout, and identifying the components with fANOVA terms would require distributional centring beyond samplewise cosine regularisation~(\zcref{sec:readout,sec:train}).

\paragraph{Learning and inference with missing modalities.}
ModDrop randomly omits input channels during training, while HeMIS pools the mean and variance of available modality embeddings for segmentation~\citep{neverova2016moddrop,havaei2016hemis}.
Everything at Once combines a shared fusion transformer with combinatorial contrastive learning to support different modality combinations in video retrieval~\citep{shvetsova2022everythingatonce}.
Flex-MoE couples a learned missing-modality representation bank with availability-aware expert routing~\citep{yun2024flexmoe}.
CMNeXt employs its Self-Query Hub and Parallel Pooling Mixer to fuse a variable set of auxiliary modalities with RGB~\citep{zhang2023delivering}.
For latent-variable inference and multimodal generation, the Multimodal Variational Autoencoder combines observed-modality posterior information through a product-of-experts inference network~\citep{wu2018multimodalgenerative}.
The Generalized Multimodal ELBO combines products of experts associated with modality subsets~\citep{sutter2021generalized}.
For fixed parameters, \model{} preserves all subset states contained in the observed-modality sublattice, supporting discriminative inference across subsets of its fixed modality collection (\zcref{prop:dependence}).

\paragraph{Modality imbalance and optimisation.}
\citet{wang2020whatmakestraining} identify branch-specific differences in overfitting and generalisation and propose Gradient Blending to combine training signals.
Under a specified late-fusion network and data model, \citet{huang2022modalitycompetition} show how joint optimisation can favour learning only some modalities.
On-the-fly Gradient Modulation adjusts modality-specific gradients according to their contributions to the training objective~\citep{peng2022balanced}.
\citet{wu2022characterizing} measure conditional modality utilisation through the accuracy gain from adding a modality and use it to balance learning speeds.
\model{} supervises every non-empty subset through a shared predictor with equal weighting across orders and calibrates edge gates from gains in a monotone predictability proxy~(\zcref{sec:train}).
\par\endgroup

\Needspace{12\baselineskip}
\section{Experimental Details}
\label{app:experimental_details}

\paragraph{Dataset and evaluation details.}
\zcref{tab:dataset_details} summarises the feature sources, input dimensions, evaluated samples, data splits, and reporting protocols for the four benchmarks.

\begin{table}[htbp]
    \centering
    \caption{Dataset and evaluation details for the four benchmarks.}
    \label{tab:dataset_details}
    \tablerows
    \begin{tabular*}{\linewidth}{@{\extracolsep{\fill}\hspace{2pt}}lll@{\hspace{2pt}}}
        \toprule
        \textbf{Dataset}   & \textbf{Item}      & \textbf{Configuration}                                     \\
        \midrule
        \multirow{5}{*}{TCGA-BRCA} & Feature source     & MOGONET preprocessed features                              \\
                           & Feature dimensions & mRNA: 1000, miRNA: 503, DNA: 1000                          \\
                           & Evaluated data     & 875 matched patients                                       \\
                           & Data split         & Stratified five-fold cross-validation                      \\
                           & Reporting          & Fold mean within each seed, mean $\pm$ std across 20 seeds \\
        \midrule
        \multirow{5}{*}{MLOmics-Pan-cancer} & Feature source     & \texttt{Original} features                                 \\
                           & Feature dimensions & mRNA: 3217, miRNA: 383, DNA: 3139, CNV: 3105               \\
                           & Evaluated data     & 8,314 patients                                              \\
                           & Data split         & Stratified five-fold cross-validation                      \\
                           & Reporting          & Fold mean within each seed, mean $\pm$ std across 5 seeds  \\
        \midrule
        \multirow{5}{*}{CMU-MOSI} & Feature source     & Raw words, COVAREP acoustic, Facet visual                  \\
                           & Feature dimensions & Language: 768, acoustic: 5, visual: 20                     \\
                           & Evaluated data     & 2,199 utterances                                           \\
                           & Data split         & 1,284 / 229 / 686 for train / validation / test            \\
                           & Reporting          & Test mean $\pm$ std across 5 seeds                         \\
        \midrule
        \multirow{4}{*}{DeLiVER} & Feature source     & RGB, Depth, Event, LiDAR frames                            \\
                           & Evaluated data     & 7,885 front-view samples                                   \\
                           & Data split         & 3,983 / 2,005 / 1,897 for train / validation / test        \\
                           & Reporting          & Validation mIoU mean $\pm$ std across 3 seeds              \\
        \bottomrule
    \end{tabular*}
\end{table}

For TCGA-BRCA, we use the preprocessed cohort distributed with MOGONET and retain patients with matched mRNA expression, DNA methylation, miRNA expression, and PAM50 subtype labels~\citep{wang2021mogonet}.
For MLOmics-Pan-cancer, we use the \texttt{Original} feature version containing the four omics types for 32 cancer classes~\citep{yang2025mlomics}.
For both multiomics benchmarks, we compute each metric on every held-out fold, average the five fold scores within each seed, and report the mean and standard deviation across seeds.
On MLOmics-Pan-cancer, PREC denotes multiclass precision weighted by class support, while NMI and ARI measure agreement between the predicted and ground-truth class assignments.

CMU-MOSI follows the official split by source video, which keeps all segments from the same video within one split~\citep{zadeh2016mosi,zadeh2018multiattention}.
For ACC$_7$, we clip continuous predictions to $[-3,3]$ and round the predictions and targets to the nearest integer sentiment level.
For the binary evaluations, \textit{has0} separates negative scores from non-negative scores, while \textit{non0} removes zero targets and separates negative scores from positive scores.
The corresponding binary $F_1$ scores use support-weighted averaging.
MAE and Pearson correlation are computed directly from the continuous sentiment predictions and targets.

For DeLiVER, we follow the front-view semantic segmentation protocol with 25 classes~\citep{zhang2023delivering}.
As in the StitchFusion baseline, we report mIoU on the official validation split~\citep{li2025stitchfusion}.

\paragraph{Data processing and training configuration.}
TCGA-BRCA retains the feature scaling supplied with the preprocessed MOGONET features~\citep{wang2021mogonet}.
For MLOmics-Pan-cancer, we retain the supplied $z$-score normalisation of the \texttt{Original} feature set without additional feature selection~\citep{yang2025mlomics}.
Each omics modality initially forms one token from its complete feature vector.
We apply a Perceiver-style resampler with four learned latent queries to produce four modality tokens before fusion~\citep{jaegle2021perceiver}.

\Needspace{11\baselineskip}
For CMU-MOSI, we encode the segment transcript with fine-tuned \texttt{BERT-base-uncased} and use its contextual hidden states as the language representation~\citep{devlin2019bert}.
We use 5-dimensional COVAREP acoustic features and 20-dimensional Facet visual features from the word-aligned CMU Multimodal SDK representation~\citep{zadeh2018multiattention}.
When BERT splits a source word into multiple WordPiece tokens, we replicate the acoustic and visual vector aligned to that word at each corresponding WordPiece position~\citep{rahman2020integrating}.
We assign zero acoustic and visual vectors to special-token and padding positions and truncate or pad each sequence to 50 positions~\citep{rahman2020integrating}.
The resulting padding mask is applied to attention operations involving the~MOSI~sequences.

For DeLiVER, we retain the input processing, image resolution, and data augmentation protocol of StitchFusion~\citep{li2025stitchfusion}.
The integration of \model{} with the segmentation architecture is described separately below.

We run TCGA-BRCA, MLOmics-Pan-cancer, and CMU-MOSI experiments on one NVIDIA GeForce RTX 4090 and DeLiVER experiments on one NVIDIA A100.
\zcref{tab:model_configuration} summarises the benchmark-specific fusion configuration and objective coefficients used in the reported experiments.

\begin{table}[htbp]
    \centering
    \caption{Model configuration across the evaluation benchmarks.}
    \label{tab:model_configuration}
    \tablerows
    \begin{tabular*}{\linewidth}{@{\extracolsep{\fill}\hspace{2pt}}lcccc@{\hspace{2pt}}}
        \toprule
        \textbf{Configuration}      & \textbf{TCGA-BRCA} & \textbf{MLOmics-Pan-cancer} & \textbf{CMU-MOSI}    & \textbf{DeLiVER} \\
        \midrule
        Encoder or backbone         & Perceiver          & Perceiver                   & BERT-base (language) & StitchFusion     \\
        Tokens $N$                  & 4                  & 4                           & 50                   & Spatial tokens   \\
        \tableSymbol{$\operatorname{Tower}_m$}    & Identity           & Identity                    & Self-attention       & Identity         \\
        \tableSymbol{$d_x$}                       & 128                & 128                         & 256                  & 64               \\
        \tableSymbol{$d_h$}                       & 128                & 128                         & 256                  & 64               \\
        \tableSymbol{$d_u$}                       & 128                & 128                         & 256                  & 64               \\
        Attention neighbourhood     & Global             & Global                      & Global               & Pointwise        \\
        \tableSymbol{$\lambda_{\mathrm{subset}}$} & 1.0                & 1.0                         & 1.0                  & 1.0              \\
        \tableSymbol{$\lambda_{\mathrm{gate}}$}   & 0.2                & 0.2                         & 1.0                  & 0.0              \\
        \tableSymbol{$\lambda_{\mathrm{decorr}}$} & 0.2                & 0.2                         & 1.0                  & 0.0              \\
        \bottomrule
    \end{tabular*}
\end{table}

\setlength{\abovedisplayshortskip}{4pt plus 1pt minus 1pt}
\setlength{\belowdisplayshortskip}{6pt plus 1pt minus 2pt}
\paragraph{StitchFusion integration details.}
We integrate \model{} into the StitchFusion architecture~\citep{li2025stitchfusion} by replacing the attention-side MultiAdapter injection at selected Transformer blocks.
Let $\bm{x}^{(b)}_m \in \mathbb{R}^{d_b \times N_b}$ denote the tokens of modality $m$ entering block $b$, and let $\bm{z}^{(b)}_m$ denote the state after the self-attention residual:
\begin{equation}
    \bm{z}^{(b)}_m = \bm{x}^{(b)}_m + \operatorname{DropPath}\!\left(\operatorname{Attn}_b\!\left(\operatorname{LN}_1\!\left(\bm{x}^{(b)}_m\right)\right)\right).
\end{equation}
At this point, StitchFusion injects a MultiAdapter message from every source modality $i$ into every target modality $j\neq i$~\citep{li2025stitchfusion}, which can be written as
\begin{equation}
    \bm{z}^{(b)}_j \leftarrow \bm{z}^{(b)}_j + \sum_{i\neq j}\operatorname{DropPath}\!\left(\operatorname{Ada}^{(b)}_{i\to j}\!\left(\operatorname{LN}_1\!\left(\bm{x}^{(b)}_i\right)\right)\right).
\end{equation}
This interface contains $M(M-1)$ directed single-source messages for $M$ modality streams.
We replace these messages with $M$ joint leave-one-out updates, one for each target modality.
For target $j$, define its source set as
\begin{equation}
    \mathcal{S}_j \coloneqq [M]\setminus\{j\}, \qquad |\mathcal{S}_j|=M-1.
\end{equation}
At each selected block, \model{} receives the same pre-attention normalised source tokens used by the original attention-side MultiAdapter, namely $\bm{e}^{(b)}_m \coloneqq \operatorname{LN}_1(\bm{x}^{(b)}_m)$.
A shared truncated lattice trunk constructs the subset states
\begin{equation}
    \left\{\bm{h}^{(b)}_{\mathcal{U}}:\varnothing\neq\mathcal{U}\subsetneq[M]\right\},
\end{equation}
so the construction stops at order $M-1$ and reuses every overlapping subset state across the $M$ leave-one-out source sets.
For each target $j$, the M\"obius readout is restricted to the sublattice induced by $\mathcal{S}_j$:
\begin{equation}
    \bm{r}^{(b)}_{-j} \coloneqq \operatorname{Readout}_b\!\left(\left\{\bm{h}^{(b)}_{\mathcal{U}}:\varnothing\neq\mathcal{U}\subseteq\mathcal{S}_j\right\}\right) \in \mathbb{R}^{d_u\times N_b}.
\end{equation}
\Needspace{7\baselineskip}
The $M$ leave-one-out evaluations share M\"obius readout parameters within a block, while different Transformer blocks use independent \model{} parameters.
Each leave-one-out representation is mapped to the target stream through a zero-initialised residual projection:
\begin{equation}
    \bm{\delta}^{(b)}_j = \bm{W}^{\mathrm{inj}}_{b,j}\bm{r}^{(b)}_{-j}+\bm{b}^{\mathrm{inj}}_{b,j}, \qquad \bm{W}^{\mathrm{inj}}_{b,j}\leftarrow \bm{0}, \qquad \bm{b}^{\mathrm{inj}}_{b,j}\leftarrow \bm{0}.
\end{equation}
We inject this residual through the original stochastic-depth path before the block MLP:
\begin{equation}
    \bm{z}^{(b)}_j \leftarrow \bm{z}^{(b)}_j+\operatorname{DropPath}\!\left(\bm{\delta}^{(b)}_j\right).
\end{equation}
The zero initialisation makes the added \model{} branch contribute zero at the start of training.
For DeLiVER with $\{\mathrm{R},\mathrm{D},\mathrm{E},\mathrm{L}\}$ denoting RGB, Depth, Event, and LiDAR, respectively, the four information flows are
\begin{equation}
    \{\mathrm{D},\mathrm{E},\mathrm{L}\}\to\mathrm{R}, \qquad \{\mathrm{R},\mathrm{E},\mathrm{L}\}\to\mathrm{D}, \qquad \{\mathrm{R},\mathrm{D},\mathrm{L}\}\to\mathrm{E}, \qquad \{\mathrm{R},\mathrm{D},\mathrm{E}\}\to\mathrm{L}.
\end{equation}
Thus, each target receives one jointly fused residual from the other $M-1$ modalities.
Following the DeLiVER StitchFusion configuration~\citep{li2025stitchfusion}, we apply this replacement to every Transformer block in the last two MiT stages.
We retain the original MLP-side MultiAdapter injection and the remaining StitchFusion encoder and decoder \mbox{computations unchanged.}

\begingroup
\setlength{\parskip}{6.5pt plus 0.5pt minus 0.5pt}
\paragraph{Ablation specifications.}

All variants follow the full model's data splits and training protocol~(\zcref{sec:train}).

(A1) \emph{Removing predecessor context conditioning.}
We remove the predecessor state from the input to edge refinement and retain the recursive subset construction.
For each edge $\mathcal{V}\xrightarrow{+m}\mathcal{U}$, we initialise refinement at zero and add $\bm{h}_{\mathcal{V}}$ after the final refinement step.
\begin{equation}
    \begin{aligned}
        \bar{\bm{z}}_m^{(0)} &\coloneqq \bm{0}, \qquad \bar{\bm{z}}_m^{(t+1)} \coloneqq f\!\left(\bar{\bm{z}}_m^{(t)};\bm{x}_m\right), \quad t=0,\dots,T-1, \\
        \bm{z}_{\mathcal{V}\to\mathcal{U}}^{\mathrm{A1}} &\coloneqq \bm{h}_{\mathcal{V}}+\bar{\bm{z}}_m^{(T)}.
    \end{aligned}
\end{equation}
The refinement operator and number of steps remain unchanged.
We retain the predecessor averaging rule in \zcref{sec:construct} and the readout in \zcref{sec:readout}.

(A2) \emph{Removing M\"obius inversion from the readout.}
Each cumulative subset state passes directly to its order-specific~\mbox{projection}.
\begin{equation}
    \bm{u}_{\mathcal{S}}^{\mathrm{A2}} \coloneqq \bm{W}^{\mathrm{mob}}_r\bm{h}_{\mathcal{S}}, \qquad \mathcal{S}\in\mathcal{G}_r.
\end{equation}
The subset construction, order aggregation, cross-order residual fusion, and task predictor remain unchanged.
We still compute $\bm{p}_{\mathcal{S}}$ by M\"obius inversion for the component decorrelation loss.

(A3) \emph{Removing identity preservation.}
We remove $-\phi(\operatorname{LN}(\bm{z}^{(t)}))$ and $-\psi(\operatorname{LN}([\bm{c}_{r-1};\bm{0}]))$ from edge refinement and cross-order residual fusion, respectively.
The recurrences use the following updates.
\begin{equation}
    \begin{aligned}
        \bm{z}^{(t+1)} &\coloneqq \bm{z}^{(t)}+\bm{a}^{(t)}+\phi\!\left(\operatorname{LN}\!\left(\bm{z}^{(t)}+\bm{a}^{(t)}\right)\right), \\
        \bm{c}_r &\coloneqq \bm{c}_{r-1}+\bm{g}_r+\psi\!\left(\operatorname{LN}\!\left([\bm{c}_{r-1};\bm{g}_r]\right)\right).
    \end{aligned}
\end{equation}
Both updates retain their residual additions and the remaining feedforward terms.

(A4) \emph{Removing intermediate subset states.}
We remove every subset state $\bm{h}_{\mathcal{U}}$ with $1<|\mathcal{U}|<M$, together with its computation, supervision, and reuse.
The retained unimodal states $\{\bm{h}_{\{m\}}\}_{m=1}^{M}$ connect directly to the full-set state $\bm{h}_{[M]}$ through a star topology.

(L1) \emph{Removing the gate calibration loss.}
We set $\lambda_{\mathrm{gate}}=0$.
The null attention slot and the resulting edge gates remain part of the model.

(L2) \emph{Removing the component decorrelation loss.}
We set $\lambda_{\mathrm{decorr}}=0$.
The M\"obius decomposition and readout remain~unchanged.

\par\endgroup
\Needspace{21\baselineskip}
\paragraph{Inference with missing modalities.}
\label{app:missing_inference}

All models retain their full-modality training parameters throughout evaluation.
We perform no subset-specific retraining or test-time adaptation.
For sample $i$, let $\mathcal{O}_i\subseteq[M]$ denote the observed modalities, with $|\mathcal{O}_i|=M-1$ in every evaluated condition.
Dataset-level missingness fixes one unavailable modality across the evaluation set and repeats the evaluation for each modality.
For heterogeneous missingness, we uniformly shuffle a balanced list of modality indices and assign one index to each sample without using target labels.
The numbers of samples assigned to any two modalities differ by at most one.

At the fusion-module level, \model{} computes representations for the observed modalities and constructs every non-empty subset state $\bm{h}_{\mathcal{U}}$ with $\mathcal{U}\subseteq\mathcal{O}_i$ using the recurrence in \zcref{sec:construct}.
The boundary state remains $\bm{h}_{\varnothing}=\bm{0}$.
For fixed parameters and input representations, \zcref{prop:dependence} guarantees that these states equal their counterparts in the full lattice.
M\"obius inversion uses only states indexed by $\mathcal{T}\subseteq\mathcal{S}$, so each retained component $\bm{p}_{\mathcal{S}}$ also equals its full-lattice~counterpart.

A readout over $\mathcal{O}_i$ groups the available components by order as $\mathcal{G}_r(\mathcal{O}_i)\coloneqq\{\mathcal{S}\subseteq\mathcal{O}_i:|\mathcal{S}|=r\}$.
For $r=1,\dots,|\mathcal{O}_i|$, we retain the trained projection $\bm{u}_{\mathcal{S}}=\bm{W}^{\mathrm{mob}}_r\bm{p}_{\mathcal{S}}$ and transformation $\chi$ and normalise by the square root of the number of available components:
\begin{equation}
    \bm{g}_r^{(\mathcal{O}_i)}=\frac{1}{\sqrt{|\mathcal{G}_r(\mathcal{O}_i)|}}\sum_{\mathcal{S}\in\mathcal{G}_r(\mathcal{O}_i)}\left(\bm{u}_{\mathcal{S}}+\chi\!\left(\bm{u}_{\mathcal{S}}\right)\right).
\end{equation}
Starting from $\bm{c}_0^{(\mathcal{O}_i)}=\bm{0}$, we apply the cross-order recurrence in \zcref{sec:readout} through order $|\mathcal{O}_i|$.
For the multiomics classifiers, we average the final state $\bm{c}_{|\mathcal{O}_i|}^{(\mathcal{O}_i)}$ over token positions and apply the trained task predictor.
The label-dependent quantities $a_{\mathcal{U}}$ and $A_{\mathcal{U}}$ serve gate calibration only during training.

For baselines with a native modality-subset interface, we provide the observed modalities through that interface.
When a baseline requires a fixed input signature, we replace the unavailable preprocessed input with an all-zero tensor of~the~same~shape.

\FloatBarrier{}
\normalsize
\section{Additional Ablation Results}
\label{app:ablation_diagnostics}

\subsection{Complete Ablation Task Metrics}
\label{app:ablation_task_metrics}
\zcref{tab:ablation_omics_full,tab:ablation_mosi_full} report all task metrics as defined in the main experiments.
Means and standard deviations are calculated across the seeds used for the corresponding main ablation results.

\begin{table}[!htbp]
    \centering
    \caption{Complete ablation task metrics on the two multiomics benchmarks.}
    \label{tab:ablation_omics_full}
    \tablerows
    \begin{tabular*}{\linewidth}{@{\extracolsep{\fill}\hspace{2pt}}lccccccccc@{\hspace{2pt}}}
        \toprule
        \spanningHead{3}{Variant} &
        \multicolumn{3}{c}{\textbf{TCGA-BRCA}}
                         &
        \multicolumn{6}{c}{\textbf{MLOmics-Pan-cancer}} \\
        \cmidrule(lr){2-4}
        \cmidrule(lr){5-10}
        & ACC & w.$F_1$ & m.$F_1$ & ACC & w.$F_1$ & m.$F_1$ & PREC & NMI & ARI \\
         & (\pc) \uu & (\pc) \uu & (\pc) \uu & (\pc) \uu & (\pc) \uu & (\pc) \uu & (\pc) \uu & (\pc) \uu & (\pc) \uu \\
        \midrule
        Full & \textbf{\stackedEstimate{89.39}{0.33}} & \textbf{\stackedEstimate{89.75}{0.42}} & \textbf{\stackedEstimate{87.08}{0.51}} & \textbf{\stackedEstimate{97.71}{0.08}} & \textbf{\stackedEstimate{97.56}{0.09}} & \textbf{\stackedEstimate{95.26}{0.17}} & \textbf{\stackedEstimate{97.60}{0.09}} & \textbf{\stackedEstimate{97.37}{0.08}} & \textbf{\stackedEstimate{96.83}{0.13}} \\
        \midrule
        A1 & \stackedEstimate{85.97}{0.46} & \stackedEstimate{86.38}{0.58} & \stackedEstimate{83.60}{0.68} & \stackedEstimate{95.76}{0.05} & \stackedEstimate{95.42}{0.09} & \stackedEstimate{92.59}{0.14} & \stackedEstimate{96.07}{0.11} & \stackedEstimate{95.52}{0.10} & \stackedEstimate{94.82}{0.12}          \\
        A2 & \stackedEstimate{88.15}{0.70} & \stackedEstimate{88.57}{0.78} & \stackedEstimate{85.65}{0.84} & \stackedEstimate{96.68}{0.08} & \stackedEstimate{96.27}{0.06} & \stackedEstimate{93.37}{0.09} & \stackedEstimate{96.66}{0.07} & \stackedEstimate{96.28}{0.06} & \stackedEstimate{95.69}{0.09}          \\
        A3 & \stackedEstimate{87.17}{0.85} & \stackedEstimate{87.56}{0.91} & \stackedEstimate{84.64}{0.95} & \stackedEstimate{95.89}{0.10} & \stackedEstimate{95.66}{0.13} & \stackedEstimate{93.14}{0.19} & \stackedEstimate{96.18}{0.12} & \stackedEstimate{96.16}{0.09} & \stackedEstimate{95.51}{0.14}          \\
        A4 & \stackedEstimate{84.60}{0.52} & \stackedEstimate{85.04}{0.55} & \stackedEstimate{81.75}{0.68} & \stackedEstimate{94.70}{0.04} & \stackedEstimate{94.19}{0.09} & \stackedEstimate{91.18}{0.11} & \stackedEstimate{94.80}{0.08} & \stackedEstimate{94.94}{0.09} & \stackedEstimate{94.23}{0.10}          \\
        \midrule
        L1 & \stackedEstimate{86.80}{0.43} & \stackedEstimate{87.21}{0.48} & \stackedEstimate{84.17}{0.50} & \stackedEstimate{95.78}{0.06} & \stackedEstimate{95.54}{0.07} & \stackedEstimate{92.79}{0.09} & \stackedEstimate{96.15}{0.09} & \stackedEstimate{96.14}{0.10} & \stackedEstimate{95.46}{0.15}          \\
        L2 & \stackedEstimate{88.32}{0.34} & \stackedEstimate{88.76}{0.41} & \stackedEstimate{85.83}{0.45} & \stackedEstimate{96.50}{0.04} & \stackedEstimate{96.16}{0.04} & \stackedEstimate{93.23}{0.10} & \stackedEstimate{96.51}{0.07} & \stackedEstimate{96.23}{0.07} & \stackedEstimate{95.56}{0.08}          \\
        L3 & \stackedEstimate{87.51}{0.39} & \stackedEstimate{87.89}{0.50} & \stackedEstimate{85.14}{0.58} & \stackedEstimate{95.33}{0.10} & \stackedEstimate{95.21}{0.12} & \stackedEstimate{92.45}{0.17} & \stackedEstimate{95.55}{0.13} & \stackedEstimate{95.49}{0.09} & \stackedEstimate{94.71}{0.12} \\
        \midrule
        A1 + L3 & \stackedEstimate{84.88}{0.65} & \stackedEstimate{85.31}{0.71} & \stackedEstimate{82.33}{0.84} & \stackedEstimate{95.01}{0.12} & \stackedEstimate{94.79}{0.13} & \stackedEstimate{91.83}{0.20} & \stackedEstimate{95.10}{0.16} & \stackedEstimate{95.32}{0.13} & \stackedEstimate{94.53}{0.21} \\
        \bottomrule
    \end{tabular*}
\end{table}

\begin{table}[!htbp]
    \centering
    \caption{Complete ablation task metrics on CMU-MOSI.}
    \label{tab:ablation_mosi_full}
    \tablerows
    \begin{tabular*}{\linewidth}{@{\extracolsep{\fill}\hspace{2pt}}lccccc@{\hspace{2pt}}}
        \toprule
        \textbf{Variant} & MAE \dd                  & Corr \uu                 & ACC$_7$ (\pc) \uu       & ACC$_2$ (\textit{has0} / \textit{non0}) (\pc) \uu & $F_1$ (\textit{has0} / \textit{non0}) (\pc) \uu \\
        \midrule
        Full & \textbf{0.662\textpm{}0.007} & \textbf{0.823\textpm{}0.005} & \textbf{50.95\textpm{}1.30} & \textbf{86.17\textpm{}0.70 / 88.66\textpm{}0.58} & \textbf{86.15\textpm{}0.65 / 88.61\textpm{}0.57}        \\
        \midrule
        A1 & 0.709\textpm{}0.011 & 0.795\textpm{}0.005 & 45.42\textpm{}2.02 & 82.76\textpm{}0.95 / 84.94\textpm{}0.76 & 82.83\textpm{}0.93 / 84.91\textpm{}0.76                 \\
        A2 & 0.674\textpm{}0.005 & 0.817\textpm{}0.004 & 48.61\textpm{}2.24 & 84.76\textpm{}1.00 / 87.48\textpm{}0.60 & 84.81\textpm{}0.94 / 87.44\textpm{}0.57                 \\
        A3 & 0.689\textpm{}0.006 & 0.807\textpm{}0.004 & 47.03\textpm{}1.85 & 84.49\textpm{}0.57 / 86.67\textpm{}0.51 & 84.57\textpm{}0.57 / 86.64\textpm{}0.53                 \\
        A4 & 0.710\textpm{}0.008 & 0.792\textpm{}0.005 & 44.30\textpm{}1.99 & 82.32\textpm{}0.37 / 84.30\textpm{}0.25 & 82.40\textpm{}0.38 / 84.28\textpm{}0.27                 \\
        \midrule
        L1 & 0.680\textpm{}0.004 & 0.810\textpm{}0.005 & 47.93\textpm{}1.06 & 84.55\textpm{}0.49 / 86.83\textpm{}0.27 & 84.68\textpm{}0.44 / 86.82\textpm{}0.23                 \\
        L2 & 0.671\textpm{}0.005 & 0.819\textpm{}0.003 & 49.11\textpm{}1.31 & 85.03\textpm{}0.85 / 87.76\textpm{}0.58 & 85.13\textpm{}0.72 / 87.80\textpm{}0.49                 \\
        L3 & 0.714\textpm{}0.012 & 0.791\textpm{}0.004 & 44.61\textpm{}1.39 & 82.54\textpm{}0.83 / 84.52\textpm{}0.76 & 82.63\textpm{}0.71 / 84.52\textpm{}0.69        \\
        \midrule
        A1 + L3 & 0.722\textpm{}0.013 & 0.785\textpm{}0.006 & 42.68\textpm{}2.03 & 81.57\textpm{}1.13 / 83.69\textpm{}0.92 & 81.64\textpm{}0.94 / 83.67\textpm{}0.80        \\
        \bottomrule
    \end{tabular*}
\end{table}

\FloatBarrier
\subsection{Structural Diagnostics of Ablation Variants}
\label{app:structural_diagnostics}

We evaluate the four ablation variants with structural diagnostics on the held-out evaluation splits and trained checkpoints from the main ablation study.
We compute each diagnostic over the complete evaluation split for each seed and then average across seeds.
When a diagnostic requires one vector per sample, we average tokenwise states over valid positions using the task output's positional mask.

\setlength{\abovedisplayskip}{9pt plus 1pt minus 2pt}
\setlength{\belowdisplayskip}{9pt plus 1pt minus 2pt}
\setlength{\abovedisplayshortskip}{5pt plus 1pt minus 1pt}
\setlength{\belowdisplayshortskip}{7pt plus 1pt minus 2pt}
\paragraph{A1.}
We quantify cross-modal interactions with global InterSHAP, which applies the Shapley Interaction Index to modality coalitions and measures the fraction of model behaviour attributed to interactions~\citep{wenderoth2025measuringcrossmodal}.
For a sample $a$, modalities $i$ and $j$, and a context subset $\mathcal{S}\subseteq[M]\setminus\{i,j\}$, we compute
\begin{equation}
\Delta_{ij}^{(a)}(\mathcal{S}) = v^{(a)}(\mathcal{S}\cup\{i,j\}) - v^{(a)}(\mathcal{S}\cup\{i\}) - v^{(a)}(\mathcal{S}\cup\{j\}) + v^{(a)}(\mathcal{S}),
\end{equation}
where $v^{(a)}(\mathcal{S})$ denotes one scalar output component obtained when only modalities in $\mathcal{S}$ are available.
For $\mathcal{S}=\varnothing$, we use the fixed target prior predictor as the coalition output.
The Shapley interaction between modalities $i$ and $j$ is
\begin{equation}
\phi_{ij}^{(a)} = \sum_{\mathcal{S}\subseteq[M]\setminus\{i,j\}} \frac{|\mathcal{S}|!(M-|\mathcal{S}|-2)!}{2(M-1)!}\Delta_{ij}^{(a)}(\mathcal{S}).
\end{equation}
We enumerate all modality coalitions and follow the global InterSHAP aggregation over samples and model outputs.
We use final class probabilities for classification and standardised scalar predictions for regression.
Every non-empty coalition is evaluated via the native subset inference path.
\zcref{tab:structural_diagnostics} reports the global InterSHAP scores.
The consistently higher InterSHAP scores of the full model indicate stronger context-dependent cross-modal interactions~in~its~output.

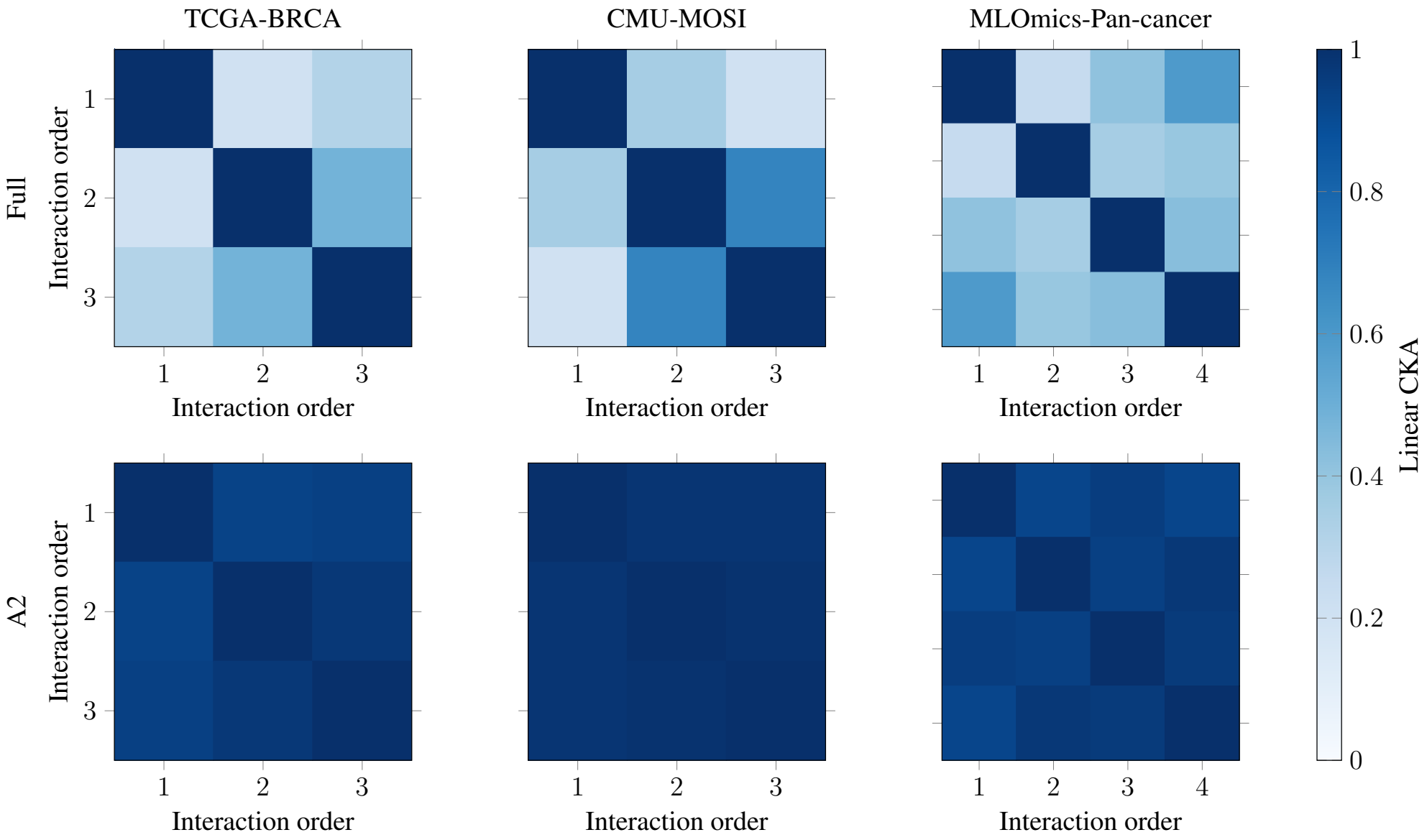
\begin{figure}[!t]
    \centering
    \resizebox{0.795\linewidth}{!}{%
    \begin{tikzpicture}[font=\large]
        \begin{axis}[
            name=brcafull,
            at={(0cm,0cm)},
            anchor=north west,
            scale only axis,
            width=4.6cm,
            height=4.6cm,
            xmin=0.5,
            xmax=3.5,
            ymin=0.5,
            ymax=3.5,
            xtick={1,2,3},
            ytick={1,2,3},
            xticklabels={$1$,$2$,$3$},
            yticklabels={$3$,$2$,$1$},
            xlabel={Interaction order},
            ylabel={Interaction order},
            title={TCGA-BRCA},
            axis on top,
            enlargelimits=false,
            colormap/Blues-9,
            point meta min=0,
            point meta max=1,
            tick align=outside,
        ]
            \addplot[
                matrix plot*,
                mesh/cols=3,
                point meta=explicit,
            ] coordinates {
                (1,3) [1.00] (2,3) [0.20] (3,3) [0.31]
                (1,2) [0.20] (2,2) [1.00] (3,2) [0.48]
                (1,1) [0.31] (2,1) [0.48] (3,1) [1.00]
            };
        \end{axis}

        \begin{axis}[
            name=mosifull,
            at={(6.4cm,0cm)},
            anchor=north west,
            scale only axis,
            width=4.6cm,
            height=4.6cm,
            xmin=0.5,
            xmax=3.5,
            ymin=0.5,
            ymax=3.5,
            xtick={1,2,3},
            ytick={1,2,3},
            xticklabels={$1$,$2$,$3$},
            yticklabels={},
            xlabel={Interaction order},
            title={CMU-MOSI},
            axis on top,
            enlargelimits=false,
            colormap/Blues-9,
            point meta min=0,
            point meta max=1,
            tick align=outside,
        ]
            \addplot[
                matrix plot*,
                mesh/cols=3,
                point meta=explicit,
            ] coordinates {
                (1,3) [1.00] (2,3) [0.35] (3,3) [0.20]
                (1,2) [0.35] (2,2) [1.00] (3,2) [0.68]
                (1,1) [0.20] (2,1) [0.68] (3,1) [1.00]
            };
        \end{axis}

        \begin{axis}[
            name=pancancerfull,
            at={(12.8cm,0cm)},
            anchor=north west,
            scale only axis,
            width=4.6cm,
            height=4.6cm,
            xmin=0.5,
            xmax=4.5,
            ymin=0.5,
            ymax=4.5,
            xtick={1,2,3,4},
            ytick={1,2,3,4},
            xticklabels={$1$,$2$,$3$,$4$},
            yticklabels={},
            xlabel={Interaction order},
            title={MLOmics-Pan-cancer},
            axis on top,
            enlargelimits=false,
            colormap/Blues-9,
            point meta min=0,
            point meta max=1,
            tick align=outside,
        ]
            \addplot[
                matrix plot*,
                mesh/cols=4,
                point meta=explicit,
            ] coordinates {
                (1,4) [1.00] (2,4) [0.25] (3,4) [0.41] (4,4) [0.59]
                (1,3) [0.25] (2,3) [1.00] (3,3) [0.35] (4,3) [0.39]
                (1,2) [0.41] (2,2) [0.35] (3,2) [1.00] (4,2) [0.43]
                (1,1) [0.59] (2,1) [0.39] (3,1) [0.43] (4,1) [1.00]
            };
        \end{axis}

        \begin{axis}[
            name=brcaa2,
            at={(0cm,-6.4cm)},
            anchor=north west,
            scale only axis,
            width=4.6cm,
            height=4.6cm,
            xmin=0.5,
            xmax=3.5,
            ymin=0.5,
            ymax=3.5,
            xtick={1,2,3},
            ytick={1,2,3},
            xticklabels={$1$,$2$,$3$},
            yticklabels={$3$,$2$,$1$},
            xlabel={Interaction order},
            ylabel={Interaction order},
            axis on top,
            enlargelimits=false,
            colormap/Blues-9,
            point meta min=0,
            point meta max=1,
            tick align=outside,
        ]
            \addplot[
                matrix plot*,
                mesh/cols=3,
                point meta=explicit,
            ] coordinates {
                (1,3) [1.00] (2,3) [0.93] (3,3) [0.94]
                (1,2) [0.93] (2,2) [1.00] (3,2) [0.97]
                (1,1) [0.94] (2,1) [0.97] (3,1) [1.00]
            };
        \end{axis}

        \begin{axis}[
            name=mosia2,
            at={(6.4cm,-6.4cm)},
            anchor=north west,
            scale only axis,
            width=4.6cm,
            height=4.6cm,
            xmin=0.5,
            xmax=3.5,
            ymin=0.5,
            ymax=3.5,
            xtick={1,2,3},
            ytick={1,2,3},
            xticklabels={$1$,$2$,$3$},
            yticklabels={},
            xlabel={Interaction order},
            axis on top,
            enlargelimits=false,
            colormap/Blues-9,
            point meta min=0,
            point meta max=1,
            tick align=outside,
        ]
            \addplot[
                matrix plot*,
                mesh/cols=3,
                point meta=explicit,
            ] coordinates {
                (1,3) [1.00] (2,3) [0.98] (3,3) [0.98]
                (1,2) [0.98] (2,2) [1.00] (3,2) [0.99]
                (1,1) [0.98] (2,1) [0.99] (3,1) [1.00]
            };
        \end{axis}

        \begin{axis}[
            name=pancancera2,
            at={(12.8cm,-6.4cm)},
            anchor=north west,
            scale only axis,
            width=4.6cm,
            height=4.6cm,
            xmin=0.5,
            xmax=4.5,
            ymin=0.5,
            ymax=4.5,
            xtick={1,2,3,4},
            ytick={1,2,3,4},
            xticklabels={$1$,$2$,$3$,$4$},
            yticklabels={},
            xlabel={Interaction order},
            axis on top,
            enlargelimits=false,
            colormap/Blues-9,
            point meta min=0,
            point meta max=1,
            tick align=outside,
        ]
            \addplot[
                matrix plot*,
                mesh/cols=4,
                point meta=explicit,
            ] coordinates {
                (1,4) [1.00] (2,4) [0.92] (3,4) [0.95] (4,4) [0.92]
                (1,3) [0.92] (2,3) [1.00] (3,3) [0.94] (4,3) [0.97]
                (1,2) [0.95] (2,2) [0.94] (3,2) [1.00] (4,2) [0.96]
                (1,1) [0.92] (2,1) [0.97] (3,1) [0.96] (4,1) [1.00]
            };
        \end{axis}

        \begin{axis}[
            hide axis,
            scale only axis,
            width=0.01cm,
            height=0.01cm,
            xmin=0.5,
            xmax=2.5,
            ymin=0.5,
            ymax=2.5,
            colormap/Blues-9,
            point meta min=0,
            point meta max=1,
            colorbar,
            colorbar style={
                at={(18.3cm,0cm)},
                anchor=north west,
                width=0.38cm,
                height=11.0cm,
                ylabel={Linear CKA},
                ytick={0,0.2,0.4,0.6,0.8,1},
                yticklabel style={font=\large},
                ylabel style={font=\large},
            },
        ]
            \addplot[
                matrix plot*,
                mesh/cols=2,
                point meta=explicit,
            ] coordinates {
                (1,2) [0] (2,2) [1]
                (1,1) [0] (2,1) [1]
            };
        \end{axis}

        \node[rotate=90, anchor=south, font=\large] at ([xshift=-1.25cm]brcafull.west) {Full};
        \node[rotate=90, anchor=south, font=\large] at ([xshift=-1.25cm]brcaa2.west) {A2};
    \end{tikzpicture}%
    }
    \caption{Orderwise representation similarity for the full model and A2 across TCGA-BRCA, CMU-MOSI, and MLOmics-Pan-cancer.
    The full model shows substantially lower off-diagonal CKA across all datasets, while A2 retains highly overlapping representations across interaction orders.}
    \label{fig:order_cka}
\end{figure}

\paragraph{A2.}
We compare the representations supplied to the cross-order residual readout using linear centred kernel alignment~\citep{kornblith2019similarity}.
For interaction order $r$, we collect the pooled representations $\bm{g}_r$ from all $n$ evaluation samples into $\bm{G}_r\in\mathbb{R}^{n\times d}$.
For two orders $r$ and $s$, we compute
\begin{equation}
\operatorname{CKA}(\bm{G}_r,\bm{G}_s) = \frac{\left\|\bm{G}_r^\top \bm{H} \bm{G}_s\right\|_{\mathrm{F}}^2}{\left\|\bm{G}_r^\top \bm{H} \bm{G}_r\right\|_{\mathrm{F}}\left\|\bm{G}_s^\top \bm{H} \bm{G}_s\right\|_{\mathrm{F}}}, \qquad \bm{H}=\bm{I}-\frac{1}{n}\bm{1}\bm{1}^\top.
\end{equation}
We average the complete $M\times M$ CKA matrices computed separately for each seed.
The full model and A2 share the component decorrelation setting so that the comparison isolates the representations supplied to the orderwise readout.
\zcref{fig:order_cka} displays these matrices on a common scale from zero to one.
The lower off-diagonal CKA of the full model indicates reduced representational overlap across interaction orders after M\"obius decomposition.

\FloatBarrier
\normalsize
\paragraph{A3.}
We measure whether the edge refinement and cross-order residual update preserve their input when the corresponding added signal is zero.
For the edge refinement diagnostic, we use covering edges with non-empty predecessor states from real evaluation samples and force all attention mass to the null slot at every refinement step, which gives $\bm{a}^{(t)}=\bm{0}$.
After $T$ refinement steps, we compute
\begin{equation}
E_{\mathrm{edge}} = \frac{\left\|\bm{z}^{(T)}_{\mathrm{null}}-\bm{h}_{\mathcal{V}}\right\|_{\mathrm{F}}}{\left\|\bm{h}_{\mathcal{V}}\right\|_{\mathrm{F}}+\varepsilon}.
\end{equation}
For the cross-order diagnostic, we use the states $\bm{c}_{r-1}$ produced by real evaluation samples for $r=2,\dots,M$, set $\bm{g}_r=\bm{0}$, and compute
\begin{equation}
E_{\mathrm{order}} = \frac{\left\|\bm{c}_r(\bm{g}_r=\bm{0})-\bm{c}_{r-1}\right\|_{\mathrm{F}}}{\left\|\bm{c}_{r-1}\right\|_{\mathrm{F}}+\varepsilon}.
\end{equation}
For each seed, we take the median error across all applicable samples and edges or interaction orders.
Both relative identity errors remain near numerical zero for the full model~(\zcref{tab:structural_diagnostics}), while A3 produces non-zero state drift in the edge refinement and cross-order integration.

\paragraph{A4.}
Linear CKA measures the representation similarity between the states that directly enter the full-modality node and the resulting full-modality state.
For the full lattice, we form one evaluation matrix $\bm{H}_{-m}$ from each direct predecessor $\bm{h}_{[M]\setminus\{m\}}$ and form $\bm{H}_{\mathrm{full}}$ from $\bm{h}_{[M]}$.
We compute $\operatorname{CKA}(\bm{H}_{-m},\bm{H}_{\mathrm{full}})$ for every modality $m$ and average these values across modalities.
For A4, the star topology directly connects each singleton state to the full-modality node, so we compute $\operatorname{CKA}(\bm{H}_m^{\mathrm{A4}},\bm{H}_{\mathrm{full}}^{\mathrm{A4}})$ for each source modality and average across modalities.
The higher source-to-full CKA of the full lattice~(\zcref{tab:structural_diagnostics}) indicates greater representational continuity when intermediate subset states precede the full-modality state.

\begin{table}[!htbp]
    \centering
    \caption{Structural diagnostics for A1, A3, and A4.}
    \label{tab:structural_diagnostics}
    \tablerows
    \begin{tabular*}{0.94\linewidth}{@{\extracolsep{\fill}\hspace{2pt}}lcc cc cc@{\hspace{2pt}}}
        \toprule
        \spanningHead{2}{Dataset} &
        \multicolumn{2}{c}{\textbf{A1} (InterSHAP)}
        &
        \multicolumn{2}{c}{\textbf{A3} (\tableSymbol{$E_\mathrm{edge}/E_\mathrm{order}$})}
        &
        \multicolumn{2}{c}{\textbf{A4} (CKA)}
        \\
        \cmidrule(lr){2-3}
        \cmidrule(lr){4-5}
        \cmidrule(lr){6-7}
        & Full
        & A1
        & Full
        & A3
        & Full
        & A4
        \\
        \midrule
        TCGA-BRCA
        & 0.207
        & 0.097
        & $\approx$ 0 / $\approx$ 0
        & 0.898 / 1.039
        & 0.965
        & 0.471
        \\
        CMU-MOSI
        & 0.210
        & 0.089
        & $\approx$ 0 / $\approx$ 0
        & 0.143 / 0.320
        & 0.676
        & 0.343
        \\
        MLOmics-Pan-cancer
        & 0.177
        & 0.074
        & $\approx$ 0 / $\approx$ 0
        & 0.924 / 0.803
        & 0.752
        & 0.221
        \\
        \bottomrule
    \end{tabular*}
\end{table}

\clearpage
\section{Complete Missing-Modality Evaluation}
\label{app:missing}

\zcref{tab:missing_full_metrics} reports all metrics under the dataset-level and heterogeneous conditions in \zcref{tab:missing_main}.
We compare \model{} with five baselines on TCGA-BRCA and two each on MLOmics-Pan-cancer and DeLiVER.

\begin{table}[!ht]
    \centering
    \caption{Complete task metrics for the missing-modality protocols used in \zcref{tab:missing_main}.}
    \label{tab:missing_full_metrics}
    \tablerows
    \begin{tabular*}{\linewidth}{@{\extracolsep{\fill}\hspace{2pt}}llrrrrr@{\hspace{2pt}}}
        \toprule
        \multicolumn{7}{@{\hspace{2pt}}l}{\textbf{TCGA-BRCA}} \\
        \textbf{Metric} & \textbf{Method} & Full & $-$mRNA & $-$miRNA & $-$DNA & Heterogeneous \\
        \midrule
        \multirow{6}{*}{ACC} & MM-Dynamics & 86.94$\pm$0.78 & 53.95$\pm$10.48 & 81.03$\pm$3.28 & 83.59$\pm$1.18 & 72.96$\pm$4.59 \\
         & MOHGCN & 87.91$\pm$0.38 & 77.47$\pm$1.37 & 85.17$\pm$1.72 & 84.81$\pm$1.70 & 82.50$\pm$1.77 \\
         & DMIB & 86.22$\pm$0.49 & 75.65$\pm$1.20 & 84.39$\pm$1.06 & 84.56$\pm$1.44 & 81.82$\pm$0.65 \\
         & CLCLSA & 86.09$\pm$1.45 & 73.56$\pm$3.46 & 85.74$\pm$1.54 & 85.67$\pm$1.33 & 82.00$\pm$1.75 \\
         & MOSGAT & 87.17$\pm$0.41 & 76.05$\pm$1.72 & 85.56$\pm$0.79 & 84.49$\pm$0.94 & 82.43$\pm$0.68 \\
         & \model{} & \textbf{89.39$\pm$0.33} & \textbf{79.99$\pm$0.84} & \textbf{88.48$\pm$0.45} & \textbf{86.83$\pm$0.74} & \textbf{85.39$\pm$0.48} \\
        \midrule
        \multirow{6}{*}{$F_1$ weighted} & MM-Dynamics & 87.33$\pm$0.83 & 51.71$\pm$13.38 & 79.73$\pm$4.29 & 83.57$\pm$1.35 & 73.99$\pm$4.29 \\
         & MOHGCN & 88.25$\pm$0.39 & 77.67$\pm$1.50 & 85.37$\pm$1.93 & 85.07$\pm$1.91 & 82.76$\pm$1.85 \\
         & DMIB & 86.44$\pm$0.51 & 74.65$\pm$1.66 & 84.21$\pm$1.29 & 84.62$\pm$1.71 & 81.62$\pm$0.72 \\
         & CLCLSA & 86.03$\pm$1.62 & 71.66$\pm$4.70 & 85.52$\pm$1.84 & 85.73$\pm$1.52 & 82.00$\pm$1.71 \\
         & MOSGAT & 87.11$\pm$0.54 & 76.57$\pm$1.54 & 86.07$\pm$0.73 & 84.91$\pm$0.92 & 82.94$\pm$0.61 \\
         & \model{} & \textbf{89.75$\pm$0.42} & \textbf{79.64$\pm$0.93} & \textbf{88.84$\pm$0.46} & \textbf{87.20$\pm$0.78} & \textbf{85.59$\pm$0.52} \\
        \midrule
        \multirow{6}{*}{$F_1$ macro} & MM-Dynamics & 83.98$\pm$1.16 & 51.32$\pm$7.43 & 76.84$\pm$4.59 & 79.20$\pm$1.97 & 71.05$\pm$3.61 \\
         & MOHGCN & 85.39$\pm$0.84 & 73.07$\pm$2.12 & 82.57$\pm$2.56 & 81.74$\pm$2.02 & 79.20$\pm$2.36 \\
         & DMIB & 82.30$\pm$0.98 & 68.16$\pm$2.17 & 79.45$\pm$1.46 & 81.02$\pm$1.91 & 76.93$\pm$0.87 \\
         & CLCLSA & 80.42$\pm$2.71 & 59.69$\pm$6.23 & 80.14$\pm$3.69 & 81.38$\pm$2.41 & 75.92$\pm$2.35 \\
         & MOSGAT & 84.08$\pm$0.63 & 72.07$\pm$1.65 & 82.58$\pm$1.35 & 81.07$\pm$1.22 & 79.04$\pm$0.80 \\
         & \model{} & \textbf{87.08$\pm$0.51} & \textbf{76.38$\pm$1.41} & \textbf{85.42$\pm$0.70} & \textbf{83.92$\pm$0.95} & \textbf{82.77$\pm$0.79} \\
        \bottomrule
    \end{tabular*}\par
    \medskip
    \begin{tabular*}{\linewidth}{@{\extracolsep{\fill}\hspace{2pt}}llrrrrrr@{\hspace{2pt}}}
        \toprule
        \multicolumn{8}{@{\hspace{2pt}}l}{\textbf{MLOmics-Pan-cancer}} \\
        \textbf{Metric} & \textbf{Method} & Full & $-$mRNA & $-$miRNA & $-$DNA & $-$CNV & Heterogeneous \\
        \midrule
        \multirow{3}{*}{ACC} & DMIB & 96.89$\pm$0.19 & 95.69$\pm$0.22 & 96.43$\pm$0.07 & 96.21$\pm$0.10 & 96.79$\pm$0.08 & 96.36$\pm$0.04 \\
         & MOSGAT & 96.67$\pm$0.31 & 94.74$\pm$0.29 & 95.71$\pm$0.13 & 95.92$\pm$0.37 & 96.68$\pm$0.11 & 95.69$\pm$0.19 \\
         & \model{} & \textbf{97.71$\pm$0.08} & \textbf{96.04$\pm$0.15} & \textbf{96.54$\pm$0.05} & \textbf{96.25$\pm$0.10} & \textbf{96.91$\pm$0.09} & \textbf{96.63$\pm$0.13} \\
        \midrule
        \multirow{3}{*}{$F_1$ weighted} & DMIB & 96.80$\pm$0.19 & 95.45$\pm$0.26 & 96.30$\pm$0.05 & 95.92$\pm$0.14 & 96.67$\pm$0.09 & 96.20$\pm$0.04 \\
         & MOSGAT & 96.53$\pm$0.37 & 94.77$\pm$0.25 & 95.49$\pm$0.10 & 95.79$\pm$0.39 & 96.52$\pm$0.11 & 95.58$\pm$0.19 \\
         & \model{} & \textbf{97.56$\pm$0.09} & \textbf{95.83$\pm$0.20} & \textbf{96.42$\pm$0.07} & \textbf{96.26$\pm$0.13} & \textbf{96.81$\pm$0.07} & \textbf{96.37$\pm$0.17} \\
        \midrule
        \multirow{3}{*}{$F_1$ macro} & DMIB & 94.57$\pm$0.67 & 91.70$\pm$0.82 & 93.58$\pm$0.22 & 91.84$\pm$0.68 & 93.30$\pm$0.39 & 92.85$\pm$0.41 \\
         & MOSGAT & 92.00$\pm$1.11 & 87.54$\pm$0.86 & 87.86$\pm$0.53 & 89.28$\pm$1.23 & 91.05$\pm$0.56 & 88.83$\pm$0.76 \\
         & \model{} & \textbf{95.26$\pm$0.17} & \textbf{92.49$\pm$0.33} & \textbf{93.74$\pm$0.17} & \textbf{92.59$\pm$0.26} & \textbf{93.79$\pm$0.18} & \textbf{93.58$\pm$0.17} \\
        \midrule
        \multirow{3}{*}{PREC} & DMIB & 96.92$\pm$0.19 & 95.81$\pm$0.23 & 96.53$\pm$0.06 & 96.19$\pm$0.20 & 96.82$\pm$0.10 & 96.43$\pm$0.07 \\
         & MOSGAT & 96.75$\pm$0.34 & 95.45$\pm$0.16 & 95.75$\pm$0.06 & 96.09$\pm$0.38 & 96.65$\pm$0.11 & 95.90$\pm$0.16 \\
         & \model{} & \textbf{97.60$\pm$0.09} & \textbf{95.97$\pm$0.17} & \textbf{96.98$\pm$0.06} & \textbf{96.34$\pm$0.09} & \textbf{97.35$\pm$0.09} & \textbf{97.07$\pm$0.14} \\
        \midrule
        \multirow{3}{*}{NMI} & DMIB & 96.09$\pm$0.23 & 95.25$\pm$0.18 & 95.93$\pm$0.06 & 95.94$\pm$0.11 & 96.28$\pm$0.06 & 95.87$\pm$0.03 \\
         & MOSGAT & 96.12$\pm$0.28 & 94.14$\pm$0.31 & 95.44$\pm$0.15 & 95.53$\pm$0.27 & 96.31$\pm$0.13 & 95.23$\pm$0.19 \\
         & \model{} & \textbf{97.37$\pm$0.08} & \textbf{95.54$\pm$0.15} & \textbf{96.64$\pm$0.07} & \textbf{96.00$\pm$0.11} & \textbf{97.01$\pm$0.10} & \textbf{96.74$\pm$0.12} \\
        \midrule
        \multirow{3}{*}{ARI} & DMIB & 95.20$\pm$0.29 & 93.79$\pm$0.29 & 94.85$\pm$0.12 & 94.68$\pm$0.09 & 95.28$\pm$0.05 & 94.73$\pm$0.06 \\
         & MOSGAT & 95.48$\pm$0.35 & 93.04$\pm$0.30 & 94.62$\pm$0.12 & 94.65$\pm$0.32 & 95.54$\pm$0.09 & 94.38$\pm$0.17 \\
         & \model{} & \textbf{96.83$\pm$0.13} & \textbf{94.40$\pm$0.17} & \textbf{95.57$\pm$0.06} & \textbf{94.91$\pm$0.16} & \textbf{96.52$\pm$0.14} & \textbf{95.64$\pm$0.20} \\
        \bottomrule
    \end{tabular*}\par
    \medskip
    \begin{tabular*}{\linewidth}{@{\extracolsep{\fill}\hspace{2pt}}llrrrrrr@{\hspace{2pt}}}
        \toprule
        \multicolumn{8}{@{\hspace{2pt}}l}{\textbf{DeLiVER}} \\
        \textbf{Metric} & \textbf{Method} & Full & $-$RGB & $-$Depth & $-$Event & $-$LiDAR & Heterogeneous \\
        \midrule
        \multirow{3}{*}{mIoU} & StitchFusion & 68.21 & 52.52 & 37.08 & 66.89 & 66.80 & 55.11 \\
         & Mul-VMamba & 68.99 & 57.68 & 33.96 & \textbf{68.98} & 68.62 & 55.71 \\
         & \model{} & \textbf{69.72$\pm$0.30} & \textbf{60.18$\pm$2.77} & \textbf{41.88$\pm$3.10} & 68.64$\pm$0.90 & \textbf{68.82$\pm$0.77} & \textbf{59.63$\pm$1.15} \\
        \bottomrule
    \end{tabular*}
\end{table}

\begin{table}[p]
    \centering
    \caption{Complete task metrics on TCGA-BRCA under different single-modality missing rates.}
    \label{tab:brca_missing_rates_full_metrics}
    \tablerows
    \begin{tabular*}{\linewidth}{@{\extracolsep{\fill}\hspace{2pt}}llcccccccccccc@{\hspace{2pt}}}
        \toprule
        \raisebox{.5\tablepitch}{\begin{tabular}[t]{@{}l@{}}\textbf{Missing}\\\textbf{Modality}\end{tabular}} & \textbf{Method} & 0 & 0.1 & 0.2 & 0.3 & 0.4 & 0.5 & 0.6 & 0.7 & 0.8 & 0.9 & 1.0 & Mean \\
        \midrule
        \multicolumn{14}{@{\hspace{2pt}}l}{\textbf{ACC}} \\
        \multirow{3}{*}[-\estimatepitch]{$-$mRNA} & MM-Dynamics & \stackedEstimate{86.94}{0.78} & \stackedEstimate{77.61}{2.31} & \stackedEstimate{70.65}{4.97} & \stackedEstimate{65.18}{5.13} & \stackedEstimate{60.38}{6.24} & \stackedEstimate{55.96}{7.40} & \stackedEstimate{55.95}{8.44} & \stackedEstimate{54.53}{11.20} & \stackedEstimate{54.09}{8.93} & \stackedEstimate{53.03}{9.19} & \stackedEstimate{53.95}{10.48} & 60.13 \\
         & MOHGCN & \stackedEstimate{87.91}{0.38} & \stackedEstimate{84.69}{0.45} & \stackedEstimate{83.40}{0.48} & \stackedEstimate{81.36}{0.39} & \stackedEstimate{80.02}{0.52} & \stackedEstimate{79.22}{0.49} & \stackedEstimate{79.04}{0.75} & \stackedEstimate{78.35}{0.58} & \stackedEstimate{77.51}{1.00} & \stackedEstimate{77.32}{1.31} & \stackedEstimate{77.47}{1.37} & 79.84 \\
         & \model{} & \textbf{\stackedEstimate{89.39}{0.33}} & \textbf{\stackedEstimate{87.45}{0.41}} & \textbf{\stackedEstimate{86.24}{0.55}} & \textbf{\stackedEstimate{85.33}{0.48}} & \textbf{\stackedEstimate{84.03}{0.74}} & \textbf{\stackedEstimate{83.44}{0.91}} & \textbf{\stackedEstimate{82.33}{0.42}} & \textbf{\stackedEstimate{81.18}{0.53}} & \textbf{\stackedEstimate{80.74}{0.80}} & \textbf{\stackedEstimate{80.17}{0.75}} & \textbf{\stackedEstimate{79.99}{0.84}} & \textbf{83.09} \\
        \midrule
        \multirow{3}{*}[-\estimatepitch]{$-$miRNA} & MM-Dynamics & \stackedEstimate{86.94}{0.78} & \stackedEstimate{86.20}{0.84} & \stackedEstimate{85.77}{0.90} & \stackedEstimate{85.12}{0.94} & \stackedEstimate{84.08}{0.81} & \stackedEstimate{83.74}{1.20} & \stackedEstimate{83.12}{1.94} & \stackedEstimate{82.26}{2.03} & \stackedEstimate{82.35}{2.59} & \stackedEstimate{81.10}{2.87} & \stackedEstimate{81.03}{3.28} & 83.48 \\
         & MOHGCN & \stackedEstimate{87.91}{0.38} & \stackedEstimate{87.52}{0.30} & \stackedEstimate{87.23}{0.92} & \stackedEstimate{86.91}{1.01} & \stackedEstimate{86.62}{0.59} & \stackedEstimate{86.29}{0.98} & \stackedEstimate{86.05}{1.42} & \stackedEstimate{85.91}{1.88} & \stackedEstimate{85.29}{1.20} & \stackedEstimate{84.95}{2.01} & \stackedEstimate{85.17}{1.72} & 86.19 \\
         & \model{} & \textbf{\stackedEstimate{89.39}{0.33}} & \textbf{\stackedEstimate{89.31}{0.28}} & \textbf{\stackedEstimate{89.01}{0.40}} & \textbf{\stackedEstimate{88.89}{0.34}} & \textbf{\stackedEstimate{89.10}{0.32}} & \textbf{\stackedEstimate{88.87}{0.43}} & \textbf{\stackedEstimate{88.76}{0.47}} & \textbf{\stackedEstimate{88.54}{0.51}} & \textbf{\stackedEstimate{88.43}{0.33}} & \textbf{\stackedEstimate{88.50}{0.35}} & \textbf{\stackedEstimate{88.48}{0.45}} & \textbf{88.79} \\
        \midrule
        \multirow{3}{*}[-\estimatepitch]{$-$DNA} & MM-Dynamics & \stackedEstimate{86.94}{0.78} & \stackedEstimate{86.16}{0.99} & \stackedEstimate{85.60}{0.93} & \stackedEstimate{84.81}{1.21} & \stackedEstimate{84.58}{1.03} & \stackedEstimate{84.33}{1.30} & \stackedEstimate{83.95}{0.86} & \stackedEstimate{84.04}{0.92} & \stackedEstimate{83.60}{1.22} & \stackedEstimate{83.67}{1.06} & \stackedEstimate{83.59}{1.18} & 84.43 \\
         & MOHGCN & \stackedEstimate{87.91}{0.38} & \stackedEstimate{87.30}{0.76} & \stackedEstimate{86.84}{0.58} & \stackedEstimate{86.40}{0.84} & \stackedEstimate{86.10}{1.02} & \stackedEstimate{85.94}{1.49} & \stackedEstimate{85.59}{1.30} & \stackedEstimate{84.86}{1.26} & \stackedEstimate{84.90}{1.77} & \stackedEstimate{84.57}{1.61} & \stackedEstimate{84.81}{1.70} & 85.73 \\
         & \model{} & \textbf{\stackedEstimate{89.39}{0.33}} & \textbf{\stackedEstimate{89.10}{0.25}} & \textbf{\stackedEstimate{88.91}{0.40}} & \textbf{\stackedEstimate{88.54}{0.39}} & \textbf{\stackedEstimate{88.01}{0.55}} & \textbf{\stackedEstimate{87.62}{0.62}} & \textbf{\stackedEstimate{87.33}{0.69}} & \textbf{\stackedEstimate{87.10}{0.76}} & \textbf{\stackedEstimate{86.98}{0.62}} & \textbf{\stackedEstimate{86.80}{0.70}} & \textbf{\stackedEstimate{86.83}{0.74}} & \textbf{87.72} \\
        \midrule
        \multicolumn{14}{@{\hspace{2pt}}l}{\textbf{$F_1$ weighted}} \\
        \multirow{3}{*}[-\estimatepitch]{$-$mRNA} & MM-Dynamics & \stackedEstimate{87.33}{0.83} & \stackedEstimate{78.47}{3.26} & \stackedEstimate{70.88}{5.20} & \stackedEstimate{67.35}{6.31} & \stackedEstimate{61.45}{6.33} & \stackedEstimate{57.39}{8.62} & \stackedEstimate{56.47}{9.38} & \stackedEstimate{54.89}{10.95} & \stackedEstimate{52.70}{12.66} & \stackedEstimate{50.61}{11.76} & \stackedEstimate{51.71}{13.38} & 60.19 \\
         & MOHGCN & \stackedEstimate{88.25}{0.39} & \stackedEstimate{84.92}{0.81} & \stackedEstimate{83.67}{1.01} & \stackedEstimate{81.68}{0.81} & \stackedEstimate{80.56}{0.84} & \stackedEstimate{79.88}{1.06} & \stackedEstimate{79.38}{0.93} & \stackedEstimate{78.97}{1.08} & \stackedEstimate{78.21}{1.35} & \stackedEstimate{77.69}{1.29} & \stackedEstimate{77.67}{1.50} & 80.26 \\
         & \model{} & \textbf{\stackedEstimate{89.75}{0.42}} & \textbf{\stackedEstimate{87.61}{0.52}} & \textbf{\stackedEstimate{86.43}{0.46}} & \textbf{\stackedEstimate{85.34}{0.83}} & \textbf{\stackedEstimate{84.45}{0.61}} & \textbf{\stackedEstimate{83.80}{0.81}} & \textbf{\stackedEstimate{82.86}{0.80}} & \textbf{\stackedEstimate{81.79}{0.84}} & \textbf{\stackedEstimate{81.27}{1.03}} & \textbf{\stackedEstimate{80.45}{0.95}} & \textbf{\stackedEstimate{79.64}{0.93}} & \textbf{83.36} \\
        \midrule
        \multirow{3}{*}[-\estimatepitch]{$-$miRNA} & MM-Dynamics & \stackedEstimate{87.33}{0.83} & \stackedEstimate{86.02}{1.22} & \stackedEstimate{85.00}{0.96} & \stackedEstimate{84.16}{1.51} & \stackedEstimate{83.38}{1.80} & \stackedEstimate{82.97}{2.70} & \stackedEstimate{82.27}{3.59} & \stackedEstimate{81.07}{3.67} & \stackedEstimate{81.02}{4.09} & \stackedEstimate{80.37}{3.91} & \stackedEstimate{79.73}{4.29} & 82.60 \\
         & MOHGCN & \stackedEstimate{88.25}{0.39} & \stackedEstimate{87.68}{0.68} & \stackedEstimate{87.45}{0.57} & \stackedEstimate{87.32}{1.03} & \stackedEstimate{87.20}{0.80} & \stackedEstimate{86.73}{1.16} & \stackedEstimate{86.50}{0.93} & \stackedEstimate{86.25}{1.47} & \stackedEstimate{86.01}{1.28} & \stackedEstimate{85.50}{1.76} & \stackedEstimate{85.37}{1.93} & 86.60 \\
         & \model{} & \textbf{\stackedEstimate{89.75}{0.42}} & \textbf{\stackedEstimate{89.52}{0.33}} & \textbf{\stackedEstimate{89.33}{0.34}} & \textbf{\stackedEstimate{89.11}{0.48}} & \textbf{\stackedEstimate{89.06}{0.33}} & \textbf{\stackedEstimate{88.82}{0.41}} & \textbf{\stackedEstimate{88.79}{0.51}} & \textbf{\stackedEstimate{88.83}{0.45}} & \textbf{\stackedEstimate{88.89}{0.33}} & \textbf{\stackedEstimate{88.93}{0.36}} & \textbf{\stackedEstimate{88.84}{0.46}} & \textbf{89.01} \\
        \midrule
        \multirow{3}{*}[-\estimatepitch]{$-$DNA} & MM-Dynamics & \stackedEstimate{87.33}{0.83} & \stackedEstimate{86.56}{0.74} & \stackedEstimate{86.02}{1.07} & \stackedEstimate{85.31}{0.81} & \stackedEstimate{85.09}{1.18} & \stackedEstimate{84.85}{1.23} & \stackedEstimate{84.44}{1.86} & \stackedEstimate{84.38}{1.42} & \stackedEstimate{83.76}{1.88} & \stackedEstimate{83.52}{1.35} & \stackedEstimate{83.57}{1.35} & 84.75 \\
         & MOHGCN & \stackedEstimate{88.25}{0.39} & \stackedEstimate{87.41}{0.87} & \stackedEstimate{86.99}{0.66} & \stackedEstimate{86.67}{1.23} & \stackedEstimate{86.13}{1.59} & \stackedEstimate{86.05}{1.47} & \stackedEstimate{85.72}{1.95} & \stackedEstimate{85.46}{1.43} & \stackedEstimate{85.19}{1.76} & \stackedEstimate{85.08}{1.81} & \stackedEstimate{85.07}{1.91} & 85.98 \\
         & \model{} & \textbf{\stackedEstimate{89.75}{0.42}} & \textbf{\stackedEstimate{89.51}{0.43}} & \textbf{\stackedEstimate{89.36}{0.71}} & \textbf{\stackedEstimate{89.14}{0.62}} & \textbf{\stackedEstimate{88.89}{0.76}} & \textbf{\stackedEstimate{88.56}{0.66}} & \textbf{\stackedEstimate{88.21}{0.80}} & \textbf{\stackedEstimate{87.74}{0.81}} & \textbf{\stackedEstimate{87.73}{0.71}} & \textbf{\stackedEstimate{87.31}{0.73}} & \textbf{\stackedEstimate{87.20}{0.78}} & \textbf{88.37} \\
        \midrule
        \multicolumn{14}{@{\hspace{2pt}}l}{\textbf{$F_1$ macro}} \\
        \multirow{3}{*}[-\estimatepitch]{$-$mRNA} & MM-Dynamics & \stackedEstimate{83.98}{1.16} & \stackedEstimate{73.64}{1.99} & \stackedEstimate{68.40}{2.04} & \stackedEstimate{65.27}{2.28} & \stackedEstimate{60.96}{3.33} & \stackedEstimate{55.70}{3.25} & \stackedEstimate{53.08}{4.83} & \stackedEstimate{52.15}{5.15} & \stackedEstimate{51.90}{6.48} & \stackedEstimate{51.31}{7.15} & \stackedEstimate{51.32}{7.43} & 58.37 \\
         & MOHGCN & \stackedEstimate{85.39}{0.84} & \stackedEstimate{83.30}{0.85} & \stackedEstimate{81.85}{0.65} & \stackedEstimate{79.91}{1.01} & \stackedEstimate{78.13}{1.23} & \stackedEstimate{77.00}{2.04} & \stackedEstimate{75.97}{1.51} & \stackedEstimate{75.16}{1.82} & \stackedEstimate{73.77}{2.22} & \stackedEstimate{73.06}{2.30} & \stackedEstimate{73.07}{2.12} & 77.12 \\
         & \model{} & \textbf{\stackedEstimate{87.08}{0.51}} & \textbf{\stackedEstimate{85.09}{0.93}} & \textbf{\stackedEstimate{84.26}{0.73}} & \textbf{\stackedEstimate{82.95}{1.11}} & \textbf{\stackedEstimate{82.13}{0.89}} & \textbf{\stackedEstimate{81.25}{1.08}} & \textbf{\stackedEstimate{80.45}{1.44}} & \textbf{\stackedEstimate{78.94}{1.23}} & \textbf{\stackedEstimate{78.01}{0.93}} & \textbf{\stackedEstimate{77.31}{1.24}} & \textbf{\stackedEstimate{76.38}{1.41}} & \textbf{80.68} \\
        \midrule
        \multirow{3}{*}[-\estimatepitch]{$-$miRNA} & MM-Dynamics & \stackedEstimate{83.98}{1.16} & \stackedEstimate{82.93}{1.20} & \stackedEstimate{81.20}{1.35} & \stackedEstimate{80.71}{1.74} & \stackedEstimate{79.91}{2.68} & \stackedEstimate{79.06}{2.22} & \stackedEstimate{78.38}{2.55} & \stackedEstimate{77.44}{3.92} & \stackedEstimate{77.11}{4.04} & \stackedEstimate{76.81}{3.79} & \stackedEstimate{76.84}{4.59} & 79.04 \\
         & MOHGCN & \stackedEstimate{85.39}{0.84} & \stackedEstimate{85.06}{0.77} & \stackedEstimate{84.86}{1.00} & \stackedEstimate{84.57}{1.58} & \stackedEstimate{84.07}{1.06} & \stackedEstimate{83.42}{1.41} & \stackedEstimate{83.68}{2.43} & \stackedEstimate{83.53}{2.04} & \stackedEstimate{83.10}{1.91} & \stackedEstimate{82.07}{2.24} & \stackedEstimate{82.57}{2.56} & 83.69 \\
         & \model{} & \textbf{\stackedEstimate{87.08}{0.51}} & \textbf{\stackedEstimate{87.13}{0.58}} & \textbf{\stackedEstimate{86.74}{0.43}} & \textbf{\stackedEstimate{86.13}{0.79}} & \textbf{\stackedEstimate{86.28}{0.62}} & \textbf{\stackedEstimate{85.95}{0.63}} & \textbf{\stackedEstimate{86.01}{0.47}} & \textbf{\stackedEstimate{85.82}{0.66}} & \textbf{\stackedEstimate{85.62}{0.61}} & \textbf{\stackedEstimate{85.41}{0.59}} & \textbf{\stackedEstimate{85.42}{0.70}} & \textbf{86.05} \\
        \midrule
        \multirow{3}{*}[-\estimatepitch]{$-$DNA} & MM-Dynamics & \stackedEstimate{83.98}{1.16} & \stackedEstimate{83.40}{1.30} & \stackedEstimate{82.59}{1.36} & \stackedEstimate{81.62}{1.71} & \stackedEstimate{81.85}{0.98} & \stackedEstimate{81.19}{1.36} & \stackedEstimate{80.88}{1.87} & \stackedEstimate{80.24}{1.75} & \stackedEstimate{79.36}{1.46} & \stackedEstimate{79.35}{1.62} & \stackedEstimate{79.20}{1.97} & 80.97 \\
         & MOHGCN & \stackedEstimate{85.39}{0.84} & \stackedEstimate{84.57}{0.46} & \stackedEstimate{84.06}{1.60} & \stackedEstimate{83.56}{1.09} & \stackedEstimate{82.63}{0.68} & \stackedEstimate{82.23}{1.00} & \stackedEstimate{81.83}{1.58} & \stackedEstimate{81.90}{2.01} & \stackedEstimate{81.29}{1.67} & \stackedEstimate{81.87}{1.91} & \stackedEstimate{81.74}{2.02} & 82.57 \\
         & \model{} & \textbf{\stackedEstimate{87.08}{0.51}} & \textbf{\stackedEstimate{86.51}{0.49}} & \textbf{\stackedEstimate{86.54}{0.75}} & \textbf{\stackedEstimate{86.05}{0.97}} & \textbf{\stackedEstimate{85.09}{0.96}} & \textbf{\stackedEstimate{84.76}{0.41}} & \textbf{\stackedEstimate{84.52}{0.72}} & \textbf{\stackedEstimate{84.07}{0.75}} & \textbf{\stackedEstimate{84.04}{0.99}} & \textbf{\stackedEstimate{83.55}{0.95}} & \textbf{\stackedEstimate{83.92}{0.95}} & \textbf{84.91} \\
        \bottomrule
    \end{tabular*}
\end{table}

\begin{table}[p]
    \centering
    \captionsetup{width=.65\linewidth,justification=centering}
    \caption{Complete task metrics on TCGA-BRCA with different dropout rates for the missing-modality protocols used in \zcref{tab:missing_main}.}
    \label{tab:missing_dropout_tcga_brca}
    \tablerows
    \begin{tabular*}{\linewidth}{@{\extracolsep{\fill}\hspace{2pt}}llcrrrrr@{\hspace{2pt}}}
        \toprule
        \textbf{Metric} & \textbf{Method} & Dropout & Full & $-$mRNA & $-$miRNA & $-$DNA & Heterogeneous \\
        \midrule
        \multirow{16}{*}{ACC} & \multirow{3}{*}{MM-Dynamics} & 0.0 & 86.94$\pm$0.78 & 53.95$\pm$10.48 & 81.03$\pm$3.28 & 83.59$\pm$1.18 & 72.96$\pm$4.59 \\
         &  & 0.2 & 86.97$\pm$0.38 & 75.97$\pm$1.28 & 86.57$\pm$0.53 & 84.39$\pm$1.21 & 82.58$\pm$0.73 \\
         &  & 0.5 & 86.93$\pm$0.41 & 76.71$\pm$1.10 & 86.82$\pm$0.38 & 84.65$\pm$0.55 & 82.88$\pm$0.47 \\
         & \multirow{3}{*}{MOHGCN} & 0.0 & 87.91$\pm$0.38 & 77.47$\pm$1.37 & 85.17$\pm$1.72 & 84.81$\pm$1.70 & 82.50$\pm$1.77 \\
         &  & 0.2 & 83.73$\pm$4.70 & 78.95$\pm$1.60 & 81.81$\pm$6.41 & 81.63$\pm$6.03 & 80.69$\pm$4.34 \\
         &  & 0.5 & 84.35$\pm$3.51 & 77.74$\pm$2.23 & 83.63$\pm$4.26 & 82.19$\pm$3.63 & 81.15$\pm$3.09 \\
         & \multirow{3}{*}{DMIB} & 0.0 & 86.22$\pm$0.49 & 75.65$\pm$1.20 & 84.39$\pm$1.06 & 84.56$\pm$1.44 & 81.82$\pm$0.65 \\
         &  & 0.2 & 85.48$\pm$1.09 & 75.83$\pm$0.92 & 85.01$\pm$0.65 & 83.07$\pm$1.37 & 81.65$\pm$0.62 \\
         &  & 0.5 & 85.23$\pm$1.10 & 76.97$\pm$0.81 & 84.97$\pm$0.55 & 82.94$\pm$1.29 & 81.96$\pm$0.62 \\
         & \multirow{3}{*}{CLCLSA} & 0.0 & 86.09$\pm$1.45 & 73.56$\pm$3.46 & 85.74$\pm$1.54 & 85.67$\pm$1.33 & 82.00$\pm$1.75 \\
         &  & 0.2 & 85.17$\pm$0.97 & 74.54$\pm$2.29 & 86.46$\pm$1.04 & 86.10$\pm$1.09 & 82.86$\pm$0.83 \\
         &  & 0.5 & 83.88$\pm$1.03 & 74.07$\pm$1.78 & 86.03$\pm$1.14 & 85.19$\pm$1.39 & 82.31$\pm$0.91 \\
         & \multirow{3}{*}{MOSGAT} & 0.0 & 87.17$\pm$0.41 & 76.05$\pm$1.72 & 85.56$\pm$0.79 & 84.49$\pm$0.94 & 82.43$\pm$0.68 \\
         &  & 0.2 & 86.54$\pm$0.54 & 78.88$\pm$1.26 & 86.44$\pm$0.70 & 85.91$\pm$0.69 & 83.92$\pm$0.56 \\
         &  & 0.5 & 86.39$\pm$0.74 & 78.71$\pm$1.16 & 86.33$\pm$0.61 & 85.49$\pm$0.97 & 83.63$\pm$0.57 \\
         & \model{} & 0.0 & \textbf{89.39$\pm$0.33} & \textbf{79.99$\pm$0.84} & \textbf{88.48$\pm$0.45} & \textbf{86.83$\pm$0.74} & \textbf{85.39$\pm$0.48} \\
        \midrule
        \multirow{16}{*}{$F_1$ weighted} & \multirow{3}{*}{MM-Dynamics} & 0.0 & 87.33$\pm$0.83 & 51.71$\pm$13.38 & 79.73$\pm$4.29 & 83.57$\pm$1.35 & 73.99$\pm$4.29 \\
         &  & 0.2 & 87.34$\pm$0.40 & 75.68$\pm$1.40 & 87.01$\pm$0.56 & 84.66$\pm$1.37 & 82.85$\pm$0.78 \\
         &  & 0.5 & 87.25$\pm$0.42 & 76.15$\pm$1.18 & 87.26$\pm$0.40 & 84.96$\pm$0.60 & 83.07$\pm$0.48 \\
         & \multirow{3}{*}{MOHGCN} & 0.0 & 88.25$\pm$0.39 & 77.67$\pm$1.50 & 85.37$\pm$1.93 & 85.07$\pm$1.91 & 82.76$\pm$1.85 \\
         &  & 0.2 & 83.72$\pm$6.20 & 79.10$\pm$1.82 & 81.47$\pm$8.46 & 81.29$\pm$8.38 & 80.67$\pm$5.36 \\
         &  & 0.5 & 84.57$\pm$4.16 & 77.67$\pm$2.69 & 83.68$\pm$5.25 & 82.26$\pm$4.17 & 81.21$\pm$3.73 \\
         & \multirow{3}{*}{DMIB} & 0.0 & 86.44$\pm$0.51 & 74.65$\pm$1.66 & 84.21$\pm$1.29 & 84.62$\pm$1.71 & 81.62$\pm$0.72 \\
         &  & 0.2 & 85.44$\pm$1.21 & 74.64$\pm$1.27 & 85.15$\pm$0.69 & 83.04$\pm$1.59 & 81.50$\pm$0.73 \\
         &  & 0.5 & 85.14$\pm$1.20 & 75.88$\pm$0.85 & 85.12$\pm$0.58 & 82.87$\pm$1.48 & 81.79$\pm$0.70 \\
         & \multirow{3}{*}{CLCLSA} & 0.0 & 86.03$\pm$1.62 & 71.66$\pm$4.70 & 85.52$\pm$1.84 & 85.73$\pm$1.52 & 82.00$\pm$1.71 \\
         &  & 0.2 & 84.87$\pm$1.29 & 71.16$\pm$3.63 & 86.37$\pm$1.31 & 86.11$\pm$1.32 & 82.48$\pm$1.05 \\
         &  & 0.5 & 83.09$\pm$1.39 & 70.01$\pm$2.60 & 85.77$\pm$1.48 & 84.81$\pm$1.83 & 81.44$\pm$1.30 \\
         & \multirow{3}{*}{MOSGAT} & 0.0 & 87.11$\pm$0.54 & 76.57$\pm$1.54 & 86.07$\pm$0.73 & 84.91$\pm$0.92 & 82.94$\pm$0.61 \\
         &  & 0.2 & 86.53$\pm$0.53 & 79.00$\pm$1.23 & 86.96$\pm$0.74 & 86.39$\pm$0.72 & 84.34$\pm$0.54 \\
         &  & 0.5 & 86.35$\pm$0.74 & 78.70$\pm$1.11 & 86.80$\pm$0.63 & 85.94$\pm$1.04 & 83.99$\pm$0.62 \\
         & \model{} & 0.0 & \textbf{89.75$\pm$0.42} & \textbf{79.64$\pm$0.93} & \textbf{88.84$\pm$0.46} & \textbf{87.20$\pm$0.78} & \textbf{85.59$\pm$0.52} \\
        \midrule
        \multirow{16}{*}{$F_1$ macro} & \multirow{3}{*}{MM-Dynamics} & 0.0 & 83.98$\pm$1.16 & 51.32$\pm$7.43 & 76.84$\pm$4.59 & 79.20$\pm$1.97 & 71.05$\pm$3.61 \\
         &  & 0.2 & 83.74$\pm$0.63 & 68.50$\pm$2.89 & 84.41$\pm$0.84 & 81.24$\pm$1.61 & 78.83$\pm$1.04 \\
         &  & 0.5 & 83.46$\pm$0.64 & 70.10$\pm$1.22 & 84.70$\pm$0.72 & 81.42$\pm$0.69 & 79.10$\pm$0.52 \\
         & \multirow{3}{*}{MOHGCN} & 0.0 & 85.39$\pm$0.84 & 73.07$\pm$2.12 & 82.57$\pm$2.56 & 81.74$\pm$2.02 & 79.20$\pm$2.36 \\
         &  & 0.2 & 80.11$\pm$8.16 & 74.86$\pm$2.73 & 77.25$\pm$11.64 & 77.01$\pm$11.48 & 76.51$\pm$7.30 \\
         &  & 0.5 & 80.83$\pm$5.78 & 72.47$\pm$3.92 & 80.21$\pm$7.45 & 78.60$\pm$5.17 & 77.09$\pm$5.16 \\
         & \multirow{3}{*}{DMIB} & 0.0 & 82.30$\pm$0.98 & 68.16$\pm$2.17 & 79.45$\pm$1.46 & 81.02$\pm$1.91 & 76.93$\pm$0.87 \\
         &  & 0.2 & 81.01$\pm$1.31 & 67.87$\pm$1.73 & 80.70$\pm$1.05 & 78.71$\pm$2.14 & 76.50$\pm$0.91 \\
         &  & 0.5 & 80.65$\pm$1.37 & 69.37$\pm$1.00 & 80.90$\pm$0.65 & 78.34$\pm$1.96 & 76.81$\pm$0.83 \\
         & \multirow{3}{*}{CLCLSA} & 0.0 & 80.42$\pm$2.71 & 59.69$\pm$6.23 & 80.14$\pm$3.69 & 81.38$\pm$2.41 & 75.92$\pm$2.35 \\
         &  & 0.2 & 77.86$\pm$2.96 & 57.44$\pm$3.72 & 80.61$\pm$3.27 & 81.18$\pm$2.58 & 75.67$\pm$2.20 \\
         &  & 0.5 & 74.54$\pm$3.02 & 55.60$\pm$2.57 & 78.87$\pm$3.57 & 77.89$\pm$3.81 & 73.13$\pm$2.88 \\
         & \multirow{3}{*}{MOSGAT} & 0.0 & 84.08$\pm$0.63 & 72.07$\pm$1.65 & 82.58$\pm$1.35 & 81.07$\pm$1.22 & 79.04$\pm$0.80 \\
         &  & 0.2 & 83.85$\pm$0.69 & 73.92$\pm$1.71 & 83.61$\pm$1.35 & 82.97$\pm$0.93 & 80.48$\pm$0.79 \\
         &  & 0.5 & 83.42$\pm$1.13 & 73.44$\pm$1.57 & 82.86$\pm$1.37 & 82.19$\pm$1.42 & 79.77$\pm$1.00 \\
         & \model{} & 0.0 & \textbf{87.08$\pm$0.51} & \textbf{76.38$\pm$1.41} & \textbf{85.42$\pm$0.70} & \textbf{83.92$\pm$0.95} & \textbf{82.77$\pm$0.79} \\
        \bottomrule
    \end{tabular*}
\end{table}

\begin{table}[p]
    \centering
    \caption{Complete task metrics under different missing rates.}
    \label{tab:missing_rate_full_metrics}
    \tablerows
    \begin{tabular*}{\linewidth}{@{\extracolsep{\fill}\hspace{2pt}}l*{11}{w{c}{3em}}@{\hspace{2pt}}}
        \toprule
        \textbf{Method} & 0.0 & 0.1 & 0.2 & 0.3 & 0.4 & 0.5 & 0.6 & 0.7 & 0.8 & 0.9 & Mean \\
        \midrule
        \multicolumn{12}{@{\hspace{2pt}}l}{\textbf{MAE}} \\
        TFN & \stackedEstimate{1.007}{0.015} & \stackedEstimate{1.007}{0.013} & \stackedEstimate{1.068}{0.032} & \stackedEstimate{1.156}{0.035} & \stackedEstimate{1.230}{0.045} & \stackedEstimate{1.325}{0.035} & \stackedEstimate{1.371}{0.035} & \stackedEstimate{1.407}{0.031} & \stackedEstimate{1.400}{0.033} & \stackedEstimate{1.402}{0.030} & \stackedEstimate{1.237}{0.030} \\
        LMF & \stackedEstimate{1.011}{0.016} & \stackedEstimate{1.030}{0.011} & \stackedEstimate{1.079}{0.006} & \stackedEstimate{1.157}{0.002} & \stackedEstimate{1.231}{0.012} & \stackedEstimate{1.324}{0.026} & \stackedEstimate{1.370}{0.020} & \stackedEstimate{1.401}{0.027} & \stackedEstimate{1.390}{0.023} & \stackedEstimate{1.391}{0.035} & \stackedEstimate{1.238}{0.018} \\
        MRO & \stackedEstimate{0.964}{0.014} & \stackedEstimate{1.002}{0.037} & \stackedEstimate{1.076}{0.064} & \stackedEstimate{1.169}{0.071} & \stackedEstimate{1.240}{0.058} & \stackedEstimate{1.302}{0.035} & \stackedEstimate{1.337}{0.005} & \stackedEstimate{1.385}{0.020} & \stackedEstimate{1.409}{0.055} & \stackedEstimate{1.453}{0.107} & \stackedEstimate{1.234}{0.047} \\
        LNLN & \stackedEstimate{0.707}{0.002} & \textbf{\stackedEstimate{0.776}{0.005}} & \textbf{\stackedEstimate{0.845}{0.005}} & \textbf{\stackedEstimate{0.938}{0.010}} & \textbf{\stackedEstimate{1.031}{0.013}} & \stackedEstimate{1.098}{0.017} & \stackedEstimate{1.199}{0.011} & \stackedEstimate{1.268}{0.015} & \stackedEstimate{1.301}{0.016} & \stackedEstimate{1.356}{0.018} & \stackedEstimate{1.052}{0.011} \\
        ALMT & \stackedEstimate{0.684}{0.005} & \stackedEstimate{0.788}{0.011} & \stackedEstimate{0.861}{0.007} & \stackedEstimate{0.949}{0.002} & \stackedEstimate{1.039}{0.005} & \stackedEstimate{1.097}{0.006} & \stackedEstimate{1.191}{0.009} & \textbf{\stackedEstimate{1.254}{0.011}} & \textbf{\stackedEstimate{1.294}{0.010}} & \textbf{\stackedEstimate{1.349}{0.006}} & \textbf{\stackedEstimate{1.051}{0.007}} \\
        DLF & \stackedEstimate{0.747}{0.016} & \stackedEstimate{0.794}{0.004} & \stackedEstimate{0.860}{0.011} & \stackedEstimate{0.948}{0.015} & \stackedEstimate{1.041}{0.016} & \textbf{\stackedEstimate{1.092}{0.022}} & \stackedEstimate{1.191}{0.019} & \stackedEstimate{1.256}{0.027} & \stackedEstimate{1.302}{0.025} & \stackedEstimate{1.365}{0.029} & \stackedEstimate{1.060}{0.018} \\
        \model{} & \textbf{\stackedEstimate{0.662}{0.007}} & \stackedEstimate{0.791}{0.011} & \stackedEstimate{0.862}{0.003} & \stackedEstimate{0.952}{0.012} & \stackedEstimate{1.036}{0.007} & \stackedEstimate{1.101}{0.011} & \textbf{\stackedEstimate{1.190}{0.016}} & \stackedEstimate{1.263}{0.009} & \stackedEstimate{1.304}{0.008} & \stackedEstimate{1.368}{0.001} & \stackedEstimate{1.053}{0.009} \\
        \midrule
        \multicolumn{12}{@{\hspace{2pt}}l}{\textbf{Corr}} \\
        TFN & \stackedEstimate{0.629}{0.002} & \stackedEstimate{0.584}{0.007} & \stackedEstimate{0.519}{0.023} & \stackedEstimate{0.442}{0.029} & \stackedEstimate{0.381}{0.030} & \stackedEstimate{0.285}{0.021} & \stackedEstimate{0.217}{0.018} & \stackedEstimate{0.140}{0.023} & \stackedEstimate{0.120}{0.028} & \stackedEstimate{0.083}{0.026} & \stackedEstimate{0.340}{0.021} \\
        LMF & \stackedEstimate{0.640}{0.003} & \stackedEstimate{0.571}{0.008} & \stackedEstimate{0.512}{0.003} & \stackedEstimate{0.443}{0.009} & \stackedEstimate{0.372}{0.006} & \stackedEstimate{0.277}{0.015} & \stackedEstimate{0.206}{0.005} & \stackedEstimate{0.119}{0.004} & \stackedEstimate{0.113}{0.008} & \stackedEstimate{0.078}{0.052} & \stackedEstimate{0.333}{0.011} \\
        MRO & \stackedEstimate{0.660}{0.018} & \stackedEstimate{0.596}{0.028} & \stackedEstimate{0.550}{0.029} & \stackedEstimate{0.479}{0.026} & \stackedEstimate{0.400}{0.024} & \stackedEstimate{0.322}{0.029} & \stackedEstimate{0.233}{0.028} & \stackedEstimate{0.144}{0.031} & \stackedEstimate{0.137}{0.015} & \stackedEstimate{0.118}{0.012} & \stackedEstimate{0.364}{0.024} \\
        LNLN & \stackedEstimate{0.797}{0.003} & \stackedEstimate{0.750}{0.006} & \textbf{\stackedEstimate{0.707}{0.006}} & \textbf{\stackedEstimate{0.647}{0.009}} & \textbf{\stackedEstimate{0.573}{0.012}} & \textbf{\stackedEstimate{0.536}{0.017}} & \stackedEstimate{0.437}{0.027} & \stackedEstimate{0.361}{0.016} & \stackedEstimate{0.320}{0.025} & \textbf{\stackedEstimate{0.216}{0.026}} & \stackedEstimate{0.534}{0.015} \\
        ALMT & \stackedEstimate{0.806}{0.002} & \stackedEstimate{0.741}{0.009} & \stackedEstimate{0.693}{0.009} & \stackedEstimate{0.633}{0.007} & \stackedEstimate{0.559}{0.001} & \stackedEstimate{0.527}{0.003} & \stackedEstimate{0.434}{0.010} & \stackedEstimate{0.368}{0.014} & \stackedEstimate{0.315}{0.025} & \stackedEstimate{0.195}{0.030} & \stackedEstimate{0.527}{0.011} \\
        DLF & \stackedEstimate{0.774}{0.013} & \stackedEstimate{0.734}{0.002} & \stackedEstimate{0.696}{0.005} & \stackedEstimate{0.634}{0.006} & \stackedEstimate{0.555}{0.008} & \stackedEstimate{0.525}{0.012} & \stackedEstimate{0.436}{0.010} & \stackedEstimate{0.375}{0.019} & \stackedEstimate{0.312}{0.018} & \stackedEstimate{0.188}{0.011} & \stackedEstimate{0.523}{0.010} \\
        \model{} & \textbf{\stackedEstimate{0.823}{0.005}} & \textbf{\stackedEstimate{0.752}{0.011}} & \stackedEstimate{0.699}{0.007} & \stackedEstimate{0.638}{0.002} & \stackedEstimate{0.569}{0.005} & \stackedEstimate{0.528}{0.010} & \textbf{\stackedEstimate{0.444}{0.015}} & \textbf{\stackedEstimate{0.381}{0.011}} & \textbf{\stackedEstimate{0.321}{0.012}} & \stackedEstimate{0.215}{0.007} & \textbf{\stackedEstimate{0.537}{0.009}} \\
        \midrule
        \multicolumn{12}{@{\hspace{2pt}}l}{\textbf{ACC$_7$}} \\
        TFN & \stackedEstimate{32.07}{1.62} & \stackedEstimate{32.46}{1.07} & \stackedEstimate{30.37}{1.98} & \stackedEstimate{27.74}{1.86} & \stackedEstimate{24.88}{1.98} & \stackedEstimate{23.08}{0.45} & \stackedEstimate{21.53}{1.03} & \stackedEstimate{20.16}{0.55} & \stackedEstimate{20.80}{0.67} & \textbf{\stackedEstimate{20.65}{0.51}} & \stackedEstimate{25.37}{1.17} \\
        LMF & \stackedEstimate{30.66}{1.24} & \stackedEstimate{30.03}{1.48} & \stackedEstimate{28.62}{1.31} & \stackedEstimate{26.48}{1.74} & \stackedEstimate{24.15}{1.84} & \stackedEstimate{21.28}{1.58} & \stackedEstimate{19.34}{2.13} & \stackedEstimate{18.61}{2.40} & \stackedEstimate{19.53}{2.48} & \stackedEstimate{18.66}{1.91} & \stackedEstimate{23.74}{1.81} \\
        MRO & \stackedEstimate{33.53}{0.89} & \stackedEstimate{32.31}{0.61} & \stackedEstimate{28.96}{1.32} & \stackedEstimate{25.90}{1.47} & \stackedEstimate{25.22}{0.15} & \stackedEstimate{23.13}{0.45} & \stackedEstimate{21.48}{1.71} & \stackedEstimate{20.12}{1.39} & \stackedEstimate{18.66}{3.12} & \stackedEstimate{18.17}{2.45} & \stackedEstimate{24.75}{1.36} \\
        LNLN & \stackedEstimate{48.15}{0.66} & \stackedEstimate{43.88}{0.88} & \textbf{\stackedEstimate{39.94}{1.68}} & \stackedEstimate{33.82}{1.39} & \stackedEstimate{30.32}{1.05} & \stackedEstimate{27.26}{1.68} & \stackedEstimate{22.59}{1.86} & \stackedEstimate{19.87}{2.45} & \stackedEstimate{18.22}{1.72} & \stackedEstimate{16.86}{1.31} & \stackedEstimate{30.09}{1.47} \\
        ALMT & \stackedEstimate{48.07}{0.85} & \stackedEstimate{42.27}{0.44} & \stackedEstimate{37.61}{0.67} & \stackedEstimate{33.72}{0.66} & \stackedEstimate{30.37}{0.45} & \stackedEstimate{28.04}{0.66} & \textbf{\stackedEstimate{24.34}{0.59}} & \textbf{\stackedEstimate{21.67}{1.09}} & \textbf{\stackedEstimate{20.94}{0.85}} & \stackedEstimate{19.05}{1.18} & \textbf{\stackedEstimate{30.61}{0.74}} \\
        DLF & \stackedEstimate{44.22}{1.22} & \stackedEstimate{42.12}{1.17} & \stackedEstimate{39.75}{0.22} & \textbf{\stackedEstimate{36.64}{2.06}} & \textbf{\stackedEstimate{31.39}{1.40}} & \textbf{\stackedEstimate{29.10}{2.29}} & \stackedEstimate{23.08}{1.32} & \stackedEstimate{20.85}{1.14} & \stackedEstimate{19.39}{0.44} & \stackedEstimate{17.10}{0.66} & \stackedEstimate{30.36}{1.19} \\
        \model{} & \textbf{\stackedEstimate{50.95}{1.30}} & \textbf{\stackedEstimate{43.97}{1.12}} & \stackedEstimate{39.65}{1.05} & \stackedEstimate{35.57}{1.40} & \textbf{\stackedEstimate{31.39}{0.80}} & \stackedEstimate{26.48}{1.82} & \stackedEstimate{23.13}{1.49} & \stackedEstimate{19.34}{0.30} & \stackedEstimate{18.51}{0.96} & \stackedEstimate{16.52}{0.69} & \stackedEstimate{30.55}{1.09} \\
        \bottomrule
    \end{tabular*}
\end{table}

\begin{table}[p]
    \ContinuedFloat
    \centering
    \caption[]{Complete task metrics under different missing rates (continued).}
    \tablerows
    \begin{tabular*}{\linewidth}{@{\extracolsep{\fill}\hspace{2pt}}l*{11}{w{c}{3em}}@{\hspace{2pt}}}
        \toprule
        \textbf{Method} & 0.0 & 0.1 & 0.2 & 0.3 & 0.4 & 0.5 & 0.6 & 0.7 & 0.8 & 0.9 & Mean \\
        \midrule
        \multicolumn{12}{@{\hspace{2pt}}l}{\textbf{ACC$_2$ (has0)}} \\
        TFN & \stackedEstimate{73.71}{1.76} & \stackedEstimate{73.76}{0.67} & \stackedEstimate{70.94}{1.38} & \stackedEstimate{67.06}{0.44} & \stackedEstimate{63.85}{1.25} & \stackedEstimate{60.06}{1.17} & \stackedEstimate{57.00}{0.73} & \stackedEstimate{55.98}{0.39} & \stackedEstimate{55.74}{0.51} & \stackedEstimate{55.49}{0.30} & \stackedEstimate{63.36}{0.86} \\
        LMF & \stackedEstimate{74.29}{0.51} & \stackedEstimate{72.79}{1.08} & \stackedEstimate{70.80}{0.44} & \stackedEstimate{66.91}{0.67} & \stackedEstimate{63.36}{0.30} & \stackedEstimate{59.28}{0.92} & \stackedEstimate{56.80}{0.59} & \stackedEstimate{54.71}{0.59} & \stackedEstimate{54.81}{0.15} & \stackedEstimate{55.49}{1.02} & \stackedEstimate{62.92}{0.63} \\
        MRO & \stackedEstimate{76.38}{1.03} & \stackedEstimate{74.54}{1.73} & \stackedEstimate{70.99}{2.35} & \stackedEstimate{67.78}{1.39} & \stackedEstimate{64.19}{0.68} & \stackedEstimate{60.30}{0.74} & \stackedEstimate{59.18}{2.07} & \stackedEstimate{56.32}{0.72} & \stackedEstimate{55.83}{2.10} & \stackedEstimate{52.72}{4.03} & \stackedEstimate{63.82}{1.68} \\
        LNLN & \stackedEstimate{83.43}{0.30} & \stackedEstimate{81.29}{0.69} & \stackedEstimate{78.62}{0.33} & \stackedEstimate{75.41}{1.46} & \stackedEstimate{71.77}{3.07} & \stackedEstimate{68.80}{3.34} & \stackedEstimate{63.95}{1.94} & \stackedEstimate{60.35}{1.19} & \stackedEstimate{58.55}{0.95} & \stackedEstimate{56.46}{0.55} & \stackedEstimate{69.86}{1.38} \\
        ALMT & \stackedEstimate{84.07}{0.70} & \stackedEstimate{81.19}{0.39} & \stackedEstimate{76.67}{0.39} & \stackedEstimate{73.61}{0.67} & \stackedEstimate{69.34}{0.83} & \stackedEstimate{67.25}{0.72} & \stackedEstimate{62.68}{0.67} & \stackedEstimate{60.83}{1.36} & \stackedEstimate{59.04}{0.77} & \stackedEstimate{56.17}{0.33} & \stackedEstimate{69.09}{0.68} \\
        DLF & \stackedEstimate{83.02}{0.48} & \stackedEstimate{80.95}{0.47} & \stackedEstimate{78.33}{0.69} & \textbf{\stackedEstimate{75.61}{0.33}} & \stackedEstimate{72.45}{0.67} & \stackedEstimate{69.63}{0.55} & \stackedEstimate{64.87}{0.53} & \stackedEstimate{61.27}{2.26} & \stackedEstimate{58.89}{2.28} & \stackedEstimate{55.88}{1.60} & \stackedEstimate{70.09}{0.99} \\
        \model{} & \textbf{\stackedEstimate{86.17}{0.70}} & \textbf{\stackedEstimate{82.78}{1.03}} & \textbf{\stackedEstimate{78.87}{0.15}} & \stackedEstimate{75.12}{1.21} & \textbf{\stackedEstimate{72.57}{0.30}} & \textbf{\stackedEstimate{71.09}{1.03}} & \textbf{\stackedEstimate{66.52}{0.74}} & \textbf{\stackedEstimate{61.88}{1.10}} & \textbf{\stackedEstimate{59.28}{1.94}} & \textbf{\stackedEstimate{57.97}{1.51}} & \textbf{\stackedEstimate{71.23}{0.97}} \\
        \midrule
        \multicolumn{12}{@{\hspace{2pt}}l}{\textbf{ACC$_2$ (non0)}} \\
        TFN & \stackedEstimate{74.95}{1.68} & \stackedEstimate{75.71}{0.54} & \stackedEstimate{72.77}{0.92} & \stackedEstimate{69.15}{0.32} & \stackedEstimate{65.85}{1.00} & \stackedEstimate{62.20}{1.07} & \stackedEstimate{59.55}{0.69} & \stackedEstimate{58.44}{0.32} & \stackedEstimate{58.18}{0.39} & \stackedEstimate{57.93}{0.16} & \stackedEstimate{65.47}{0.71} \\
        LMF & \stackedEstimate{75.56}{0.32} & \stackedEstimate{74.95}{0.78} & \stackedEstimate{72.92}{0.38} & \stackedEstimate{68.85}{0.84} & \stackedEstimate{65.24}{0.55} & \stackedEstimate{61.44}{0.79} & \stackedEstimate{59.30}{0.70} & \stackedEstimate{57.01}{0.67} & \stackedEstimate{57.11}{0.23} & \stackedEstimate{57.62}{0.93} & \stackedEstimate{65.00}{0.62} \\
        MRO & \stackedEstimate{77.13}{1.25} & \stackedEstimate{76.42}{1.70} & \stackedEstimate{72.92}{2.33} & \stackedEstimate{69.82}{1.10} & \stackedEstimate{66.16}{0.46} & \stackedEstimate{62.20}{0.31} & \stackedEstimate{61.08}{1.13} & \stackedEstimate{57.62}{1.32} & \stackedEstimate{56.40}{2.80} & \stackedEstimate{52.79}{5.96} & \stackedEstimate{65.25}{1.84} \\
        LNLN & \stackedEstimate{85.57}{0.58} & \stackedEstimate{83.43}{1.14} & \stackedEstimate{80.39}{1.56} & \stackedEstimate{76.27}{1.15} & \stackedEstimate{72.15}{2.62} & \stackedEstimate{69.56}{2.87} & \stackedEstimate{65.75}{2.20} & \stackedEstimate{62.40}{0.75} & \textbf{\stackedEstimate{60.77}{0.54}} & \stackedEstimate{57.72}{1.28} & \stackedEstimate{71.40}{1.47} \\
        ALMT & \stackedEstimate{85.66}{0.68} & \stackedEstimate{82.67}{1.02} & \stackedEstimate{78.00}{1.18} & \stackedEstimate{74.75}{1.24} & \stackedEstimate{70.78}{2.19} & \stackedEstimate{68.50}{2.19} & \stackedEstimate{64.58}{0.99} & \textbf{\stackedEstimate{62.86}{1.93}} & \stackedEstimate{60.52}{1.07} & \textbf{\stackedEstimate{58.28}{0.17}} & \stackedEstimate{70.66}{1.27} \\
        DLF & \stackedEstimate{84.68}{0.40} & \stackedEstimate{82.88}{0.23} & \stackedEstimate{79.93}{0.62} & \textbf{\stackedEstimate{76.47}{1.30}} & \stackedEstimate{71.95}{1.55} & \stackedEstimate{69.41}{1.84} & \stackedEstimate{65.24}{1.61} & \stackedEstimate{62.35}{1.46} & \stackedEstimate{60.62}{1.53} & \stackedEstimate{57.38}{0.27} & \stackedEstimate{71.09}{1.08} \\
        \model{} & \textbf{\stackedEstimate{88.66}{0.58}} & \textbf{\stackedEstimate{84.66}{0.99}} & \textbf{\stackedEstimate{80.66}{0.10}} & \stackedEstimate{76.25}{1.33} & \textbf{\stackedEstimate{73.46}{0.23}} & \textbf{\stackedEstimate{71.68}{0.84}} & \textbf{\stackedEstimate{66.96}{0.93}} & \stackedEstimate{62.48}{1.37} & \stackedEstimate{59.89}{2.49} & \stackedEstimate{58.27}{2.18} & \textbf{\stackedEstimate{72.30}{1.10}} \\
        \midrule
        \multicolumn{12}{@{\hspace{2pt}}l}{\textbf{$F_1$ (has0)}} \\
        TFN & \stackedEstimate{73.76}{1.73} & \stackedEstimate{73.36}{0.71} & \stackedEstimate{69.78}{1.83} & \stackedEstimate{64.42}{1.26} & \stackedEstimate{58.95}{2.67} & \stackedEstimate{52.14}{3.27} & \stackedEstimate{46.79}{2.50} & \stackedEstimate{43.11}{1.83} & \stackedEstimate{41.79}{2.25} & \stackedEstimate{40.59}{1.47} & \stackedEstimate{56.47}{1.95} \\
        LMF & \stackedEstimate{74.35}{0.52} & \stackedEstimate{72.43}{1.09} & \stackedEstimate{69.79}{0.50} & \stackedEstimate{64.36}{0.59} & \stackedEstimate{59.12}{0.30} & \stackedEstimate{51.91}{2.12} & \stackedEstimate{47.27}{0.78} & \stackedEstimate{43.20}{1.08} & \stackedEstimate{42.69}{1.53} & \stackedEstimate{44.04}{3.27} & \stackedEstimate{56.92}{1.18} \\
        MRO & \stackedEstimate{76.43}{1.00} & \stackedEstimate{74.03}{1.93} & \stackedEstimate{69.56}{2.94} & \stackedEstimate{65.10}{2.11} & \stackedEstimate{59.99}{1.51} & \stackedEstimate{54.32}{2.63} & \stackedEstimate{53.27}{6.48} & \stackedEstimate{50.72}{7.28} & \stackedEstimate{50.45}{9.02} & \stackedEstimate{44.90}{8.11} & \stackedEstimate{59.88}{4.30} \\
        LNLN & \stackedEstimate{83.28}{0.24} & \stackedEstimate{81.08}{0.58} & \stackedEstimate{78.31}{0.52} & \stackedEstimate{74.94}{2.03} & \stackedEstimate{70.76}{4.31} & \stackedEstimate{66.98}{5.49} & \stackedEstimate{60.46}{5.45} & \stackedEstimate{55.26}{5.25} & \stackedEstimate{51.59}{6.35} & \stackedEstimate{46.57}{7.69} & \stackedEstimate{66.92}{3.79} \\
        ALMT & \stackedEstimate{84.03}{0.69} & \stackedEstimate{80.96}{0.43} & \stackedEstimate{76.19}{0.41} & \stackedEstimate{72.75}{0.74} & \stackedEstimate{67.67}{1.30} & \stackedEstimate{64.54}{1.54} & \stackedEstimate{57.51}{1.68} & \stackedEstimate{53.27}{2.84} & \stackedEstimate{49.23}{1.52} & \stackedEstimate{42.23}{0.91} & \stackedEstimate{64.84}{1.21} \\
        DLF & \stackedEstimate{83.01}{0.51} & \stackedEstimate{80.86}{0.48} & \stackedEstimate{78.21}{0.69} & \textbf{\stackedEstimate{75.42}{0.23}} & \stackedEstimate{72.12}{1.07} & \stackedEstimate{68.93}{1.24} & \stackedEstimate{62.76}{1.28} & \stackedEstimate{57.66}{0.60} & \stackedEstimate{53.35}{1.35} & \stackedEstimate{47.20}{3.95} & \stackedEstimate{67.95}{1.14} \\
        \model{} & \textbf{\stackedEstimate{86.15}{0.65}} & \textbf{\stackedEstimate{82.75}{1.03}} & \textbf{\stackedEstimate{78.84}{0.16}} & \stackedEstimate{74.91}{1.18} & \textbf{\stackedEstimate{72.27}{0.28}} & \textbf{\stackedEstimate{70.60}{1.01}} & \textbf{\stackedEstimate{65.95}{0.68}} & \textbf{\stackedEstimate{61.12}{0.92}} & \textbf{\stackedEstimate{58.18}{1.17}} & \textbf{\stackedEstimate{54.28}{1.22}} & \textbf{\stackedEstimate{70.51}{0.83}} \\
        \midrule
        \multicolumn{12}{@{\hspace{2pt}}l}{\textbf{$F_1$ (non0)}} \\
        TFN & \stackedEstimate{75.07}{1.64} & \stackedEstimate{75.44}{0.50} & \stackedEstimate{71.76}{1.24} & \stackedEstimate{66.77}{1.07} & \stackedEstimate{61.20}{2.33} & \stackedEstimate{54.56}{3.16} & \stackedEstimate{49.97}{2.41} & \stackedEstimate{46.08}{1.56} & \stackedEstimate{44.69}{2.02} & \stackedEstimate{43.43}{1.17} & \stackedEstimate{58.90}{1.71} \\
        LMF & \stackedEstimate{75.69}{0.32} & \stackedEstimate{74.74}{0.76} & \stackedEstimate{72.10}{0.42} & \stackedEstimate{66.52}{0.70} & \stackedEstimate{61.21}{0.21} & \stackedEstimate{54.40}{1.91} & \stackedEstimate{50.35}{0.83} & \stackedEstimate{45.95}{0.94} & \stackedEstimate{45.42}{1.20} & \stackedEstimate{46.46}{2.70} & \stackedEstimate{59.28}{1.00} \\
        MRO & \stackedEstimate{77.25}{1.22} & \stackedEstimate{76.04}{1.87} & \stackedEstimate{71.65}{2.86} & \stackedEstimate{67.36}{1.68} & \stackedEstimate{62.20}{1.06} & \stackedEstimate{56.47}{1.71} & \stackedEstimate{55.54}{5.26} & \stackedEstimate{52.24}{6.12} & \stackedEstimate{51.22}{7.57} & \stackedEstimate{45.22}{7.88} & \stackedEstimate{61.52}{3.72} \\
        LNLN & \stackedEstimate{85.43}{0.56} & \stackedEstimate{83.17}{1.17} & \stackedEstimate{79.98}{1.62} & \stackedEstimate{75.65}{1.40} & \stackedEstimate{70.86}{3.52} & \stackedEstimate{67.36}{4.69} & \stackedEstimate{61.84}{5.53} & \stackedEstimate{56.81}{5.75} & \stackedEstimate{53.62}{6.49} & \stackedEstimate{47.95}{6.67} & \stackedEstimate{68.27}{3.74} \\
        ALMT & \stackedEstimate{85.67}{0.67} & \stackedEstimate{82.40}{1.18} & \stackedEstimate{77.34}{1.66} & \stackedEstimate{73.57}{2.09} & \stackedEstimate{68.67}{3.72} & \stackedEstimate{64.91}{4.68} & \stackedEstimate{58.84}{3.25} & \stackedEstimate{54.60}{4.74} & \stackedEstimate{49.78}{3.55} & \stackedEstimate{44.12}{1.21} & \stackedEstimate{65.99}{2.68} \\
        DLF & \stackedEstimate{84.73}{0.42} & \stackedEstimate{82.56}{0.31} & \stackedEstimate{79.39}{0.75} & \stackedEstimate{75.57}{1.71} & \stackedEstimate{70.25}{2.40} & \stackedEstimate{66.62}{3.24} & \stackedEstimate{60.16}{3.66} & \stackedEstimate{54.67}{4.27} & \stackedEstimate{50.28}{4.07} & \stackedEstimate{45.05}{1.43} & \stackedEstimate{66.93}{2.23} \\
        \model{} & \textbf{\stackedEstimate{88.61}{0.57}} & \textbf{\stackedEstimate{84.69}{0.99}} & \textbf{\stackedEstimate{80.61}{0.12}} & \textbf{\stackedEstimate{76.14}{1.30}} & \textbf{\stackedEstimate{73.24}{0.23}} & \textbf{\stackedEstimate{71.29}{0.79}} & \textbf{\stackedEstimate{66.49}{0.87}} & \textbf{\stackedEstimate{61.85}{1.09}} & \textbf{\stackedEstimate{58.95}{1.72}} & \textbf{\stackedEstimate{54.72}{1.56}} & \textbf{\stackedEstimate{71.66}{0.92}} \\
        \bottomrule
    \end{tabular*}
\end{table}

\clearpage
\section{Synthetic Order-Resolved Diagnostics}
\label{app:synthetic_diagnostics}

This appendix provides the target functions, diagnostic definitions, numerical evaluation procedure, and detailed results for the synthetic analysis in \zcref{sec:interpretability}.

\setlength{\abovedisplayskip}{9pt plus 1pt minus 2pt}
\setlength{\belowdisplayskip}{9pt plus 1pt minus 2pt}
\setlength{\abovedisplayshortskip}{5pt plus 1pt minus 1pt}
\setlength{\belowdisplayshortskip}{7pt plus 1pt minus 2pt}
\subsection{Experimental Setup}

We evaluate \model{} on two three-modality regression settings with $M=3$ and $N=1$.
Each modality provides one scalar input, sampled independently as
\begin{equation}
    s_1,s_2,s_3 \overset{\mathrm{i.i.d.}}{\sim} \operatorname{Uniform}[-\sqrt{3},\sqrt{3}].
\end{equation}
Each input has zero mean and unit variance.
We construct the targets using $\rho(s)\coloneqq\frac{\sqrt{5}}{2}(s^2-1)$ and the \mbox{following three functions:}
\begin{equation}
        B_1(\bm{s}) \coloneqq \frac{\rho(s_1)+\rho(s_2)+\rho(s_3)}{\sqrt{3}}, \qquad
        B_2(\bm{s}) \coloneqq s_1s_2, \qquad B_3(\bm{s}) \coloneqq s_1s_2s_3.
\end{equation}
Under the input distribution, $B_1$, $B_2$, and $B_3$ have zero mean, unit variance, and pairwise zero covariance.

The non-linear additive setting uses $Y_{\mathrm{add}}\coloneqq B_1(\bm{s})$ with order-specific reference functions
\begin{equation}
    G_1(\bm{s})\coloneqq B_1(\bm{s}), \qquad G_2(\bm{s})\coloneqq 0, \qquad G_3(\bm{s})\coloneqq 0.
\end{equation}
Its non-zero functional components are
\begin{equation}
    f^\star_{\{m\}}(s_m)\coloneqq\frac{\rho(s_m)}{\sqrt{3}}, \qquad m\in\{1,2,3\}.
\end{equation}
Each non-linear term depends on a single modality, so the target contains only first-order functional effects.

The mixed-order setting uses
\begin{equation}
    Y_{\mathrm{mix}}\coloneqq\frac{B_1(\bm{s})+B_2(\bm{s})+B_3(\bm{s})}{\sqrt{3}}.
\end{equation}
Its order-specific reference functions are
\begin{equation}
    G_r(\bm{s})\coloneqq\frac{B_r(\bm{s})}{\sqrt{3}}, \qquad r=1,2,3.
\end{equation}
The non-zero functional components are
\begin{equation}
    f^\star_{\{m\}}(s_m)\coloneqq\frac{\rho(s_m)}{3}, \qquad m\in\{1,2,3\},
\end{equation}
\begin{equation}
    f^\star_{\{1,2\}}(s_1,s_2)\coloneqq\frac{s_1s_2}{\sqrt{3}}, \qquad f^\star_{\{1,2,3\}}(\bm{s})\coloneqq\frac{s_1s_2s_3}{\sqrt{3}}.
\end{equation}
The components $f^\star_{\{1,3\}}$ and $f^\star_{\{2,3\}}$ are zero.
Both targets have zero mean and unit variance, and the three reference orders in the mixed setting each contribute variance $1/3$.
The additive target has Sobol indices $S^\star_1=S^\star_2=S^\star_3=1/3$, with all higher-order indices equal to zero.
The mixed target has $S^\star_1=S^\star_2=S^\star_3=1/9$, $S^\star_{12}=S^\star_{123}=1/3$, and $S^\star_{13}=S^\star_{23}=0$.

For each setting, we independently sample 50{,}000 training examples, 10{,}000 validation examples, and 20{,}000 test examples.
We repeat the experiments with five random seeds.
Within each seed, the two settings share the sampled inputs and data splits and differ only in the target function.
The model receives the raw scalars as modality inputs $\bm{e}_m=[s_m]\in\mathbb{R}^{1\times1}$ and produces a scalar task prediction.
We retain the complete architecture in \zcref{sec:method} and use squared error for the main task and shared subset predictor.
The training objective includes $\mathcal{L}_{\mathrm{main}}$, $\mathcal{L}_{\mathrm{subset}}$, $\mathcal{L}_{\mathrm{gate}}$, and $\mathcal{L}_{\mathrm{decorr}}$ as defined in \zcref{sec:train}.
We use $G_r$ and $f^\star_{\mathcal{S}}$ only for diagnostic evaluation after training.
For each run, we select the checkpoint with the lowest validation task MSE and freeze its parameters.
All diagnostics use deterministic evaluation mode.

\Needspace{10\baselineskip}
\subsection{Order-Resolved Functional Decomposition}

Let $\bm{c}_0=\bm{0}$ and let $\bm{c}_1,\bm{c}_2,\bm{c}_3$ denote the cross-order residual states in \zcref{sec:readout}.
The final prediction is
\begin{equation}
    \widehat{f}(\bm{s})=\bm{W}^{\mathrm{out}}\bm{c}_3(\bm{s})+\bm{b}^{\mathrm{out}}.
\end{equation}
Using the final output weights, we extract the prediction increment introduced at stage $r$:
\begin{equation}
    d_r(\bm{s})\coloneqq\bm{W}^{\mathrm{out}}\left(\bm{c}_r(\bm{s})-\bm{c}_{r-1}(\bm{s})\right), \qquad r=1,2,3.
\end{equation}
These increments satisfy $\widehat{f}(\bm{s})=\bm{b}^{\mathrm{out}}+\sum_{r=1}^{3}d_r(\bm{s})$.
We extract them directly from the normal forward computation.
The index $r$ identifies a readout stage, whose non-linear fusion can produce effects of multiple functional orders.

We apply functional ANOVA~\citep{sobol2001global} to each scalar function $d_r$ under the prescribed independent input distribution.
For each stage, we define $d_{r,\varnothing}\coloneqq\mathbb{E}[d_r(\bm{s})]$.
For every non-empty $\mathcal{S}\subseteq\{1,2,3\}$, we recursively compute
\begin{equation}
    d_{r,\mathcal{S}}(\bm{s}_{\mathcal{S}})
    \coloneqq
    \mathbb{E}[d_r(\bm{s})\mid\bm{s}_{\mathcal{S}}]
    -
    \sum_{\mathcal{T}\subsetneq\mathcal{S}}d_{r,\mathcal{T}}(\bm{s}_{\mathcal{T}}).
\end{equation}
This decomposition gives
\begin{equation}
    d_r(\bm{s})=d_{r,\varnothing}+\sum_{\varnothing\neq\mathcal{S}\subseteq\{1,2,3\}}d_{r,\mathcal{S}}(\bm{s}_{\mathcal{S}}).
\end{equation}
The subset cardinality $|\mathcal{S}|$ specifies the functional order of $d_{r,\mathcal{S}}$.
For each non-empty subset, we compute the \mbox{variance component}
\begin{equation}
    V_{r,\mathcal{S}}\coloneqq\mathbb{E}\left[d_{r,\mathcal{S}}(\bm{s}_{\mathcal{S}})^2\right].
\end{equation}
The components satisfy $\operatorname{Var}(d_r)=\sum_{\mathcal{S}\neq\varnothing}V_{r,\mathcal{S}}$.
When $\operatorname{Var}(d_r)>0$, the corresponding Sobol index is
\begin{equation}
    S_{\mathcal{S}}[d_r]\coloneqq\frac{V_{r,\mathcal{S}}}{\operatorname{Var}(d_r)}.
\end{equation}
Each index measures a subset's share of its own increment's variance.
We retain the seven subsets $\{1\}$, $\{2\}$, $\{3\}$, $\{1,2\}$, $\{1,3\}$, $\{2,3\}$, and $\{1,2,3\}$ separately.
We sum the indices or variance components over subsets of equal cardinality.
We report absolute variances alongside the normalised indices to preserve the scale of~each~increment.

To assess correspondence with the reference functions, we centre each increment as $\widetilde{d}_r(\bm{s})\coloneqq d_r(\bm{s})-\mathbb{E}[d_r(\bm{s})]$ and absorb the stage means into the output intercept.
The stagewise error is
\begin{equation}
    \operatorname{MSE}_r\coloneqq\frac{1}{n_{\mathrm{test}}}\sum_{i=1}^{n_{\mathrm{test}}}\left[\widetilde{d}_r(\bm{s}^{(i)})-G_r(\bm{s}^{(i)})\right]^2.
\end{equation}
Mean subtraction is the only adjustment applied to the increments before comparison with $G_r$.
The final task MSE measures the error of $\widehat{f}$ against the target on the same test set.

For the mixed setting, we inspect $d_3$ using centred individual conditional expectation curves~\citep{goldstein2015peeking}.
We use three pairs of fixed input values:
\begin{equation}
    (s_1,s_2)\in\{(1,1),(1,-1),(1,0)\}.
\end{equation}
For each pair, we vary $s_3=t$ over $[-\sqrt{3},\sqrt{3}]$.
The centred response and its reference are
\begin{equation}
    \operatorname{cICE}_{a,b}(t) \coloneqq d_3(a,b,t)-d_3(a,b,0), \qquad
    \operatorname{cICE}^{\star}_{a,b}(t) \coloneqq \frac{ab\,t}{\sqrt{3}}.
\end{equation}
All three modalities remain observed, and the curves describe conditioning on input values.
All runs use a single fixed evaluation grid.

\Needspace{12\baselineskip}
\normalsize
\subsection{Numerical Evaluation}

We compute distributional expectations with tensor-product Gauss--Legendre quadrature.
Let $\{(\xi_j,\lambda_j)\}_{j=1}^{Q}$ denote the one-dimensional nodes and weights on $[-1,1]$.
We transform them to the input distribution using $s_j\coloneqq\sqrt{3}\,\xi_j$ and $w_j\coloneqq\lambda_j/2$.
The probability weight of $(s_{j_1},s_{j_2},s_{j_3})$ is $w_{j_1}w_{j_2}w_{j_3}$.
We evaluate all three increments at each grid point and marginalise the unconditioned dimensions by weighted summation.
The reported decomposition uses $Q=48$, with $Q=32$ as a numerical convergence check.
If any $V_{r,\mathcal{S}}$ changes by more than $10^{-3}$ between these grids, we repeat the computation with $Q=64$.
This tolerance uses the unit target variance scale.

Before evaluating the trained models, we apply the same fANOVA implementation to both analytic targets.
We numerically verify functional reconstruction, zero-mean component constraints, conditional zero-mean constraints, and variance reconstruction.
Task MSE and stagewise MSE use the independent test set, while distributional means and fANOVA components use quadrature.
We perform the complete diagnostic procedure separately for each run before aggregating results across the five seeds.
The error table reports means and standard deviations, and the variance tables and Sobol heatmap report means.
We compute Sobol indices within each run before averaging, so their means can differ from ratios of the mean variance components.

\subsection{Diagnostic Results}

The subset-level Sobol heatmap in \zcref{fig:synthetic_structure} summarises the functional composition of the readout increments.
We supplement it with prediction errors, absolute variance components, and conditional response curves.

\paragraph{Prediction and stagewise errors.}
\zcref{tab:synthetic_errors} reports final task MSE and the error of each centred increment relative to its reference function.

\begin{table}[!htbp]
    \centering
    \caption{Prediction and stagewise functional errors.}
    \label{tab:synthetic_errors}
    \tablerows
    \begin{tabular*}{0.93\linewidth}{@{\extracolsep{\fill}\hspace{2pt}}lcccc@{\hspace{2pt}}}
        \toprule
        \textbf{Setting} & $\mathrm{MSE}_{\mathrm{task}}$ ($\times 10^{-6}$) \dd & $\mathrm{MSE}_1$ \dd & $\mathrm{MSE}_2$ \dd & $\mathrm{MSE}_3$ \dd \\
        \midrule
        Additive & 4.530$\pm$0.369 & 0.02460$\pm$0.0085 & 0.01775$\pm$0.0059 & 0.00089$\pm$0.0006 \\
        Mixed & 9.967$\pm$0.759 & 0.09873$\pm$0.0121 & 0.13117$\pm$0.0165 & 0.04382$\pm$0.0014 \\
        \bottomrule
    \end{tabular*}
\end{table}

The final task MSEs are $4.530\times10^{-6}$ and $9.967\times10^{-6}$ for the additive and mixed settings, respectively.
The larger stagewise errors are consistent with complementary residual corrections that combine into an accurate final prediction.

\paragraph{Order and subset composition.}
\zcref{tab:synthetic_order_composition} aggregates the normalised Sobol indices and absolute fANOVA variances by interaction order.
The subset-resolved variances in \zcref{tab:synthetic_fanova_variance} retain the absolute scale of the effects shown in the main-text heatmap.

\begin{table}[!htbp]
    \centering
    \captionsetup{width=.72\linewidth,justification=centering}
    \caption{Order composition of the readout increments, averaged over five runs.
    Columns labelled $O_k$ sum the indicated quantity over subsets of cardinality $k$.}
    \label{tab:synthetic_order_composition}
    \tablerows
    \begin{tabular*}{0.93\linewidth}{@{\extracolsep{\fill}\hspace{2pt}}lcccccccc@{\hspace{2pt}}}
        \toprule
        \spanningHead{2}{Setting} & \spanningHead{2}{Stage} & \multicolumn{3}{c}{\textbf{Sobol indices} (\pc)} & \multicolumn{4}{c}{\textbf{fANOVA variance}} \\
        \cmidrule(lr){3-5}
        \cmidrule(lr){6-9}
        & & \tableSymbol{$O_1$} & \tableSymbol{$O_2$} & \tableSymbol{$O_3$} & \tableSymbol{$O_1$} & \tableSymbol{$O_2$} & \tableSymbol{$O_3$} & \tableSymbol{$\operatorname{Var}(d_r)$} \\
        \midrule
        \multirow{3}{*}{Additive}
        & \tableSymbol{$d_1$} & \textbf{100.00} & $\approx 0$ & $\approx 0$ & \textbf{0.716} & $\approx 0$ & $\approx 0$ & 0.716 \\
        & \tableSymbol{$d_2$} & \textbf{99.83} & 0.17 & $\approx 0$ & \textbf{0.018} & $\approx 0$ & $\approx 0$ & 0.018 \\
        & \tableSymbol{$d_3$} & \textbf{91.88} & 7.99 & 0.13 & $\approx 0$ & $\approx 0$ & $\approx 0$ & $\approx 0$ \\
        \midrule
        \multirow{3}{*}{Mixed}
        & \tableSymbol{$d_1$} & \textbf{100.00} & $\approx 0$ & $\approx 0$ & \textbf{0.168} & $\approx 0$ & $\approx 0$ & 0.168 \\
        & \tableSymbol{$d_2$} & 35.97 & \textbf{64.03} & $\approx 0$ & 0.109 & \textbf{0.195} & $\approx 0$ & 0.304 \\
        & \tableSymbol{$d_3$} & 5.24 & 6.54 & \textbf{88.22} & 0.019 & 0.025 & \textbf{0.333} & 0.377 \\
        \bottomrule
    \end{tabular*}
\end{table}

\begin{table}[!htbp]
    \centering
    \caption{Subset-resolved fANOVA variance components, averaged over five runs.}
    \label{tab:synthetic_fanova_variance}
    \tablerows
    \begin{tabular*}{0.93\linewidth}{@{\extracolsep{\fill}\hspace{2pt}}lcccccccc@{\hspace{2pt}}}
        \toprule
        \textbf{Setting} & \textbf{Stage} & \tableSymbol{$V_{r,1}$} & \tableSymbol{$V_{r,2}$} & \tableSymbol{$V_{r,3}$} & \tableSymbol{$V_{r,12}$} & \tableSymbol{$V_{r,13}$} & \tableSymbol{$V_{r,23}$} & \tableSymbol{$V_{r,123}$} \\
        \midrule
        \multirow{3}{*}{Additive}
        & \tableSymbol{$d_1$} & 0.23853 & 0.23784 & 0.23985 & $\approx 0$ & $\approx 0$ & $\approx 0$ & $\approx 0$ \\
        & \tableSymbol{$d_2$} & 0.00602 & 0.00596 & 0.00570 & $\approx 0$ & $\approx 0$ & $\approx 0$ & $\approx 0$ \\
        & \tableSymbol{$d_3$} & $\approx 0$ & $\approx 0$ & $\approx 0$ & $\approx 0$ & $\approx 0$ & $\approx 0$ & $\approx 0$ \\
        \midrule
        \multirow{3}{*}{Mixed}
        & \tableSymbol{$d_1$} & 0.05135 & 0.05056 & 0.06563 & $\approx 0$ & $\approx 0$ & $\approx 0$ & $\approx 0$ \\
        & \tableSymbol{$d_2$} & 0.04733 & 0.04895 & 0.01300 & 0.19274 & $\approx 0$ & $\approx 0$ & $\approx 0$ \\
        & \tableSymbol{$d_3$} & 0.00463 & 0.00455 & 0.00932 & 0.02516 & $\approx 0$ & $\approx 0$ & 0.33302 \\
        \bottomrule
    \end{tabular*}
\end{table}

\FloatBarrier
In the additive setting, all three readout increments remain first-order dominated.
The variance falls from 0.716 in $d_1$ to 0.018 in $d_2$, with a smaller contribution from $d_3$.
The higher-order percentages in $d_3$ therefore describe effects within a small residual increment.

For the mixed target, second-order effects account for 64.03\pc{} of $\operatorname{Var}(d_2)$, and third-order effects account for 88.22\pc{} of $\operatorname{Var}(d_3)$.
The prescribed pair $\{1,2\}$ contributes 62.59\pc{} within $d_2$, while each other pair contributes less than 1\pc{} (\zcref{fig:synthetic_structure}).
The absolute three-way variance in $d_3$ is 0.33302, close to the reference variance $1/3$, alongside smaller lower-order components.

\begin{figure}[htbp]
    \centering
    \input{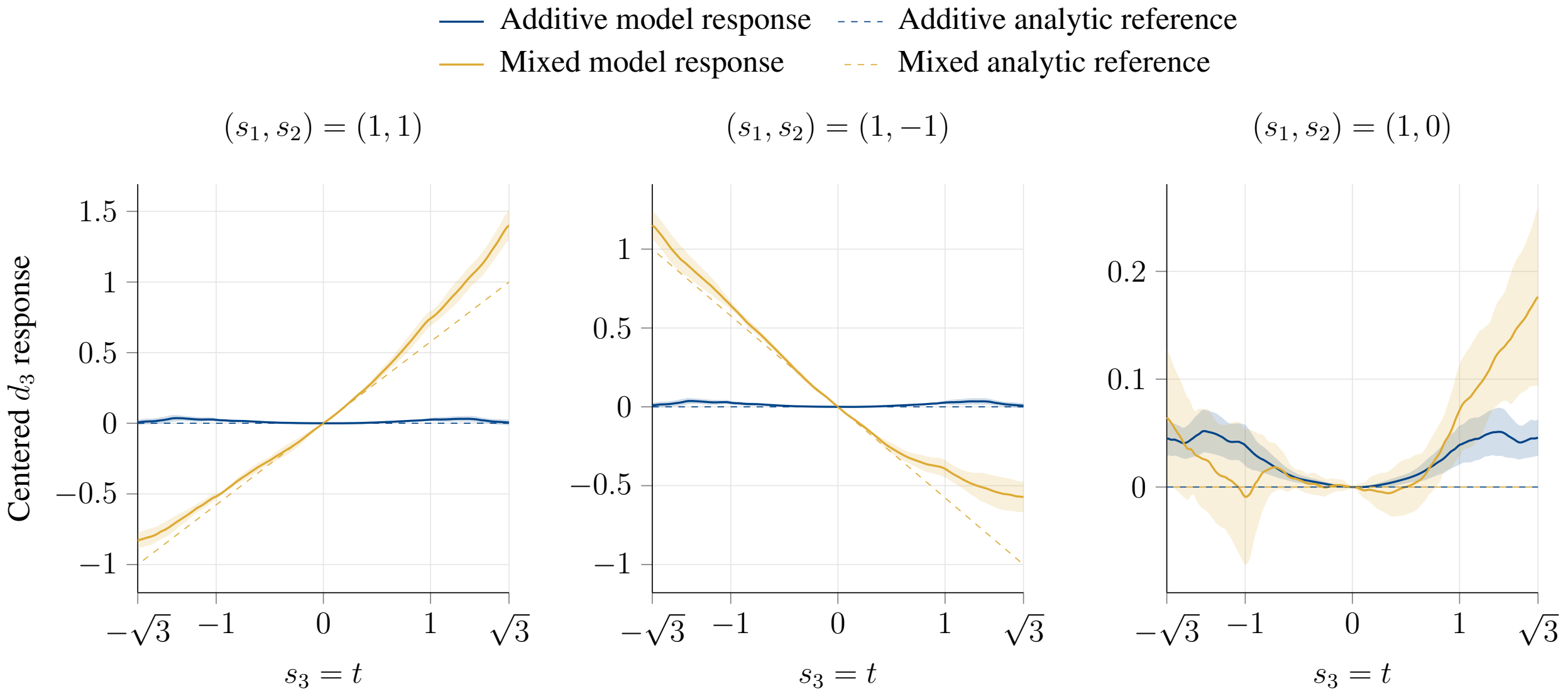}
    \caption{Centred conditional response of the third readout increment $d_3$ as $s_3=t$ varies with $(s_1,s_2)$ fixed to $(1,1)$, $(1,-1)$, and $(1,0)$.
    The analytic reference responses are $t/\sqrt{3}$, $-t/\sqrt{3}$, and $0$, respectively.}
    \label{fig:synthetic_cice}
\end{figure}

\paragraph{Conditional responses.}
\zcref{fig:synthetic_cice} shows the centred conditional responses of $d_3$.

The response increases with $s_3$ for $(s_1,s_2)=(1,1)$, decreases for $(s_1,s_2)=(1,-1)$, and becomes strongly attenuated for $(s_1,s_2)=(1,0)$.
Across the evaluated range, the learned curves broadly follow the analytic references.
All three slices fix $s_1=1$, where the reference functions $s_1s_2s_3/\sqrt{3}$ and $s_2s_3/\sqrt{3}$ coincide.
The fANOVA decomposition provides the distribution-wide evidence for the three-way interaction, while the cICE curves illustrate the conditional response of $d_3$.

\end{document}